\documentclass[10pt,twocolumn,letterpaper]{article}

\usepackage[pagenumbers]{cvpr} %

\usepackage{cuted}      %
\usepackage{currfile}   %
\usepackage{caption}    %
\usepackage{graphicx}
\usepackage{amsmath}
\usepackage{amssymb}
\usepackage{booktabs}
\usepackage{xspace}

\usepackage{array}
\usepackage{placeins}
\definecolor{cvprblue}{rgb}{0.21,0.49,0.74}
\usepackage[pagebackref,breaklinks,colorlinks,allcolors=cvprblue]{hyperref}
\hypersetup{pdftitle={Shape from Radar: Panoramic Point Splatting for 3D Geometry and Novel Views from Rotating mmWave Radar Apertures},pdfauthor={Adnan Armouti, Rajalakshmi Nandakumar}}

\def\confName{CVPR}
\def\confYear{2027}

\title{Shape from Radar: Panoramic Point Splatting for 3D Geometry\\and Novel Views from Rotating mmWave Radar Apertures}

\author{Adnan Armouti\\
Cornell Tech\\
New York, NY, USA\\
{\tt\small aa2546@cornell.edu}
\and
Rajalakshmi Nandakumar\\
Cornell Tech\\
New York, NY, USA\\
{\tt\small rn283@cornell.edu}
}

\begin{document}
\addtocontents{toc}{\protect\setcounter{tocdepth}{-1}}
\twocolumn[{%
\renewcommand\twocolumn[1][]{#1}%
\maketitle
\begin{center}
  \centering
  \includegraphics[width=\textwidth]{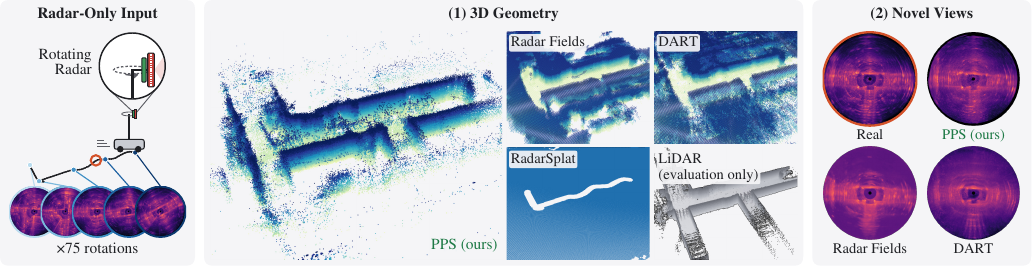}
  \captionof{figure}{\textbf{From a rotating mmWave radar alone, one fit of PPS recovers the 3D geometry of a whole scene (1) and synthesizes novel radar views (2).} PPS fits oriented points to the real radar images of all 75 rotations (left; five shown). (1) The fitted points, coloured by height, beside differentiable renderers and LiDAR (evaluation only). (2) A held-out rotation from another pass (ringed), real and rendered.}
  \label{fig:teaser}
\end{center}

}]
\begin{abstract}
Millimeter-wave radar sees through adverse weather that breaks cameras and LiDAR, but forward-facing deployments view a scene from few angles, record sparse specular returns and cannot resolve geometry. Rotating radar apertures instead record hundreds of 360$^\circ$ views. Existing differentiable radar renderers synthesize novel views and geometry but render only real-valued power and ignore the rotating aperture's phase coherence and image formation. Signal processing methods recover geometry but cannot synthesize novel views. We present Panoramic Point Splatting (PPS), a differentiable renderer co-designed for the rotating aperture. We render the complex returns of oriented points through the radar's own image formation and fit their positions, normals and materials to every rotation. As the render follows the radar's acquisition, fitting moves points toward the scatterers that produce the returns, and the radar reconstruction and geometry improve together. To fit hundreds of rotations, PPS splats each point only into the azimuth beams and range bins where focusing makes it compact. On 428 held-out views, PPS reaches a range--azimuth correlation of 0.579, against at most 0.458 for differentiable renderers. On 42 sequences from two radars, its Chamfer distance is 29.0/24.7\,cm, against 131.2/132.9\,cm for prior renderers and 40.5/37.6\,cm for back-projection.
Project page: \url{https://shape-from-radar.github.io}.
\end{abstract}

\section{Introduction}
\label{sec:intro}
\begin{table*}[t]
\centering
\caption{\textbf{Differentiable radar rendering and geometry recovery.} $^\dagger$Our baselines: radar-only methods that synthesize novel views (NVS) or recover geometry; the supplement adds more signal processing. Complex: renders complex returns, and so phase coherence. Rot.\ IF: rotating-aperture focusing and elevation beamforming. No LiDAR/camera: none for geometry or poses (IMU or GNSS allowed).}
\label{tab:related}
\footnotesize
\setlength{\tabcolsep}{4pt}
\begin{tabular}{lccccccc}
\toprule
\textbf{Method} & \textbf{Repr.} & \textbf{NVS} & \textbf{Complex} & \textbf{Rot.\ IF} & \textbf{Geom.} & \textbf{Mat.} & \textbf{No LiDAR/camera} \\
\midrule
\multicolumn{8}{l}{\emph{Rendering, geometry from LiDAR or camera}} \\
mmIR~\cite{mmIR2026} & Mesh & \checkmark & \checkmark & -- & -- & \checkmark & -- \\
3DPS~\cite{armouti2026d} & Points & \checkmark & \checkmark & -- & -- & \checkmark & -- \\
4DPS~\cite{armouti20264d} & Points & \checkmark & \checkmark & -- & -- & \checkmark & -- \\
\midrule
\multicolumn{8}{l}{\emph{Rendering, radar only}} \\
RadarSplat$^\dagger$~\cite{kung2025radarsplat} & 3DGS & \checkmark & -- & -- & occupancy & -- & \checkmark \\
Radar Fields$^\dagger$~\cite{10.1145/3641519.3657510} & Neural field & \checkmark & -- & -- & occupancy & -- & \checkmark \\
DART$^\dagger$~\cite{huang2024dart} & Neural field & \checkmark & -- & -- & reflect./transm. & -- & LiDAR IMU only \\
\midrule
\multicolumn{8}{l}{\emph{Signal processing}} \\
Coherent BP$^\dagger$~\cite{pieraccini2017arcsar} & Voxels & -- & -- & \checkmark & \checkmark & -- & \checkmark \\
\midrule
\textbf{PPS (ours)} & Points & \checkmark & \checkmark & \checkmark & \checkmark & \checkmark & \checkmark \\
\bottomrule
\end{tabular}
\end{table*}

Millimeter-wave (mmWave) radar works in darkness, smoke and dust~\cite{guan2020through, lu2020see, harlow2024mmwave}, so it should in principle be able to map scenes where cameras and LiDAR fail. However, forward-facing radars see a scene from limited viewpoints~\cite{kramer2022coloradar, paek2022kradar, rebut2022rawhd}, and each view holds only sparse returns because most surfaces reflect specularly at 60 to 77\,GHz~\cite{guan2020through, dodds2024around, dodds2025nonlineofsight, dodds2026waveformer, boroushaki2026mito, shen2023scattering}. The linear virtual arrays in commercial radars often lie along azimuth in forward-facing deployments, effectively integrating out elevation. Radars therefore rely on LiDAR or a camera for geometry: learning-based methods~\cite{lai2024enabling, lai2025rfbased, prabhakara2023high, guan2020through, geng2024dreampcd} need their labels for training, and radar inverse renderers~\cite{mmIR2026, armouti2026d, armouti20264d} initialize their geometry from them. Methods that use radar alone fall into two families. Differentiable radar renderers~\cite{10.1145/3641519.3657510, kung2025radarsplat, huang2024dart} synthesize novel views and some geometry but render only real-valued power, without a rotating aperture's image formation or the phase coherence that forms a radar image. Signal processing methods such as back-projection~\cite{pieraccini2017arcsar, lai2024enabling} recover geometry but cannot synthesize novel views.

Rotating apertures and their panoramic acquisition improve the well-posedness of shape from radar, and we co-design the inverse renderer for them. PanoRadar~\cite{lai2024enabling} spins a single-chip 77\,GHz radar at about 1.8\,Hz on an 8\,cm orbit and records about 1{,}200 slots per rotation, so a robot that drives through a scene for three minutes collects hundreds of 360$^\circ$ views. TextRadar~\cite{lai20263doccupancylanguagefieldsmmwave} mounts a four-chip cascaded radar on the same kind of rotating platform, with 86 vertical virtual elements instead of 8. Both mount their linear array vertically, so it resolves elevation and the rotation provides azimuth. Viewing from many angles turns more specular surfaces toward the radar and reduces the sparsity of returns.

We present Panoramic Point Splatting (PPS), a differentiable renderer co-designed for the rotating radar aperture. PPS represents the scene as oriented points, each with an ITU-R~P.2040 material~\cite{armouti2026d} and a surface normal, initializes them from the radar itself, and renders them by splatting~\cite{armouti2026d, armouti20264d}. It renders each point's complex return through the radar's own image formation, so the relative phase across slots and channels, which forms the real radar image, is modelled and supervised by the image loss. Because the render follows the physical aperture and acquisition, fitting it to the real images moves the points toward the scatterers that produce the returns, and better-placed points render more accurate images. Radar reconstruction, novel view synthesis and geometry recovery therefore improve together: one fit synthesizes novel views better than differentiable renderers and recovers 3D geometry better than both families. LiDAR serves only for evaluation (Fig.~\ref{fig:teaser}).

Fitting a rotating radar this way raises four challenges. \emph{Initialization:} one radar image holds sidelobes and noise, so we seed points only where detections repeat across many rotations. \emph{Phase coherence:} neighbouring points add coherently, so PPS keeps every return complex and fits positions through the range response and the amplitude, which vary smoothly with position. \emph{Scale:} rendering every slot of hundreds of rotations exactly is intractable, so PPS splats each point only into the few azimuth beams and range bins where focusing makes it compact, and deconvolves them back to the per-slot signal. \emph{Rotational smearing:} the radar records while it spins, so PPS computes every point's phase history from its exact slot distances and passes the rendered signal through the aperture's differentiable image formation.

On 428 held-out views, PPS synthesizes radar images with a range--azimuth correlation of 0.579 and a PSNR of 38.5\,dB, against at most 0.458 and 31.9\,dB for differentiable renderers. On 18 PanoRadar and 24 TextRadar sequences (values given as PanoRadar/TextRadar), its geometry reaches a Chamfer distance of 29.0/24.7\,cm and a precision at 10\,cm of 0.694/0.653, against 131.2/132.9\,cm and at most 0.109/0.099 for differentiable renderers and 40.5/37.6\,cm and 0.506/0.469 for coherent back-projection.

\begin{figure*}[t]
  \centering
  \includegraphics[width=\linewidth]{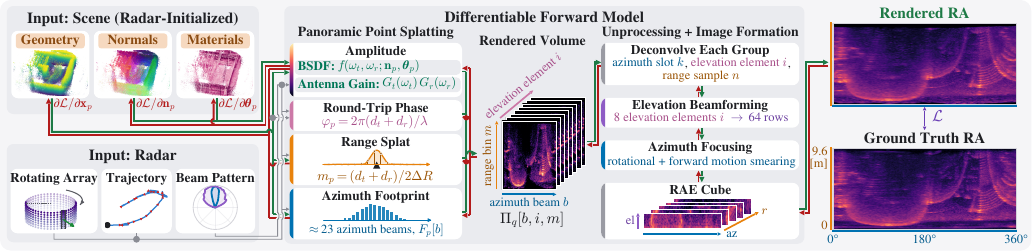}
  \caption{\textbf{PPS overview.} Oriented points initialized from radar detections are splatted with their amplitude, round-trip phase, range splat and azimuth footprint into the rendered volume $\Pi_q$. Deconvolution returns the per-slot signal, and image formation $\mathcal B$ gives the RAE cube that $\mathcal L$ compares with the real ground truth. Green: forward pass. Red: gradients. Grey: no gradient (fixed inputs, round-trip phase).}
  \label{fig:overview}
\end{figure*}
\begin{figure*}[t]
  \centering
  \includegraphics[width=\linewidth]{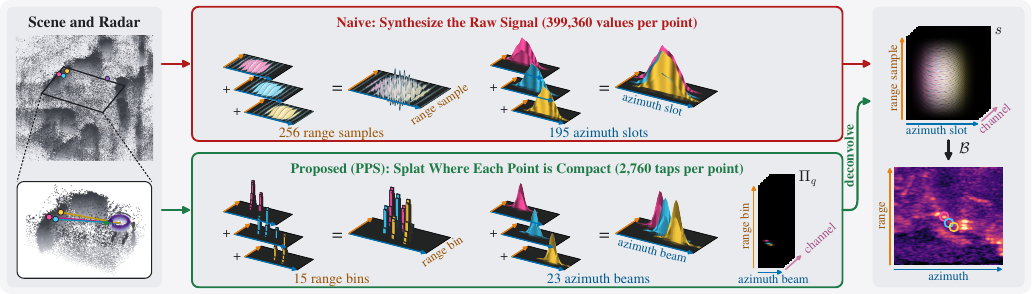}
  \caption{\textbf{Panoramic point splatting.} Three wall points, rendered two ways. Naive (top): every point's raw signal is synthesized into $s$. PPS (bottom): each point splats 15 range bins and 23 azimuth beams into $\Pi_q$, and deconvolution returns $s$, from which $\mathcal B$ forms the image.}
  \label{fig:focused}
\end{figure*}

\textbf{Contributions.} 1)~PPS, to our knowledge is the first phase-coherent differentiable point splatting renderer for rotating-aperture radar: it renders the complex returns of oriented points through the radar's focusing and elevation beamforming, and fits their positions, normals and materials; 2)~rendering in the focused domain: each point is splatted only into the few beams and bins where focusing makes it compact, and a deconvolution recovers the per-slot signal (Sec.~\ref{sec:methods:splat}), so one fit covers hundreds of rotations; 3)~novel views and 3D geometry from radar alone in one fit, evaluated on 42 real sequences from two radars against differentiable renderers and signal processing, with one LiDAR ground truth; and 4)~code, released upon acceptance.

\textbf{Scope.} \textbf{(i) Per-scene fitting.} PPS fits one scene to its own radar recordings, as radar inverse renderers do~\cite{mmIR2026, armouti2026d, armouti20264d, 10.1145/3641519.3657510, kung2025radarsplat}, without training data, and does not predict unseen scenes. LiDAR is used only for evaluation, to check poses (Sec.~\ref{app:ablation:pose}), and to drop 4 held-out views whose poses fail the bound every training pose meets. \textbf{(ii) Baselines.} Every baseline runs on the inputs of PPS, the raw radar samples and our radar and IMU poses. Methods that need LiDAR or camera data, such as networks trained on LiDAR labels~\cite{lai2024enabling, lai2025rfbased, prabhakara2023high} and renderers initialized from LiDAR or camera geometry~\cite{mmIR2026, armouti2026d, armouti20264d}, are out of scope. \textbf{(iii) Single-bounce rendering.} PPS renders a single TX$\to$point$\to$RX path, as prior radar renderers do~\cite{armouti2026d, armouti20264d, kung2025radarsplat}, and tracing up to three bounces does not improve range--azimuth accuracy~\cite{mmIR2026}. Reflections in glass and polished walls are fitted by points behind the reflector or left unexplained. \textbf{(iv) Static scene.} As in the image formation of rotating radars~\cite{lai2024enabling}, reflectors are static and the platform's motion is constant within each rotation (0.56\,s), so a reflector moving during a rotation is smeared in azimuth. The scene must also be static over the capture, since one point set fits all rotations.

\section{Related Work}
\label{sec:related}

PPS synthesizes novel radar views and recovers 3D geometry from a rotating radar alone. Prior radar-only methods include differentiable renderers that synthesize novel views and recover some geometry from real-valued power, and signal processing methods which recover geometry but cannot synthesize novel views (Tab.~\ref{tab:related}). Learned models and some inverse renderers rely on LiDAR or a camera.

\textbf{Differentiable radar rendering.}
Differentiable renderers fit a scene to its own recordings through gradients of rendered images~\cite{li2018differentiable, zhang2020path, jakob2022dr}. Radio-frequency ray tracers fit materials on known geometry~\cite{sionna, hofmann2025inverse}, and other renderers fit single objects scanned at close range~\cite{chen2023diffsbr, chen2025invertwin, chen2026physically, chen2026dirichlet, takawale2025spinr, lu2025geraf}. Radar Fields~\cite{10.1145/3641519.3657510} and RadarSplat~\cite{kung2025radarsplat} fit scenes recorded by scanning radars, and DART~\cite{huang2024dart} fits handheld radar traces with their Doppler. All three synthesize novel views and show geometry, and with our radar and IMU poses they are our rendering baselines. They render real-valued power, so they cannot model the phase coherence that forms a radar image, and none models a rotating aperture's focusing or elevation beamforming. Radar point splatting~\cite{armouti2026d, armouti20264d} and mmIR~\cite{mmIR2026} render complex returns, but initialize their geometry from LiDAR or a camera. PPS renders complex returns through a rotating aperture's own image formation from radar alone, so its renders carry the interference and elevation structure of the real images, and fitting them moves points toward the scatterers that produce it.

\textbf{Geometry from rotating-aperture signal processing.}
Signal processing focuses rotating apertures without other sensors. ArcSAR~\cite{pieraccini2017arcsar} and its variants~\cite{zhang20173d, nan2022panoramic, zhao2023efficient, wang2023improved, hua2023novel, he2026modified} use back-projection, matched filtering or tomographic inversion, with fast factorized operators~\cite{mccorkle1996order, ulander2003synthetic, soumekh1996reconnaissance, stolt1978migration, cafforio1991sar}. PanoRadar~\cite{lai2024enabling} and TextRadar~\cite{lai20263doccupancylanguagefieldsmmwave} form a 360$^\circ$ image per rotation from a single-chip and a cascaded radar on a moving robot, used for SLAM~\cite{lai2025rfbased} and non-line-of-sight imaging~\cite{lai2025nonlineofsight}. Robot-mounted apertures image their surroundings~\cite{watts20162d, ali2014rotating} and the normals of nearby objects~\cite{dodds2025nonlineofsight, boroushaki2026mito}. Geometry then comes from detections (peaks, CFAR or back-projection), which keep sidelobes and the gaps left by specular surfaces. These signal-processing baselines recover geometry but cannot synthesize novel views. PPS instead inverts their image formation. Like simulators that run focusing backward~\cite{franceschetti1992saras, khwaja2009efficient}, it deconvolves focused splats to the per-slot signal, and fitting every rotation replaces detection.

\textbf{Learned 3D from mmWave radar.}
Learned models trained on paired radar and LiDAR or camera data predict point clouds, depth or occupancy from radar images~\cite{prabhakara2023high, guan2020through, lu2020see, lai2024enabling, huang2025towards}, densify radar point clouds~\cite{geng2024dreampcd, zhao2026grade, zhao2026radarsfd}, or fuse radar with a camera~\cite{prabhakara2022exploring, singh2023depth}. Their output is learned from the distribution of training scenes, and a new radar needs new paired data. PPS instead fits each scene to its own returns, with no sensor other than the radar.

\section{Method}
\label{sec:methods}

PPS fits oriented points to the radar images of a rotating radar (Fig.~\ref{fig:overview}). Sec.~\ref{sec:methods:adc} describes how the radar forms its images. Sec.~\ref{sec:methods:points} sets up the forward model, point splatting, and Sec.~\ref{sec:methods:splat} renders it through the rotating aperture in a focused domain. Sec.~\ref{sec:methods:fwd} computes the amplitude and phase that each point splats, and Sec.~\ref{sec:methods:objective} covers the optimization.

\subsection{Rotating-Aperture Radar Imaging}
\label{sec:methods:adc}

A rotating radar turns a vertical antenna array on an arm of radius $r$ while the robot drives. PanoRadar~\cite{lai2024enabling} uses a single chip with $N_c = 8$ channels, and TextRadar~\cite{lai20263doccupancylanguagefieldsmmwave} a four-chip cascade with $N_c = 144$ channels at 86 heights. One turn of the arm, a \emph{rotation}, takes 0.56\,s and gives one radar image. The radar fires one chirp per transmitter at each of $N_s$ \emph{slots}, equally spaced arm angles ($N_s \approx 1200$ on PanoRadar, $\approx 1010$ on TextRadar), and each slot sees the scene from its own pose, like a row of a rolling-shutter camera~\cite{hedborg2012rolling}. We pose every rotation with a pose graph over the radar and the platform's IMU (Sec.~\ref{app:ablation:pose}).

\textbf{Raw signal.} Each chirp's frequency rises linearly from $f_0 = 77$\,GHz, and the radar mixes each echo with it. At slot $k$ and channel $i$, the sampled signal is
\begin{equation}
  s_{k,i}[n] = \sum_{p} A_{p,k}\,e^{\,j2\pi f_n\tau_{p,k,i}},\quad f_n = f_0 + \frac{\mu n}{f_s},
  \label{eq:adc}
\end{equation}
a sum over scatterers $p$ with amplitude $A_{p,k}$ and two-way delay $\tau_{p,k,i} = (d_{t,p,k}+d_{r,p,k,i})/c_0$, with chirp slope $\mu$, sample rate $f_s$ and speed of light $c_0$. As in continuous-wave time-of-flight imaging~\cite{attal2021torf}, each delay sets a beat frequency, which gives coarse depth, and a carrier phase $2\pi f_0\tau$, which gives depth modulo $\lambda/2$. Returns add as complex numbers, so nearby scatterers interfere (Sec.~\ref{app:fmcw}).

\textbf{Image formation.} The radar image $H$ has one cell per elevation row $\eta$, azimuth beam $b$ and range bin $m$, computed by the image formation $\mathcal B$ of rotating radars~\cite{lai2024enabling} in one step per axis of $s$: a range DFT over samples $n$, azimuth focusing over slots and elevation beamforming over channels $i$,
\begin{equation}
  \begin{split}
  H[\eta,b,m] = &\underbrace{\textstyle\sum\limits_{n}\mathrm{hann}(n)\,e^{-j2\pi nm/N_n}}_{\text{range}}\;\underbrace{\textstyle\sum\limits_{h} w_{\eta,b}[h,n]}_{\text{azimuth}}\\
  &\cdot\underbrace{\textstyle\frac{1}{N_c}\sum_{i}\overline{a_i(\vartheta_\eta,\lambda_n)}}_{\text{elevation}}\,s_{b+h,i}[n].
  \end{split}
  \label{eq:imaging}
\end{equation}
The steering vector $a_i$ points the channels at the row's elevation $\vartheta_\eta$, and $\lambda_n$ is the wavelength of sample $n$. A point's distance to the arm traces a cosine across the slots, which a DFT would smear (Sec.~\ref{app:fmcw:forward}), so each beam $b$ sums the $W = 2h_{\max}+1$ slots of a quarter rotation (301--305 on PanoRadar, 251--253 on TextRadar) with a matched kernel,
\begin{equation}
  w_{\eta,b}[h,n] = \mathrm{hann}_W(h)\,e^{\,j4\pi\cos\vartheta_\eta\,\psi_b[h]/\lambda_n},
  \label{eq:bkernel}
\end{equation}
with $\psi_b[h] = r\cos(h\Delta\phi) + (b+h)\,v_s\cos(\phi_b-\chi)$, $\Delta\phi = 2\pi/N_s$, beam angle $\phi_b = -b\Delta\phi$, travel $v_s$ per slot and heading $\chi$ (Sec.~\ref{app:aperture:chain}). The first term of $\psi_b$ cancels the orbit of a point at the row's elevation, as synthetic-aperture refocusing does for a camera array~\cite{vaish2004plane}, and the second cancels the robot's travel. Unlike a camera's image signal processor, $\mathcal B$ is linear and fully specified, so it needs no learned proxy~\cite{tseng2019hyperparameter}. We implement it as a differentiable operator (Sec.~\ref{app:aperture:chain}). The real ground-truth image is $H^\star = \mathcal B(s^\star)$, and a renderer can produce $s$, or the output of any step of Eq.~\eqref{eq:imaging}, and apply the rest of $\mathcal B$ to it.

\subsection{Forward Model: Point Splatting}
\label{sec:methods:points}
\begin{table*}[t]
\centering
\caption{\textbf{Radar image reconstruction} on the fitted rotations. $r_{\log}$, $r_{\mathrm{lin}}$: Pearson $r$ between rendered and real RAE images after a per-sequence gain, on log and linear amplitude; MAE dB: their mean absolute error. RA corr, SSIM, PSNR: the 360$^\circ$ range--azimuth image, min--max normalized~\cite{mmIR2026, armouti2026d}. n/a: RadarSplat renders range--azimuth images only. Means over sequences; more in Sec.~\ref{app:results:heatmap}.}
\label{tab:heatmap}
\footnotesize
\setlength{\tabcolsep}{2.6pt}
\resizebox{\linewidth}{!}{%
\begin{tabular}{lcccccc@{\hspace{8pt}}cccccc}\toprule
 & \multicolumn{6}{c}{PanoRadar (18)} & \multicolumn{6}{c}{TextRadar (24)} \\
\cmidrule(lr){2-7}\cmidrule(lr){8-13}
Method & $r_{\log}$$\uparrow$ & $r_{\mathrm{lin}}$$\uparrow$ & MAE dB$\downarrow$ & RA corr$\uparrow$ & RA SSIM$\uparrow$ & RA PSNR$\uparrow$ & $r_{\log}$$\uparrow$ & $r_{\mathrm{lin}}$$\uparrow$ & MAE dB$\downarrow$ & RA corr$\uparrow$ & RA SSIM$\uparrow$ & RA PSNR$\uparrow$ \\
\midrule
RadarSplat~\cite{kung2025radarsplat} & n/a & n/a & n/a & 0.543 & 0.899 & 33.7 & n/a & n/a & n/a & 0.492 & 0.919 & 33.8 \\
Radar Fields~\cite{10.1145/3641519.3657510} & 0.700 & 0.519 & 11.02 & 0.565 & 0.696 & 30.5 & 0.719 & 0.461 & 10.87 & 0.511 & 0.604 & 27.0 \\
DART~\cite{huang2024dart} & 0.716 & 0.359 & 7.23 & 0.428 & 0.857 & 34.9 & 0.725 & 0.298 & 7.42 & 0.399 & 0.752 & 31.4 \\
\midrule
\textbf{PPS (ours)} & \textbf{0.826} & \textbf{0.930} & \textbf{5.40} & \textbf{0.947} & \textbf{0.991} & \textbf{50.2} & \textbf{0.785} & \textbf{0.851} & \textbf{6.32} & \textbf{0.907} & \textbf{0.979} & \textbf{46.0} \\
\bottomrule
\end{tabular}
}

\vspace{6pt}
\caption{\textbf{3D geometry} against LiDAR, means over sequences. P@$t$: share of the method's points within $t$\,cm of the LiDAR ground truth. F@$t$: harmonic mean of P@$t$ and coverage, the share of the radar-visible ground truth within $t$ of the points. CD: pooled RMS of both directed distances. HD: the larger of the two mean directed distances (cm). Coverage, initialization and baseline details are in Sec.~\ref{app:results:geometry}.}
\label{tab:geometry}
\footnotesize
\setlength{\tabcolsep}{2.6pt}
\resizebox{\linewidth}{!}{%
\begin{tabular}{lcccccccc@{\hspace{8pt}}cccccccc}\toprule
 & \multicolumn{8}{c}{PanoRadar (18)} & \multicolumn{8}{c}{TextRadar (24)} \\
\cmidrule(lr){2-9}\cmidrule(lr){10-17}
Method & P@5$\uparrow$ & F@5$\uparrow$ & P@10$\uparrow$ & F@10$\uparrow$ & P@25$\uparrow$ & F@25$\uparrow$ & CD$\downarrow$ & HD$\downarrow$ & P@5$\uparrow$ & F@5$\uparrow$ & P@10$\uparrow$ & F@10$\uparrow$ & P@25$\uparrow$ & F@25$\uparrow$ & CD$\downarrow$ & HD$\downarrow$ \\
\midrule
RadarSplat~\cite{kung2025radarsplat} & 0.024 & 0.020 & 0.059 & 0.050 & 0.156 & 0.124 & 180.2 & 203.7 & 0.023 & 0.020 & 0.057 & 0.049 & 0.157 & 0.126 & 167.2 & 189.8 \\
Radar Fields~\cite{10.1145/3641519.3657510} & 0.045 & 0.080 & 0.109 & 0.194 & 0.240 & 0.381 & 131.2 & 127.2 & 0.043 & 0.077 & 0.099 & 0.178 & 0.214 & 0.347 & 132.9 & 137.9 \\
DART~\cite{huang2024dart} & 0.036 & 0.065 & 0.079 & 0.144 & 0.184 & 0.306 & 192.1 & 188.9 & 0.034 & 0.062 & 0.074 & 0.134 & 0.173 & 0.289 & 175.0 & 179.4 \\
\midrule
\multicolumn{17}{l}{\emph{Signal processing}} \\
Coherent BP~\cite{pieraccini2017arcsar} & 0.298 & 0.411 & 0.506 & 0.629 & 0.792 & 0.864 & 40.5 & 21.6 & 0.275 & 0.365 & 0.469 & 0.584 & 0.779 & 0.862 & 37.6 & 22.0 \\
Beamforming + CFAR~\cite{lai2024enabling} & 0.354 & 0.374 & 0.579 & 0.527 & 0.878 & 0.731 & 42.2 & 36.5 & 0.292 & 0.317 & 0.511 & 0.491 & 0.857 & 0.756 & 46.0 & 32.3 \\
\midrule
\textbf{PPS (ours)} & \textbf{0.474} & \textbf{0.486} & \textbf{0.694} & \textbf{0.707} & \textbf{0.911} & \textbf{0.908} & \textbf{29.0} & \textbf{14.1} & \textbf{0.444} & \textbf{0.475} & \textbf{0.653} & \textbf{0.685} & \textbf{0.885} & \textbf{0.906} & \textbf{24.7} & \textbf{13.4} \\
\bottomrule
\end{tabular}
}
\end{table*}

\begin{figure*}[t]
  \centering
  \includegraphics[width=\linewidth]{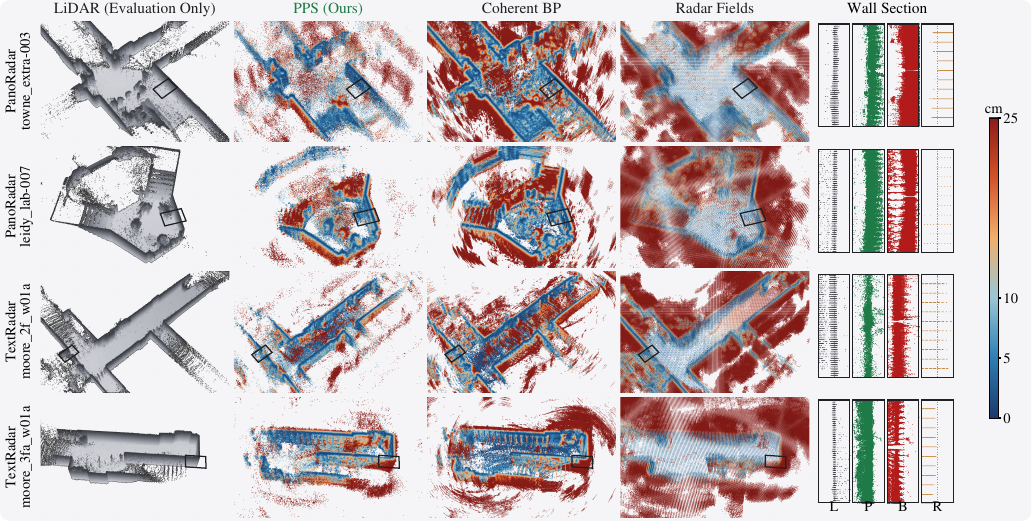}
  \caption{\textbf{3D geometry reconstruction} on two PanoRadar sequences (top two rows) and two TextRadar windows (bottom two rows). Each method's scored points (Table~\ref{tab:geometry}) are coloured by distance to the LiDAR ground truth (0--25\,cm); the LiDAR column is shaded by height; the ceiling is removed. Radar Fields occupancy is shown on a 10\,cm grid. Wall Section: a 1\,m stretch of the boxed wall, across-wall offset ($\pm$0.4\,m) against height for LiDAR (L), PPS (P), coherent BP (B) and Radar Fields (R). Selection details are in Sec.~\ref{app:results:geometry}.}
  \label{fig:geometry}
\end{figure*}

\begin{figure*}[t]
  \centering
  \includegraphics[width=\linewidth]{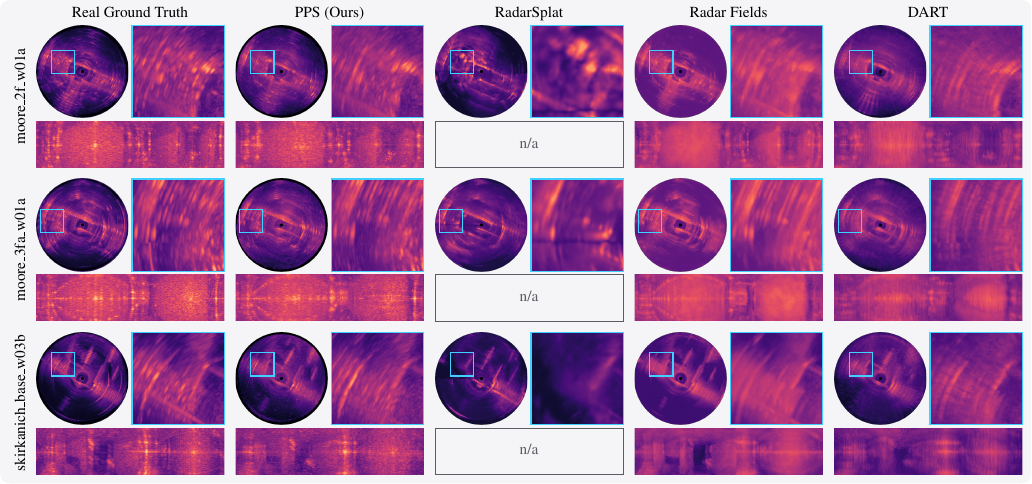}
  \caption{\textbf{Held-out views} on three TextRadar windows: one rotation each from another revisit pass, within 0.10\,m of the training path. Per method: the 360$^\circ$ range--azimuth image (left; radius 9.6\,m), a 3.7\,m zoom of the box (right) and the azimuth--elevation image (bottom), after the method's training gain, on one colour scale. n/a: RadarSplat renders range--azimuth images only. Selection details are in Sec.~\ref{app:results:heldout}.}
  \label{fig:heldout}
\end{figure*}

PPS represents the scene by oriented points $\{(\mathbf x_p, \mathbf n_p, \boldsymbol\theta_p)\}_{p=1}^{P}$ with a position, a normal and a material, each a scatterer of Eq.~\eqref{eq:adc}. As point splatting for forward-facing radars does~\cite{armouti2026d}, PPS does not synthesize the samples of Eq.~\eqref{eq:adc}. The range DFT of one return is the response $\Phi$ of the Hann window, centered at the return's fractional range bin and carrying its phase. PPS therefore pushes the range DFT inside the point sum and splats each point into the range profile of slot $k$ and channel $i$,
\begin{equation}
  \rho_{k,i}[m] = \sum_{p} A_{p,k}\,e^{\,j\varphi_{p,k,i}}\,\Phi\!\left(m-\nu_{p,k,i}\right),
  \label{eq:rangesplat}
\end{equation}
with $\nu_{p,k,i} = (d_{t,p,k}+d_{r,p,k,i})/(2\Delta R)$ the fractional range bin, $\Delta R$ the range bin size, $\Phi$ truncated to 15 taps, and $A_{p,k}$ and $\varphi_{p,k,i}$ the point's amplitude and phase (Sec.~\ref{sec:methods:fwd}). The range profiles are the output of the first step of Eq.~\eqref{eq:imaging}, so the elevation and azimuth steps of $\mathcal B$ turn them into the rendered image $H$. We optimize the positions $\mathbf x_p$, which set the range bins $\nu_{p,k,i}$ through the distances to each channel's antennas.

\subsection{Rendering in the Focused Domain}
\label{sec:methods:splat}

Eq.~\eqref{eq:rangesplat} splats every point at every slot that sees it, about 24k range taps per point and rotation on PanoRadar, and $\mathcal B$ sums some 300 slots for every beam; a fit renders up to 391 rotations. Splatting points into $H$ directly fails, because the kernel of Eq.~\eqref{eq:bkernel} changes with the row. A point stays defocused in the rows away from its elevation, which hold a median 11\% of its energy, and 44\% for points 30 to 45$^\circ$ from the horizon (Sec.~\ref{app:aperture:separable}). PPS instead splats each point into a focused volume, where it is compact, and returns that volume to the per-slot signal that $\mathcal B$ takes (Fig.~\ref{fig:focused}). It matches the per-slot render to a complex correlation of at least 0.95 at about a seventh of its cost (Sec.~\ref{app:splat:accuracy}).

\textbf{Focused volume.} PPS moves azimuth focusing ahead of the channel sum of Eq.~\eqref{eq:imaging}. Points with elevation cosine near $c_q$ and per-slot motion phase (ramp) near $\Omega_q$ form a group $q$, and one kernel focuses all of them,
\begin{equation}
  w_q[h,n] = \mathrm{hann}(h)\,e^{\,j\zeta_n c_q\cos(h\Delta\phi) - j\,\Omega_q h\,\lambda_0/\lambda_n},
  \label{eq:kernel}
\end{equation}
for $|h|\le 2h_{\max}$, with $\zeta_n = 4\pi r/\lambda_n$. It is the kernel of Eq.~\eqref{eq:bkernel} with the elevation cosine fixed at $c_q$, the travel term replaced by the group's ramp and twice the length. Unlike $w_{\eta,b}$, it does not depend on the beam, so focusing with it is a correlation along the slots. Within its group, it is a matched filter that cancels a point's orbit and motion phase. The rendered volume $\Pi_q[b,i,m]$ holds the returns of group $q$ per beam $b$, channel $i$ and range bin $m$.

\textbf{Splatting.} As EWA splatting places each footprint after the projective warp~\cite{zwicker2002ewa}, PPS places each footprint after focusing. A point's footprint is the kernel-weighted sum of its returns over the slots that see it,
\begin{equation}
  F_p[b] = \sum_{k} w_q[k-b,0]\,A_{p,k}\,e^{\,j2\pi f_0(D_{p,k}-D_{p,k_p})/c_0},
  \label{eq:footprint}
\end{equation}
with $D_{p,k}$ the two-way path from slot $k$ and $k_p$ the bearing slot, the slot that faces the point; we evaluate the sum on every 8th slot (Sec.~\ref{app:splat:approx}). Each point then splats its footprint, its channel phases and the range taps of Eq.~\eqref{eq:rangesplat},
\begin{equation}
  \Pi_q[b,i,m] = \sum_{p\in q}\bar S_p\,F_p[b]\,e^{j\psi_{p,i}}\,\Phi\!\left(m-\nu_p\right),
  \label{eq:precursor}
\end{equation}
where $\bar S_p = e^{j2\pi f_0 D_{p,k_p}/c_0}$ is the bearing slot's carrier phase, and $\psi_{p,i}$ and $\nu_p$ are its channel phases and range bin.

\textbf{Unprocessing.}\label{sec:methods:image} Along the slots, $\Pi_q$ is the correlation of the group's per-slot signal $s^{(q)}$ with $w_q$, so a deconvolution returns that signal. Because $w_q$ depends on $\lambda_n$, we take $\Pi_q$ back to chirp samples with an inverse range DFT first. A Wiener-type deconvolution by the kernel's frequency response $\widetilde W_q$ then recovers the per-slot signal of Eq.~\eqref{eq:adc} on every third (PanoRadar) or second (TextRadar) slot,
\begin{equation}
  \hat s = \mathcal F_b^{-1}\Bigl[\sum_q M_q\,\frac{\overline{\widetilde W_q}\;\widehat{\Pi_q}}{|\widetilde W_q|^2+\gamma^2}\Bigr],
  \label{eq:deconv}
\end{equation}
where $\widehat{\cdot}$ is the DFT along beams, $\gamma$ a small ridge and $M_q$ a mask that keeps the beam frequencies within 0.85\,rad per slot on PanoRadar (1.275 on TextRadar) of the group's ramp $\Omega_q$, the band its points occupy. The deconvolution unprocesses~\cite{brooks2019unprocessing} the rendered volume back to raw data, and splatting with $w_q$ and dividing by its frequency response mirror the interpolation and scaling steps of non-uniform FFTs~\cite{fessler2003nufft}. $\mathcal B$ then forms the image from $\hat s$ on those slots, without its range window, which $\Phi$ already applied:
\begin{equation}
  H = \mathcal B\Bigl(\sum_q \mathcal D_q\,\Pi_q\Bigr),\qquad \Pi_q = \mathcal W_q\,s^{(q)},
  \label{eq:factor}
\end{equation}
with $\mathcal W_q$ correlation with $w_q$ and $\mathcal D_q$ its inverse on the band of $q$. As in deferred shading, the image-space stages run once on the volume rather than once per point.

\subsection{Amplitude and Phase}
\label{sec:methods:fwd}

\textbf{Amplitude.} Every splat of Eqs.~\eqref{eq:rangesplat} and~\eqref{eq:precursor} is weighted by the point's amplitude $A_{p,k}$, which carries the normals and the materials, and we optimize both through it. We compute $A_{p,k}$ with the radar rendering equation of prior radar renderers~\cite{mmIR2026, armouti2026d, armouti20264d}. It differs from the graphics rendering equation in its two-way spreading loss and complex path phase. Starting from the bistatic radar equation~\cite{skolnik2001introduction} with a spatially varying BSDF $f$, the power received over the receiver-centered hemisphere is
\begin{equation}
  P_r = \frac{P_t\lambda^2}{(4\pi)^2}\int_{\Omega_{rx}}\frac{G_t\,G_r\,f\cos\theta_t\,V}{R_t^2}\,\mathrm d\omega_r,
  \label{eq:rendering}
\end{equation}
with antenna gains $G_t$ and $G_r$, incidence angle $\theta_t$, distance $R_t$ to the transmitter and visibility $V$ (Sec.~\ref{app:render:derivation}). Because the integral runs over solid angle, the points are samples of the integrand and carry no area~\cite{armouti2026d}. Taking the square root of each term gives the amplitude of point $p$ at slot $k$,
\begin{equation}
  A_{p,k} = C\,\frac{G_{p,k}\sqrt{f_p\cos\theta_{t,p}}}{d_{t,p,k}},
  \label{eq:field}
\end{equation}
where $G_{p,k}$ is the TI MMWCAS element pattern of~\cite{mmIR2026, armouti2026d}. A visibility term $V_{p,k}$ culls points that face away from slot $k$ or lie outside its field of view (Sec.~\ref{app:render:field}).

\textbf{Material model.} Each point's BSDF blends a GGX specular lobe and a vMF glossy lobe~\cite{mmIR2026, armouti2026d, armouti20264d}, with the blend weight and roughness of the coherent SVBSDF~\cite{zhang2022csvbsdf, wei2024csvbsdf}, each weighted by an ITU-R~P.2040 slab reflection~\cite{armouti2026d},
\begin{equation}
  \begin{split}
  f_p &= \beta_{\mathrm{eff}}\,R_h\,f_{\mathrm{GGX}}(\boldsymbol\omega_t,\boldsymbol\omega_r;\mathbf n_p,\sigma_h)\\
  &\quad+ (1-\beta_{\mathrm{eff}})\,R_n\,f_{\mathrm{vMF}}(\boldsymbol\omega_t,\boldsymbol\omega_r;\mathbf n_p,\sigma_h,L_c),
  \end{split}
  \label{eq:bsdf}
\end{equation}
with the material $\boldsymbol\theta_p = (\varepsilon'_r,\varepsilon''_r,\sigma_h,L_c,\beta,\delta)_p$: complex permittivity, roughness, correlation length, lobe blend and slab thickness. $R_h$ and $R_n$ are the slab reflection powers at the half vector and the mean normal, and $\beta_{\mathrm{eff}}$ blends $\beta$ with the validity of each lobe (Sec.~\ref{app:bsdf_full}).

\textbf{Phase.}\label{sec:methods:phase} The phase of every splat is the carrier phase of the two-way delay, $\varphi_{p,k,i} = 2\pi f_0\tau_{p,k,i}$, and we do not optimize through it. The delay uses the exact distances from the point to each channel's transmitter and receiver, at the antenna heights of the radar's layout (Sec.~\ref{app:fmcw:mimo}). A sub-millimeter move of a point turns its carrier phase by a full cycle, so a loss on this phase is periodic in position with a period of $\lambda/2$. The render keeps every carrier phase, so its images show the same interference between nearby points as the real ones, but position gradients pass only through the range bins $\nu_{p,k,i}$ and the amplitude, as in~\cite{armouti2026d}.

\subsection{Optimization}
\label{sec:methods:objective}\label{sec:methods:init}

We fit the magnitudes of the real ground-truth radar images on two scales, log images $\ell$ at 512 azimuth columns and linear magnitudes. They keep the relative phases between slots and channels, which produce the interference between points, and drop the absolute phase, which drifts with calibration and pose errors above $\lambda/4 \approx 1$\,mm (Sec.~\ref{app:objective})~\cite{mmIR2026, armouti2026d, armouti20264d}. With $M = \sqrt{g^2|H|^2+\sigma^2}$, a learned gain $g$ and a thermal noise floor $\sigma^2$, the loss of one rotation is
\begin{equation}
  \mathcal L = \frac{1}{|\mathcal C|}\sum_{\mathcal C}\bigl(\ell(M)-\ell(|H^\star|)\bigr)^2
  \;+\;\lambda_1\,\frac{\sum_{\mathcal C}\bigl(M-|H^\star|\bigr)^2}{\sum_{\mathcal C}|H^\star|^2},
  \label{eq:objective}
\end{equation}
summed over all rotations, with $\mathcal C$ the cells beyond the near-range bins and $\lambda_1 = 0.03$. The log term fits dim structure and the noise floor, the linear term the bright returns, and neither is scale-invariant. Minimizing it moves points toward the scatterers that produce the returns and fits their materials. Points are initialized from radar detections and densified where the real image exceeds the render (Sec.~\ref{app:init}).

\section{Experiments}
\label{sec:exp}

\subsection{Setup}
\label{sec:exp:setup}

\textbf{Data, baselines and metrics.} We fit 18 PanoRadar sequences~\cite{lai2024enabling} from a single-chip radar and 24 TextRadar windows~\cite{lai20263doccupancylanguagefieldsmmwave} from a four-chip cascade, each window as its own sequence, and keep those whose radar and IMU poses agree with LiDAR odometry (Sec.~\ref{app:results:protocol}). Each fit uses every rotation of its sequence, so Table~\ref{tab:heatmap} scores the training views, as in~\cite{armouti2026d}. We compare with RadarSplat~\cite{kung2025radarsplat}, Radar Fields~\cite{10.1145/3641519.3657510} and DART~\cite{huang2024dart}, run from public code, and with coherent back-projection~\cite{pieraccini2017arcsar} and PanoRadar's beamforming with CA-CFAR detection~\cite{lai2024enabling}. LiDAR serves only for evaluation: one scorer compares every method's points with the same LiDAR ground truth. The supplement provides the baseline implementations, additional baselines and metrics (Sec.~\ref{app:results}), the ablations, and the runtime and peak memory of a fit on one GPU (Sec.~\ref{app:ablation}).

\subsection{Radar Image Reconstruction}
\label{sec:exp:heatmap}
PPS reproduces the real radar images more closely than every differentiable renderer, on all metrics of Tab.~\ref{tab:heatmap} and on both datasets. The margin is largest on $r_{\mathrm{lin}}$ and RA corr, which the strongest specular returns dominate: 0.930 and 0.947 on PanoRadar against at most 0.519 and 0.565. Where several scatterers share a cell, their returns add as complex numbers, so the cell's brightness depends on their relative phase, which PPS renders and the power-only baselines cannot. On PanoRadar, PPS places 97\% of the brightest real cells among its own brightest, against at most 84\% in the range--azimuth image and 65\% in the azimuth--elevation image for the baselines (Sec.~\ref{app:results:heatmap}, Fig.~\ref{fig:heatmap}). On $r_{\log}$, which also weights dim clutter, the margin is smaller (0.826 against at most 0.716). The same points give the geometry and the novel views below.

\subsection{3D Geometry Reconstruction}
\label{sec:exp:geometry}

PPS gives the most accurate geometry on both datasets (Tab.~\ref{tab:geometry}), with the highest precision and F-score at 5, 10 and 25\,cm and the lowest Chamfer and Hausdorff distances. The differentiable baselines fill the volume: Radar Fields covers 0.911 of the radar-visible ground truth on PanoRadar, but their precision at 10\,cm is at most 0.109.

Coherent back-projection, the strongest geometry baseline, covers more of the radar-visible ground truth than PPS (0.835 against 0.723 at 10\,cm on PanoRadar) because it keeps its sidelobes. Its precision is therefore 0.506 against our 0.694, and its F-score 0.629 against 0.707. Accumulating 10 rotations lowers its Chamfer distance to 32.3/27.8\,cm, still above our 29.0/24.7, and its F-score to 0.581/0.491, as each rotation adds its own sidelobes.

These results show that PPS needs no LiDAR or camera for initialization: self-initialization from its own radar detections is sufficient. Fitting raises the F-score at 10\,cm from 0.432 to 0.707 on PanoRadar and from 0.506 to 0.685 on TextRadar, past every baseline, and the log-image correlation from 0.450 to 0.826 and from 0.421 to 0.784 (Sec.~\ref{app:results:heatmap}). Matching the images alone does not give geometry. The differentiable renderers reach a log-image correlation of 0.70 to 0.73 but a precision at 10\,cm of at most 0.109, because power-only renders can explain the images without points near the scatterers.

In Fig.~\ref{fig:geometry}, PPS's walls lie on the LiDAR walls with few red points (more than about 20\,cm off), while coherent back-projection's walls are wider with red sidelobe streaks and Radar Fields scatters red points through the volume. PPS's render includes the radar's image formation, which spreads every return into sidelobes, so the fit explains each sidelobe through the point that causes it. Back-projection keeps sidelobes and surfaces alike as bright voxels.

\subsection{Novel View Synthesis}
\label{sec:exp:nvs}

\begin{table}[t]
\centering
\caption{\textbf{Held-out views} on TextRadar: 428 rotations of other passes, within 0.10\,m of the training path (Sec.~\ref{app:results:heldout}). Each method keeps its training gain. Metrics as in Table~\ref{tab:heatmap}, whose TextRadar columns are training views; means over windows.}
\label{tab:heldout}
\footnotesize
\setlength{\tabcolsep}{2.6pt}
\resizebox{\linewidth}{!}{%
\begin{tabular}{lcccccc}\toprule
Method & $r_{\log}$$\uparrow$ & $r_{\mathrm{lin}}$$\uparrow$ & MAE dB$\downarrow$ & RA corr$\uparrow$ & RA SSIM$\uparrow$ & RA PSNR$\uparrow$ \\
\midrule
RadarSplat~\cite{kung2025radarsplat} & n/a & n/a & n/a & 0.264 & 0.895 & 29.2 \\
Radar Fields~\cite{10.1145/3641519.3657510} & 0.682 & 0.400 & 11.12 & 0.458 & 0.609 & 27.0 \\
DART~\cite{huang2024dart} & 0.701 & 0.277 & 7.68 & 0.383 & 0.766 & 31.9 \\
\midrule
\textbf{PPS (ours)} & \textbf{0.703} & \textbf{0.463} & \textbf{7.48} & \textbf{0.579} & \textbf{0.936} & \textbf{38.5} \\
\bottomrule
\end{tabular}
}
\end{table}

Signal processing cannot produce radar images for new poses, so we compare novel views with the differentiable renderers only. Held-out views are rotations of other revisit passes of the same scene, a median 290 rotations away from the training rotations on an earlier or later pass, and 61\% were driven in the opposite direction. These 428 held-out views lie between training rotations, following the periodic hold-out of~\cite{kung2025radarsplat, armouti2026d}. No method is retrained, and each keeps the gain fitted on its training views (Sec.~\ref{app:results:heldout}).

PPS synthesizes the held-out views best on five of the six metrics (Tab.~\ref{tab:heldout}): RA corr 0.579 against at most 0.458, RA SSIM 0.936 against 0.895, PSNR 38.5 against 31.9\,dB, $r_{\mathrm{lin}}$ 0.463 against 0.400, and the lowest MAE. On $r_{\log}$ it is on par with DART, 0.703 against 0.701. The lead again comes from the bright returns. In Fig.~\ref{fig:heldout}, PPS places them at the right range, azimuth and elevation from unseen poses, as the same points recover the geometry (Sec.~\ref{sec:exp:geometry}).

PPS loses more than the baselines from training to held-out views (RA corr 0.907 to 0.579), as the point renderer of~\cite{armouti2026d} does on forward-facing radars (0.812 to 0.587). Most indoor surfaces reflect specularly at mmWave frequencies, so a return seen from one pose can vanish a few centimetres away. Real images of consecutive rotations, a median 0.20\,m apart, correlate at only 0.306, and returns that appear only between training rotations do not constrain the fit. PPS's RA corr accordingly falls from 0.608 on the held-out views closest to a training rotation to 0.563 on the farthest, and PPS leads at every distance (Sec.~\ref{app:results:heldout:detail}). Denser views along the trajectory would narrow this gap.

\section{Conclusion}
\label{sec:conclusion}
PPS renders the complex returns of a rotating mmWave radar through its own image formation. As the render follows the acquisition, fitting it to radar images moves points toward the scatterers that produce the returns, and better-placed points render better images: one fit improves radar reconstruction, novel views and geometry together, with no LiDAR or camera. It synthesizes held-out views better than differentiable renderers, and over 42 sequences from two radars its geometry is more precise and closer to LiDAR than that of renderers and signal processing.

\textbf{Limitations.} PPS renders direct reflection only and tests visibility without occlusion. Its poses come from the radar and an onboard IMU, it assumes constant motion within each rotation, and it does not model moving objects. On the single-chip radar, it resolves elevation only with eight channels. Optimizing positions through the carrier phase is left to future work.

\section*{Acknowledgments}
We thank Professor Mingmin Zhao, Haowen Lai and the WAVES Lab at the University of Pennsylvania for their efforts in collecting the PanoRadar and TextRadar data and for sharing access to the datasets.

This research is supported by the NVIDIA Academic Grant Program using NVIDIA H100 GPUs on NVIDIA Brev and the NVIDIA CUDA Toolkit. We thank NVIDIA Corporation for this support.

\section*{LLM Usage Statement}
We used Claude (Anthropic) to implement and edit code for the experiments and figures, to assist in writing and editing the text, and to give feedback on the methodology and experiments. The authors reviewed all AI-assisted work and take full responsibility for the content of this paper.
{
    \small
    \bibliographystyle{ieeenat_fullname}
    \bibliography{main}
}
\clearpage
\raggedbottom
\setcounter{dbltopnumber}{2}
\makeatletter
\expandafter\renewcommand\expandafter\section\expandafter{\expandafter\@fb@secFB\section}
\newcommand\@fb@secFB{\FloatBarrier\gdef\@fb@afterHHook{\@fb@topbarrier \gdef\@fb@afterHHook{}}}
\g@addto@macro\@afterheading{\@fb@afterHHook}
\gdef\@fb@afterHHook{}
\makeatother
\setcounter{equation}{0}\setcounter{table}{0}\setcounter{figure}{0}
\renewcommand{\theequation}{S\arabic{equation}}\renewcommand{\theHequation}{S\arabic{equation}}
\renewcommand{\thetable}{S\arabic{table}}\renewcommand{\theHtable}{S\arabic{table}}
\renewcommand{\thefigure}{S\arabic{figure}}\renewcommand{\theHfigure}{S\arabic{figure}}
\let\origresizebox\resizebox
\newsavebox{\fitbox}
\renewcommand{\resizebox}[3]{\sbox{\fitbox}{#3}\ifdim\wd\fitbox>#1\relax\origresizebox{#1}{#2}{\usebox{\fitbox}}\else\usebox{\fitbox}\fi}
\extrafloats{200}\maxdeadcycles=1000
\maketitlesupplementary
\appendix
\addtocontents{toc}{\protect\setcounter{tocdepth}{2}}
\setcounter{tocdepth}{2}
\tableofcontents

The supplement follows the order of Sec.~\ref{sec:methods}. Sec.~\ref{app:fmcw} reviews FMCW radar, Sec.~\ref{app:render} derives the radar rendering equation and the per-point field, Sec.~\ref{app:aperture} describes the rotating aperture, its image formation $\mathcal B$ and its resolution, and Sec.~\ref{app:splat} analyzes point splatting to focused range-azimuth. Sec.~\ref{app:assumptions} lists the modeling assumptions with their sensitivity, Sec.~\ref{app:objective} gives the noise floor, gain and objective, and Sec.~\ref{app:constants} the implementation constants. Tab.~\ref{tab:supp:symbols} lists the symbols.

\begin{table*}[t]
\centering\small
\caption{Symbol definitions. Values are in Tab.~\ref{tab:supp:constants}.}
\label{tab:supp:symbols}
\begin{tabular}{@{}ll@{\hspace{14pt}}ll@{}}
\toprule
Symbol & Meaning & Symbol & Meaning \\
\midrule
$p$, $\mathbf x_p$, $\mathbf n_p$, $\boldsymbol\theta_p$ & point, position, normal, material & $\eta$, $\vartheta_\eta$ & elevation row, row angle \\
$k$, $N_s$ & slot, slots per rotation & $a_i$, $w_{\eta,b}$ & steering vector, $\mathcal B$'s azimuth kernel \\
$\phi_k$, $\Delta\phi$ & slot angle $-k\Delta\phi$, slot step $2\pi/N_s$ & $b$, $\phi_b$ & beam (output slot), its angle $-b\Delta\phi$ \\
$r$, $\zeta$ & orbit radius, orbit phase scale $4\pi r/\lambda_0$ & $R_p$, $\phi_p$, $\vartheta_p$ & range, azimuth, elevation of point $p$ \\
$v_s$, $\chi$ & platform travel per slot, heading (per rotation) & $h$, $W$, $h_{\max}$ & slot offset, azimuth window $2h_{\max}{+}1$, half-width \\
$i$, $N_c$, $\kappa_i$ & channel, channels, height index & $q$, $c_q$, $\Omega_q$ & group, elevation cosine, slot ramp \\
$n$, $N_n$ & ADC sample, samples per chirp & $w_q$, $\widetilde W_q$, $\Pi_q$ & group kernel, its frequency response, rendered volume \\
$f_0$, $\mu$, $f_s$ & start frequency, chirp slope, sample rate & $s_{k,i}[n]$, $\hat s$ & per-slot signal, deconvolved signal \\
$f_n$, $\lambda_n$ & sample frequency $f_0+\mu n/f_s$, wavelength & $\gamma$ & deconvolution ridge \\
$B$, $\Delta R$ & bandwidth $\mu N_n/f_s$, range bin $c_0/(2B)$ & $K_v$, $U$ & slots that see a point, kept beams each side \\
$m$, $\nu$ & range bin, fractional range bin & $t_k$, $\Delta\nu_k$, $\overline{\Delta\nu}$ & footprint summand, range shift, its centroid \\
$c_0$ & speed of light & $N_f$ & padded DFT length along beams \\
$\tau_{p,k,i}$ & two-way delay $(d_{t,p,k}+d_{r,p,k,i})/c_0$ & $g$, $\sigma^2$ & system gain, thermal noise power \\
\bottomrule
\end{tabular}
\end{table*}

\section{FMCW mmWave radar primer}
\label{app:fmcw}

We summarize the FMCW signal chain, following Skolnik~\cite{skolnik2001introduction} and Richards~\cite{richards2014fundamentals}.

\subsection{Chirp and dechirped ADC samples}
\label{app:fmcw:chirp}
The radar transmits a chirp whose frequency rises linearly from $f_0 = 77$\,GHz at slope $\mu$. A scatterer at two-way path length $d$ returns the chirp after delay $\tau = d/c_0$. Mixing the received chirp with the transmitted one and low-pass filtering gives the complex beat signal, sampled at rate $f_s$ for $n = 0,\dots,N_n-1$,
\begin{equation}
  a[n] = A\,e^{\,j2\pi f_n\tau},\qquad f_n = f_0 + \mu n/f_s,
  \label{eq:supp:beat}
\end{equation}
where $A$ collects the antenna gains, the scattering and the path loss. The phase splits into a carrier term $2\pi f_0\tau$, fixed over the chirp, and a beat term $2\pi\mu\tau n/f_s$, linear in $n$. With $N_n = 256$ samples at $f_s = 5.12$\,MHz, the chirp sweeps $B = \mu N_n/f_s = 4.0$\,GHz, from 77 to 81\,GHz.

\subsection{Range profile and carrier phase}
\label{app:fmcw:range}
The Hann-windowed DFT of $a[n]$ over $n$ is the range profile. The beat term turns into a peak at fractional bin $\nu = d/(2\Delta R)$, with range bin $\Delta R = c_0/(2B) = 3.75$\,cm, and the DFT of the Hann window $\Phi$ spreads the peak over neighboring bins. The carrier phase stays on the peak, and it turns by a full cycle when $d$ changes by one wavelength, about 3.8\,mm. A path change of a tenth of a range bin therefore turns the carrier phase by about two cycles. Within one range bin, the carrier phase is the only record of where a scatterer sits, and the coherent sum of carrier phases is what makes neighboring scatterers interfere.

\subsection{TDM-MIMO and the virtual array}
\label{app:fmcw:mimo}
PanoRadar uses a TI AWR1843 radar mounted with its array vertical~\cite{lai2024enabling}. Two transmitters fire in turn (time-division multiplexing), and four receivers record each chirp, giving eight transmitter--receiver pairs. In the far field, the two-way path of the pair $(t,r)$ differs from a reference path by $(z_t + z_r)\sin\vartheta$ for a scatterer at elevation $\vartheta$. Each pair therefore acts as one virtual element at height $z_t + z_r$, and the eight virtual elements form a vertical uniform line at spacing $d_e = 1.9$\,mm, half a wavelength. We model element $i$ in the same way: its two-way path is the distance from the slot's phase center to the point plus the distance from the point to the height $z_i = (i-3.5)\,d_e$. PanoRadar orders the elements as $i = 4t + r$ for transmitter $t$ and receiver $r$ and steers them at a uniform 1.9\,mm. This places the two transmitters 7.6\,mm apart and the four receivers 1.9\,mm apart. Our model keeps the far-field phase of every element. In the near field, with $z_t$ and $z_r$ the offsets from the centers of the transmitter and receiver groups, the two-way path of pair $(t,r)$ changes by $-z_tz_r\cos^2\vartheta/R$ to second order. Across the eight elements this change is at most $3d_e^2/R$, which is 0.018\,rad of carrier phase at 1\,m and 0.054\,rad at 0.34\,m, the nearest range we fit.

TextRadar~\cite{lai20263doccupancylanguagefieldsmmwave} mounts a TI MMWCAS cascade of four chips on the same kind of rotating platform, with its array vertical. Its nine transmitters and sixteen receivers give 144 channels at 86 distinct heights on the 1.9\,mm grid, so its vertical aperture is about ten times PanoRadar's. We render each TextRadar channel with its own transmitter and receiver heights, so it needs no virtual-element model.

\subsection{Forward-facing arrays and rotating apertures}
\label{app:fmcw:forward}
A forward-facing radar forms its radar image with three DFTs: over the samples $n$ for range bin $m$, and over a fixed grid of virtual elements $(i_x, i_z)$ for azimuth $u$ and elevation $v$,
\begin{equation}
  H[u,v,m] = \sum_{i_x,i_z} e^{-j2\pi(u i_x/N_x+v i_z/N_z)}\,\rho_{i_x,i_z}[m],
  \label{eq:supp:ffimage}
\end{equation}
with $\rho_i[m] = \sum_n \mathrm{hann}(n)\,s_i[n]\,e^{-j2\pi nm/N_n}$ the range profile of channel $i$, the range step of Eq.~\eqref{eq:imaging}. Azimuth and elevation apply the same DFT along the two axes of the array, so a point's response in $H$ is a fixed kernel shifted to its range and angles, and radar point renderers splat each point into the range profiles before the angle DFTs~\cite{armouti2026d, armouti20264d}. A rotating radar keeps the range DFT and the elevation sum over its vertical channels, but replaces the azimuth DFT with a matched filter over the slots of its orbit (Sec.~\ref{sec:methods:adc}), because a DFT over the slots would smear a point in azimuth (Sec.~\ref{app:aperture:smear}). That filter depends on the elevation row and on the beam (if on a moving platform), so a point has no fixed kernel after image formation. This is why PPS splats before it (Sec.~\ref{app:aperture:separable}).

\section{Radar rendering with oriented points}
\label{app:render}

\subsection{From the radar equation to the rendering equation}
\label{app:render:derivation}
The bistatic radar equation gives the power received over the path $\mathrm{TX}\to\mathbf x\to\mathrm{RX}$ from a point target~\cite{skolnik2001introduction},
\begin{equation}
  P_r = \frac{P_t\,G_t\,G_r\,\lambda^2\,\sigma}{(4\pi)^3\,R_t^2\,R_r^2},
  \label{eq:supp:radar}
\end{equation}
with $\sigma$ the bistatic cross-section and $R_t, R_r$ the distances to the transmitter and receiver. We replace $\sigma$ by a spatially varying BSDF integrated over the surface~\cite{mmIR2026},
\begin{equation}
  \sigma = 4\pi\int f(\boldsymbol\omega_t,\mathbf x,\boldsymbol\omega_r)\cos\theta_t\cos\theta_r\,\mathrm dA,
  \label{eq:supp:sigma}
\end{equation}
with $\theta_t, \theta_r$ the angles between the surface normal and the directions to the transmitter and receiver. A surface element $\mathrm dA$ subtends the solid angle $\mathrm d\omega_r = \cos\theta_r\,\mathrm dA/R_r^2$ at the receiver. Substituting it into Eqs.~\eqref{eq:supp:radar} and~\eqref{eq:supp:sigma} cancels $R_r^2$ and $\cos\theta_r$. Adding visibility $V$ gives the rendering equation of prior radar renderers~\cite{mmIR2026, armouti2026d, armouti20264d},
\begin{equation}
  \begin{split}
  P_r &= \frac{P_t\lambda^2}{(4\pi)^2}\int_{\Omega_{rx}} L(\boldsymbol\omega_t,\mathbf x,\boldsymbol\omega_r)\,\mathrm d\omega_r,\\
  L &= \frac{G_t(\boldsymbol\omega_t)\,G_r(\boldsymbol\omega_r)\,f(\boldsymbol\omega_t,\mathbf x,\boldsymbol\omega_r)\cos\theta_t\,V(\mathbf x)}{R_t^2(\mathbf x)},
  \end{split}
  \label{eq:supp:rendering}
\end{equation}
with $\mathbf x$ the surface point seen along $\boldsymbol\omega_r$ and $\boldsymbol\omega_t$ the direction from the transmitter to $\mathbf x$.

\subsection{Discretization on oriented points}
\label{app:render:points}
We evaluate the integrand of Eq.~\eqref{eq:supp:rendering} once at each oriented point, with one solid-angle weight $\Delta\omega_p$ per point,
\begin{equation}
  \hat P_r = \frac{P_t\lambda^2}{(4\pi)^2}\sum_{p=1}^{P}\Delta\omega_p\,
  \frac{G_t\,G_r\,f_p\cos\theta_{t,p}\,V_p}{R_{t,p}^2}.
  \label{eq:supp:quadrature}
\end{equation}
PPS uses a uniform weight $\Delta\omega_p = \Delta\omega$, which joins the constant $C$ of Eq.~\eqref{eq:field}, so a point carries no area. The points are then samples of the integrand~\cite{armouti2026d}, and the fit explains a brighter region with more points or a brighter BSDF. A learned weight per point would make each point a surface patch of solid angle $\Delta\omega_p$, a surfel.

\subsection{Per-point field and phase}
\label{app:render:field}
The square root of each term of Eq.~\eqref{eq:supp:quadrature}, with the carrier and beat phases of Eq.~\eqref{eq:supp:beat} attached, is the field of point $p$ at slot $k$, element $i$ and sample $n$,
\begin{equation}
  s_{p,k,i}[n] = V_{p,k}\,C\,\frac{G_{p,k}\sqrt{f_p\cos\theta_{t,p}}}{d_{t,p,k}}\;e^{\,j2\pi f_n\tau_{p,k,i}},
  \label{eq:supp:field}
\end{equation}
which is the term of point $p$ in Eq.~\eqref{eq:rangesplat} before the range DFT. The per-slot signal is the coherent sum $s_{k,i}[n] = \sum_p s_{p,k,i}[n]$.

We place slot $k$ at
\begin{equation}
  \begin{split}
  \mathbf o_k &= k\,v_s\,(\cos\chi,\sin\chi,0) + r\,(\cos\phi_k,\sin\phi_k,0),\\
  \phi_k &= -k\Delta\phi,
  \end{split}
  \label{eq:supp:pose}
\end{equation}
with $v_s$ and $\chi$ the platform's travel per slot and its heading, estimated from the radar for each rotation with PanoRadar's Doppler method (for TextRadar, the dataset's released estimate). Then $d_{t,p,k} = \|\mathbf x_p - \mathbf o_k\|$ and $d_{r,p,k,i} = \|\mathbf x_p - \mathbf o_k - z_i\mathbf e_z\|$ are exact. $G_{p,k}$ is the two-way TI MMWCAS element pattern of~\cite{mmIR2026, armouti2026d} at the point's azimuth and elevation from the boresight of slot $k$. Because the board is mounted with its array vertical, the narrow E-plane of the pattern spans azimuth and the broad H-plane spans elevation.

We evaluate the BSDF once per point and rotation, with the array at the orbit center, and rescale it per slot by the exact $1/d_{t,p,k}$ and $G_{p,k}$. The transmitter moves at most $r = 7.7$\,cm over the slots that see a point, which turns the incidence direction by at most $\arctan(r/R)$: $4.4^\circ$ at $R = 1$\,m and $1.5^\circ$ at 3\,m. The approximation therefore matters only for points within about 1\,m.

$V_{p,k}$ keeps a point in slot $k$ when four conditions hold:
\begin{itemize}
  \item the point lies at least 0.1\,m in front of the array along the slot's boresight;
  \item its normal faces the slot;
  \item it lies within $30^\circ$ of boresight in azimuth, the null of the E-plane pattern;
  \item its range, at the slot that faces it, is below bin 240 (9.0\,m), where the receiver filter cuts off the received power.
\end{itemize}
The BSDF is double-sided, so the normal flips toward the transmitter.

\subsection{Validity of the range PSF splat}
\label{app:render:psf}
The range splat of Sec.~\ref{sec:methods:points} replaces the DFT of Eq.~\eqref{eq:supp:field} over $n$ with a 15-tap splat of the Hann response $\Phi$ at the fractional bin $\nu_{p,k,i}$. Two approximations enter. First, $\Phi$ is truncated to 15 taps, beyond which its sidelobes fall below $-62$\,dB of the peak~\cite{armouti2026d}. Second, the taps are read from a table on a grid of fractional offsets. The carrier phase is computed from the unrounded path, so rounding the bin moves only the support of the splat, not its phase. We compare the splat with the direct per-sample synthesis of Eq.~\eqref{eq:supp:field} followed by the DFT, on random scenes of 1k to 300k points, static and moving. The two agree to complex correlation 1.000000 and relative $L_2$ error $7.9\times10^{-4}$, and every elevation row of the final radar image agrees to 0.99998 or better.

\subsection{Full BSDF closed form}
\label{app:bsdf_full}
Each point's BSDF (Eq.~\eqref{eq:bsdf}) blends a specular and a glossy lobe~\cite{mmIR2026, armouti2026d, armouti20264d, wei2024csvbsdf}, each weighted by reflection from an ITU-R~P.2040 slab~\cite{armouti2026d}. The lobe parameters (permittivity, roughness, correlation length, blend weight) follow the CSVBSDF~\cite{zhang2022csvbsdf, wei2024csvbsdf}, and the GGX and vMF lobe shapes follow~\cite{mmIR2026, armouti2026d}; evaluated at $\lambda = 3.9$\,mm and wavenumber $\varkappa_0 = 2\pi/\lambda$.

\textbf{Slab reflection.} For incidence cosine $\cos\theta$ on a slab of permittivity $\varepsilon_r = \varepsilon'_r - j\varepsilon''_r$ and thickness $\delta$, let $a = \sqrt{\varepsilon_r - \sin^2\theta}$. The single-interface coefficients are $r_s = (\cos\theta - a)/(\cos\theta + a)$ and $r_p = (\varepsilon_r\cos\theta - a)/(\varepsilon_r\cos\theta + a)$. With the internal round trip $E = e^{-j2\varkappa_0\delta a}$, the slab coefficient is $\Gamma = r(1-E)/(1-r^2E)$ for each polarization~\cite{armouti2026d}. We project $\Gamma_s, \Gamma_p$ onto the element polarization, horizontal and perpendicular to the look direction because the board is rotated. $R_h$ is the resulting power at the half vector and $R_n$ at the mean normal.

\textbf{GGX specular lobe.} $f_{\mathrm{GGX}} = D\,G_{\mathrm{sh}}/(4\cos\theta_t\cos\theta_r)$ is a GGX microfacet lobe~\cite{walter2007microfacet}. $D$ is the GGX distribution with $\alpha = \sqrt{\max(4\pi\sigma_h/\lambda, 0.0025)}$ clamped to $[0.05, 0.95]$, and $G_{\mathrm{sh}} = 1/(1+\Lambda_t+\Lambda_r)$ is the joint Smith shadowing term with $\Lambda = (\sqrt{1+\alpha^2\tan^2\theta}-1)/2$.

\textbf{vMF glossy lobe.} $f_{\mathrm{vMF}} = \frac{\kappa}{4\pi\sinh\kappa}\exp\bigl(\kappa(\boldsymbol\omega_r\cdot\boldsymbol\omega_m - 1)\bigr)\,\epsilon_c$ is a von Mises--Fisher lobe about the mirror direction $\boldsymbol\omega_m$. Its concentration is $\kappa = \sqrt{L_c/\lambda}/(1+3\sigma_h/L_c)$, clamped to $[0.5, 10]$. The contrast factor $\epsilon_c = (|\varepsilon'_r - 1| + \varepsilon''_r)/5$ is clamped to $[0.2, 1]$.

\textbf{Lobe blend.} $\beta_{\mathrm{eff}} = w_{\mathrm{GGX}}/(w_{\mathrm{GGX}} + w_{\mathrm{vMF}})$, clamped to $[0.01, 0.99]$, with $w_{\mathrm{GGX}} = s_\theta\,\beta\,\mathrm{sig}(2(\varkappa_0L_c - 6))$ and $w_{\mathrm{vMF}} = (1-s_\theta)(1-\beta)\,\mathrm{sig}(10(0.3 - \varkappa_0\sigma_h))$. Here $\mathrm{sig}$ is the logistic function and $s_\theta = \mathrm{sig}(20(\cos\theta_t - 0.94))$ favors the GGX lobe near normal incidence.

\textbf{Parameterization.} We optimize unconstrained values $x$ and map them to $\varepsilon'_r = 1 + \mathrm{softplus}(x)$ and $\beta = 0.05 + 0.9\,\mathrm{sig}(x)$. The other four parameters are exponentials of clamped values, with ranges $\varepsilon''_r \in [9{\times}10^{-4}, 8.9{\times}10^{6}]$, $\sigma_h \in [0.11, 910]\,\mu$m, $L_c \in [45\,\mu\mathrm m, 7.4\,\mathrm m]$ and $\delta \in [0.9\,\mathrm{mm}, 7.4\,\mathrm m]$. Every point starts from the initialization of~\cite{armouti2026d}: $\varepsilon'_r = 5.31$ (concrete in ITU-R P.2040-1), $\varepsilon''_r = 0.0326$, $\sigma_h = 50\,\mu$m, $L_c = 5$\,mm, $\beta = 0.5$, $\delta = 15$\,cm, plus Gaussian noise of standard deviation 0.1 in $x$.

\section{The rotating aperture and its image formation}
\label{app:aperture}

\subsection{Acquisition geometry}
\label{app:aperture:geometry}
Slot $k$ of a rotation sits at $\mathbf o_k$ of Eq.~\eqref{eq:supp:pose}, and its channels sit above and below it. The chain needs $h_{\max} = (W-1)/2$ slots on either side of each output beam, so a rotation is rendered on the padded slots $k \in [-h_{\max}, N_s + h_{\max})$. The padded slots of a static capture ($v_s = 0$) repeat the rotation, and those of a moving capture continue the platform's travel.

\subsection{Image formation}
\label{app:aperture:chain}
$\mathcal B$ follows PanoRadar's image formation model, which forms the radar image in three steps~\cite{lai2024enabling}. Every step uses the wavelength $\lambda_n$ of each sample.\footnote{PanoRadar's Eq.~(12) writes the elevation term as $\exp(j4\pi h_a\sin\phi_d/\lambda)$ and gives a rotation radius of 8\,cm. We follow PanoRadar's released implementation and the dataset's parameters, which use the one-way term below on the 1.9\,mm virtual spacing and $r = 7.7$\,cm. The code also takes $\lambda_n$ from frequencies spaced evenly from 77 to 81\,GHz, which differ from the chirp's $f_n$ by at most 18\,MHz; the real ground truth passes through the same $\mathcal B$.}

\textbf{Elevation beamforming.} For each of 64 rows at angles $\vartheta_\eta$ spaced uniformly from $+45^\circ$ to $-45^\circ$,
\begin{equation}
  \begin{split}
  u_{\eta,k}[n] &= \frac{1}{N_c}\sum_{i}\overline{a_i(\vartheta_\eta,\lambda_n)}\,s_{k,i}[n],\\
  a_i(\vartheta,\lambda) &= e^{\,j2\pi\kappa_i d_e\sin\vartheta/\lambda},
  \end{split}
  \label{eq:supp:elev}
\end{equation}
with $\kappa_i = N_c-1-i$ for PanoRadar and $\kappa_i = -(t_i + r_i)$ for TextRadar, the sum of the channel's transmitter and receiver indices on the 1.9\,mm grid.

\textbf{Azimuth focusing.} For each row and each output beam $b \in [0, N_s)$ at the angle $\phi_b = -b\Delta\phi$ of slot $b$, the chain sums the $W$ slots around the beam,
\begin{equation}
  \begin{split}
  y_{\eta,b}[n] &= \sum_{h=-h_{\max}}^{h_{\max}} w_{\eta,b}[h,n]\,u_{\eta,b+h}[n],\\
  w_{\eta,b}[h,n] &= \mathrm{hann}_W(h)\,\mathrm{hann}_{N_n}(n)\exp\!\Bigl(j\frac{4\pi\cos\vartheta_\eta}{\lambda_n}\\
  &\quad\times\bigl[r\cos(h\Delta\phi) + (b+h)\,v_s\cos(\phi_b-\chi)\bigr]\Bigr).
  \end{split}
  \label{eq:supp:azimuth}
\end{equation}
$W$ is the odd number of slots nearest to a quarter rotation, 301 at $N_s = 1200$.

\textbf{Range DFT.} The radar image is $H_\eta[b,m] = \sum_n y_{\eta,b}[n]\,e^{-j2\pi nm/N_n}$, and PanoRadar's output is $\ell(|H|)$ resized from $N_s$ to 512 azimuth columns. Our reference implementation of $\mathcal B$ matches PanoRadar's image formation on recorded chirps to a relative $L_2$ error of $2\times10^{-7}$, and the fused kernels used in training to $5\times10^{-6}$. We implement the adjoint of $\mathcal B$ directly.

\subsection{Rotational smearing and its compensation}
\label{app:aperture:smear}
Consider a point at range $R_p$, azimuth $\phi_p$ and elevation $\vartheta_p$. To first order in $r/R_p$, its distance to slot $k$ is
\begin{equation}
  \begin{split}
  d_{t,p,k} \approx R_p &- r\cos\vartheta_p\cos(\phi_k - \phi_p)\\
  &- k\,v_s\cos\vartheta_p\cos(\phi_p - \chi),
  \end{split}
  \label{eq:supp:dist}
\end{equation}
so its two-way carrier phase traces a cosine across the slots. A plain DFT over slots spreads this cosine chirp over many beam frequencies~\cite{lai2024enabling}, which smears the point in azimuth. Eq.~\eqref{eq:supp:azimuth} multiplies each slot by the opposite phase. At the beam $\phi_b = \phi_p$ and the row $\vartheta_\eta = \vartheta_p$, the orbit term cancels the cosine and the travel term cancels the linear drift. The second-order term of the distance remains, and it leaves the phase
\begin{equation}
  \frac{2\pi r^2\cos^2\vartheta_p\,\sin^2(h\Delta\phi)}{\lambda_n R_p}
  \label{eq:supp:nearfield}
\end{equation}
across the window. At $h\Delta\phi = 30^\circ$, the null of the element pattern, Eq.~\eqref{eq:supp:nearfield} gives 2.4\,rad at $R_p = 1$\,m and 0.4\,rad at 6\,m. PanoRadar's chain does not compensate it, so the real ground-truth radar image focuses points near the radar less sharply. At neighboring beams the cancellation fails, and the Hann window shapes the azimuth response.

Our renderer needs no separate term for this smearing or its compensation. Because $s_{k,i}[n]$ in Eq.~\eqref{eq:supp:field} uses the exact distance to every slot, the rendered slot signal carries the same phase history as the recorded chirps, smearing included. $\mathcal B$ then focuses both in the same way, with the same residual smearing and the same window sidelobes.

\subsection{Why the chain is not separable per point}
\label{app:aperture:separable}
Eq.~\eqref{eq:supp:azimuth} depends on the row through $\cos\vartheta_\eta$. A point at elevation $\vartheta_p$ is focused only in the rows with $\cos\vartheta_\eta \approx \cos\vartheta_p$. In row $\eta$, relative to the row that matches its elevation, a point keeps the residual phase
\begin{equation}
  \frac{4\pi r}{\lambda_n}\,(\cos\vartheta_\eta - \cos\vartheta_p)\bigl(\cos(h\Delta\phi) - 1\bigr).
  \label{eq:supp:defocus}
\end{equation}
At $h\Delta\phi = 30^\circ$, where the element pattern ends the point's visibility, the residual is 33 to 35\,rad per unit of cosine mismatch from 77 to 81\,GHz. A point at $\vartheta_p = 0$ seen in the row $\vartheta_\eta = 30^\circ$, where the eight-element beamformer of Eq.~\eqref{eq:supp:elev} has its sidelobes, has a cosine mismatch of 0.13. It keeps 4.5\,rad of quadratic phase there and is defocused. Such defocused rows hold a median 11\% of a fitted point's energy, rising to 28\% and 44\% for points 20--30$^\circ$ and 30--45$^\circ$ from the horizon. The motion term also depends on the beam through $\cos(\phi_b - \chi)$, so the azimuth sum is not a correlation along the beam axis when the platform moves. Consequently, a per-point azimuth footprint built after Eq.~\eqref{eq:supp:elev} would need all 64 rows. Sec.~\ref{app:splat} splats each point before the elevation beamformer instead.

\subsection{Resolution and identifiability}
\label{app:resolution}

\textbf{Point spread function.} The rotating aperture resolves a point with three widths. In range and azimuth these follow the SAR impulse-response analysis~\cite{cumming2005digital}; in elevation, the array sets the width. In range, the Hann window gives a 3\,dB width of 1.44 bins, 5.4\,cm. In azimuth, the visible arc of the orbit spans the chord $2r\cos\vartheta_p\sin30^\circ$ across the look direction, so the focused beam is about $\lambda_0/(4r\cos\vartheta_p\sin30^\circ)$ wide, $1.45^\circ$ at the horizon. In elevation, the array gives $0.886\cdot2/N$\,rad for $N$ distinct heights: $12.7^\circ$ for PanoRadar ($N = 8$) and $1.2^\circ$ for TextRadar ($N = 86$).

\textbf{Near and far field.} PanoRadar's array has an aperture of $N_cd_e = 15$\,mm, so its Fraunhofer distance $2(N_cd_e)^2/\lambda_0 = 0.12$\,m lies inside the 0.34\,m near range: every fitted point is in the array's far field. The visible chord of the orbit spans 7.7\,cm, with Fraunhofer distance 3.0\,m. Points closer than about 3\,m therefore see the orbit in its near field~\cite{yanik2019near}, which is the residual phase of Eq.~\eqref{eq:supp:nearfield} that PanoRadar's chain leaves uncompensated.

\textbf{Elevation comes from the array alone.} The platform moves in the horizontal plane of the radar, $z = 0$. A point at height $z_p$ and horizontal distance $d^{\mathrm{xy}}_{p,k}$ from slot $k$ has $d_{t,p,k} = ((d^{\mathrm{xy}}_{p,k})^2 + z_p^2)^{1/2}$, so $\partial d_{t,p,k}/\partial z_p = z_p/d_{t,p,k}$ vanishes at $z_p = 0$. Parallax across slots and rotations therefore constrains $z_p$ only through $z_p^2$. The orbit term of Eq.~\eqref{eq:supp:dist} depends on $\cos\vartheta_p$, which is even in $\vartheta_p$. Both are blind to the sign of the elevation and weak near the horizon. The sign and the first-order information come from the element phases, which depend on $z_i\sin\vartheta_p$. For a uniform line of $N$ distinct heights at spacing $d_e$, a single scatterer and per-element signal-to-noise ratio $\mathrm{SNR}$, the Cram\'er--Rao bound on $u = \sin\vartheta_p$ from one slot is~\cite{vantrees2002optimum}
\begin{equation}
  \mathrm{var}(\hat u) \ge \frac{6}{\mathrm{SNR}\,N(N^2-1)\,(2\pi d_e/\lambda)^2},
  \label{eq:supp:crb}
\end{equation}
and $K_v$ slots with independent noise divide it by $K_v$. More rotations add slots, but not aperture in elevation, so elevation stays the weakest axis however many rotations are fitted.

\section{\texorpdfstring{Point splatting to focused 360$^\circ$ range-azimuth}{Point splatting to focused 360-degree range-azimuth}}
\label{app:splat}
Numbers in this section are PanoRadar's; TextRadar's chain constants, derived from its rig, are in Tab.~\ref{tab:supp:constants}.

\subsection{Groups, focusing kernels and rendered volumes}
\label{app:splat:classes}
A group $q$ holds the points that one focusing kernel can focus. It has two parameters: an elevation cosine $c_q$ and a slot ramp $\Omega_q$. The ramp is the carrier phase that the platform's travel adds per slot. For point $p$, we take it from the exact path at the two slots next to its bearing slot $k_p$,
\begin{equation}
  \begin{split}
  \Omega_p &= \frac{\pi f_0}{c_0}\bigl(D_p(k_p+1) - D_p(k_p-1)\bigr),\\
  D_p(k) &= \frac1{N_c}\sum_i \big(d_{t,p,k,i} + d_{r,p,k,i}\big).
  \end{split}
  \label{eq:supp:ramp}
\end{equation}
Each point joins the group with the nearest $c_q$ and $\Omega_q$, on two elevation cosines, 0.7 and 0.9, and a ramp grid of 0.6\,rad per slot. A static rotation has one ramp group, and a moving one has two to ten.

The focusing kernel $w_q$ of Eq.~\eqref{eq:kernel} focuses the orbit at elevation cosine $c_q$ and removes the ramp $\Omega_q$. Its Hann window spans $2W-1$ slots, and two of its choices matter. The ramp enters as $\Omega_q\lambda_0/\lambda_n$, a delay rather than a phase, because the platform's travel walks the range as well as the carrier phase. The doubled length widens the kernel's swept band by $\sqrt2$ (from $\sin45^\circ$ to $\sin90^\circ$, before the Hann taper) and keeps the deconvolution stable for ramp offsets up to 0.2\,rad per slot.

Within its group, a point's focused response peaks near its bearing slot. A ramp offset $\Omega_q - \Omega_p$ shifts the peak to
\begin{equation}
  b_p = k_p + \frac{\Omega_q - \Omega_p}{\zeta\,c_q\,\Delta\phi^2},\qquad \zeta = \frac{4\pi r}{\lambda_0},
  \label{eq:supp:center}
\end{equation}
where the stationary phase of the orbit term balances the residual ramp.

The rendered volume of group $q$ is the focusing kernel applied along the slots to the signal of the group,
\begin{equation}
  \begin{split}
  \Pi^\star_q[b,i,n] &= \sum_{|h|\le 2h_{\max}} w_q[h,n]\,s^{(q)}_{b+h,i}[n],\\
  s^{(q)}_{k,i}[n] &= \sum_{p\in q}s_{p,k,i}[n].
  \end{split}
  \label{eq:supp:precursor}
\end{equation}
The phase of $w_q$ is affine in $f_n$, so its dependence on $n$ is a delay of the range profile. Therefore Eq.~\eqref{eq:supp:precursor} is also a sum of range profiles, each shifted by the kernel's delay at offset $h$. Eq.~\eqref{eq:precursor} evaluates it in factored form (Sec.~\ref{app:splat:approx}).

\subsection{Accuracy and cost}
\label{app:splat:accuracy}
Dividing by $\widetilde W_q$ in Eq.~\eqref{eq:deconv} inverts the correlation exactly before the footprints are truncated, because correlation becomes multiplication in the frequency domain. With footprints truncated to $\pm11$ beams on a three-slot grid, the splat of Sec.~\ref{sec:methods:splat} matches the per-slot render through $\mathcal B$ to complex correlation 0.9949--0.9998 and log-image correlation 0.990--0.999 over the evaluation rotations of the 18 PanoRadar fits (TextRadar, 72 rotations: 0.953--0.9999 and 0.994--0.9996), and Tab.~\ref{tab:supp:prop} gives the error budget of each approximation. The position gradient matches the exact render's to a cosine of 0.89 to 0.99 on PanoRadar (median 0.96) and a median of 0.92 on TextRadar, against 0.9994 to 0.99995 for the per-slot route (Sec.~\ref{app:splat:grad}). The splat performs about 3.3k operations per point instead of the per-slot route's 24k, about a seventh, and runs $\mathcal B$ on a third of the slots (Sec.~\ref{app:splat:complexity}).

\subsection{Why the deconvolution is exact}
\label{app:splat:exact}\label{app:splat:prop}
\textbf{Proposition 1.} Let the rendered volumes be the untruncated sums of Eq.~\eqref{eq:supp:precursor}, and let $\widehat{\cdot}$ denote the DFT along the beam axis, zero-padded to a length $N_f$ of at least the number of padded slots plus $4h_{\max}$. Then for every group,
\begin{equation}
  \begin{split}
  \widehat{\Pi^\star_q}(\xi,i,n) &= \widetilde W_q(\xi,n)\,\widehat{s^{(q)}}(\xi,i,n),\\
  \widetilde W_q(\xi,n) &= \sum_h w_q[h,n]\,e^{j\xi h}.
  \end{split}
  \label{eq:supp:product}
\end{equation}
Wherever no $\widetilde W_q$ vanishes, Eq.~\eqref{eq:deconv} with $\gamma\to0$ and no band mask recovers $\hat s$ exactly. If this holds at every beam frequency $\xi$ and sample $n$, then $\hat s = s$ and $\mathcal B(\hat s) = \mathcal B(s)$.

\textbf{Proof.} With zero padding to $N_f$, the linear correlation in Eq.~\eqref{eq:supp:precursor} equals a circular one, and the correlation theorem gives Eq.~\eqref{eq:supp:product}. Dividing by $\widetilde W_q$ recovers $\widehat{s^{(q)}}$. Every point belongs to one group, so $\sum_q s^{(q)} = s$, and the inverse DFT returns $s$ on the padded slots. $\mathcal B$ is a fixed function of $s$, so $\mathcal B(\hat s) = \mathcal B(s)$. $\square$

The proposition does not depend on how the points are split into groups. The groups matter only for the truncation of Sec.~\ref{app:splat:approx}, because a point whose kernel matches its elevation and ramp has a compact focused footprint.

\textbf{Ridge and band mask.} Far from its band, $\widetilde W_q$ falls to about $10^{-9}$ of its peak, so the division needs the ridge $\gamma = 10^{-3}\max_\xi|\widetilde W_q|$ and a band mask $M_q$ that keeps $|\xi - \Omega_q| \le 0.85$\,rad per slot. The deconvolved group signal is then $M_q\,|\widetilde W_q|^2/(|\widetilde W_q|^2+\gamma^2)\,\widehat{s^{(q)}}$, which departs from $\widehat{s^{(q)}}$ in two ways. Inside the band, the relative error is $\gamma^2/(|\widetilde W_q|^2+\gamma^2) \le (\gamma/\min_{\mathrm{band}}|\widetilde W_q|)^2$. Over the dataset's rotations, $|\widetilde W_q|$ stays above 0.165 of its peak inside the band at all 256 frequencies, so this error is at most $3.7\times10^{-5}$. Outside the band, the mask removes the group signal. A point's slot signal occupies the beam frequencies $\Omega_p + \zeta c_p\Delta\phi\sin(\phi_k - \phi_p)$ over the slots that see it, which is $\Omega_p \pm 0.65\,c_p$ to $\Omega_p \pm 0.69\,c_p$\,rad per slot from 77 to 81\,GHz within the $30^\circ$ cone. With $|\Omega_p - \Omega_q| \le 0.3$ on the ramp grid, this support lies inside the band whenever $c_p \le 0.8$. Otherwise it leaves the band only near the null of the element pattern. We checked this on single points with the exact geometry and the TI pattern, at ranges of 1 to 6\,m, elevations of $0$ to $45^\circ$ and platform travel of 0 to $2.05\times10^{-4}$\,m per slot. For the group each point is assigned to, the mask removes at most $6.8\times10^{-4}$ of its energy. The worst case is $2.1\times10^{-2}$, for a ramp halfway between two groups at 1\,m on the fastest rotation. The mask is there because the rendered volume holds beams on every third slot, so its spectrum repeats (Sec.~\ref{app:splat:approx}). With untruncated rendered volumes, the deconvolved signal through $\mathcal B$ matches the per-slot render to complex correlation 1.000000, static and moving, for ridges from $10^{-4}$ to $10^{-2}$.

\textbf{Frequency response by stationary phase.} The summand of $\widetilde W_q(\xi,n) = \sum_h w_q[h,n]e^{j\xi h}$ has the phase $\zeta_n c_q\cos(h\Delta\phi) + (\xi - \Omega_q\lambda_0/\lambda_n)h$. It is stationary where $\zeta_n c_q\Delta\phi\sin(h^\star\Delta\phi) = \xi - \Omega_q\lambda_0/\lambda_n$, with second derivative $-\zeta_n c_q\Delta\phi^2\cos(h^\star\Delta\phi)$, and the stationary-phase approximation gives
\begin{equation}
  \begin{split}
  |\widetilde W_q(\xi,n)| &\approx \mathrm{hann}(h^\star)\sqrt{\frac{2\pi}{\zeta_n c_q\Delta\phi^2|\cos h^\star\Delta\phi|}},\\
  \sin(h^\star\Delta\phi) &= \frac{\xi - \Omega_q\lambda_0/\lambda_n}{\zeta_n c_q\Delta\phi}.
  \end{split}
  \label{eq:supp:wtilde}
\end{equation} Because the kernel spans $\pm 2h_{\max}$ slots, a quarter rotation each side, a stationary point exists for $|\xi - \Omega_q\lambda_0/\lambda_n| \le \zeta_n c_q\Delta\phi$. This half-band is 0.91\,rad per slot for $c_q = 0.7$ at 77\,GHz and 1.23 for $c_q = 0.9$ at 81\,GHz, so the mask half-width 0.85 lies inside it for both groups. Near the band edge, $h^\star$ approaches the end of the kernel, where the Hann taper makes $|\widetilde W_q|$ small. At $N_s = 1200$, against the exact DFT of the kernel, Eq.~\eqref{eq:supp:wtilde} matches the peak to $10^{-5}$ and the in-band magnitude to a median relative error of 0.1 to 0.2\%. It predicts an in-band minimum of 0.22 of the peak for $c_q = 0.7$ and 0.57 for $c_q = 0.9$, where the exact values are 0.21 and 0.57. The in-band condition number is at most 4.7 and 1.75, for ramps from 0 to 0.6\,rad per slot and all 256 frequencies.

\textbf{Error budget.} Let $\tilde s$ be the output of Eq.~\eqref{eq:deconv} with the ridge, the band mask and the truncated rendered volumes of Sec.~\ref{app:splat:approx}. Write $\tilde s - s$ as the sum of the changes that each step makes, applied in turn. By the triangle inequality, and to first order in the individual errors,
\begin{equation}
  \frac{\|\tilde s - s\|}{\|s\|} \lesssim \varepsilon_\gamma + \varepsilon_M + \varepsilon_F + \varepsilon_U + \varepsilon_8 + \varepsilon_\nu,
  \label{eq:supp:bound}
\end{equation}
with each $\varepsilon$ a relative $L_2$ error. Because $\mathcal B$ is linear, $\|\mathcal B(\tilde s) - \mathcal B(s)\| \le \|\mathcal B\|\,\|\tilde s - s\|$, and running $\mathcal B$ on every third slot adds a term $\varepsilon_3$. Each term is either in closed form or vanishes to leading order under a stated condition, and Tab.~\ref{tab:supp:prop} gives the condition, the prediction and the observed value. The terms add to a few percent in $L_2$. A relative error $\varepsilon$ gives a complex correlation of about $1-\varepsilon^2/2$, and on the final fits the per-rotation error is 2 to 10\% (0.03 to 1.0\% of the energy) on PanoRadar (Sec.~\ref{app:splat:accuracy}).

\begin{table*}[t]
\centering\small
\caption{Error budget of the focused splat. Energy shares are converted to relative $L_2$ errors by a square root. Single-point checks use the kernel of Eq.~\eqref{eq:kernel}, the exact slot geometry and a two-way amplitude $\cos^2(\pi\alpha/60^\circ)$ that falls to the pattern null at $\alpha = 30^\circ$, at ranges of 1, 3 and 6\,m and $c_p$ from 0.6 to 1.0.}
\label{tab:supp:prop}
\footnotesize
\begin{tabular}{@{}llll@{}}
\toprule
Term & Condition or closed form & Prediction & Observed \\
\midrule
$\varepsilon_\gamma$, ridge & $(\gamma/\min_{\mathrm{band}}|\widetilde W_q|)^2$ & $\le 3.7\times10^{-5}$ & -- \\
$\varepsilon_M$, band mask & support $\Omega_p \pm 0.65\,c_p$ inside $\Omega_q \pm 0.85$ & 0 for $c_p \le 0.8$ & energy $\le 6.8\times10^{-4}$ (assigned group) \\
$\varepsilon_F$, scalar footprint & element phases change little in the $30^\circ$ cone & small & correlation 0.99899 vs 0.99900 \\
$\varepsilon_U$, kept beams & half-width $\le 21$ slots for $|c_p - c_q| \le 0.1$ (Sec.~\ref{app:splat:lemma}) & 0 to leading order & energy $\le 5\times10^{-5}$ beyond $\pm33$ slots \\
$\varepsilon_8$, footprint stride & phase rate $\le 0.27 < \pi/8$\,rad per slot & 0 to leading order & $\le 9\times10^{-5}$ \\
$\varepsilon_\nu$, range walk & second-order remainder of $\Phi$ & $O(\mathrm{var}\,\Delta\nu_k)$ & $5\times10^{-4}$ to $1.8\times10^{-3}$ (fitted state) \\
$\varepsilon_3$, $\mathcal B$ stride & band $1.77 < 2\pi/3$\,rad per slot & 0 to leading order & $6.6\times10^{-4}$ to $1.1\times10^{-3}$ \\
\bottomrule
\end{tabular}
\end{table*}

\subsection{Why footprints are compact}
\label{app:splat:lemma}
Within its group, the focusing kernel is a matched filter for a point's orbit phase, so the point collapses into a few beams. A point with elevation cosine $c_p$ and ramp $\Omega_p$ in group $q$ has its footprint $F_p$ centered at the beam $b_p$ of Eq.~\eqref{eq:supp:center}, with half-width about $2\pi/(\zeta_0 c_q\Delta\phi) + (K_v/2)|c_p - c_q|/c_q$ slots.

Write the slot as $k = k_p + u$ and the beam as $b = b_p + \beta$. To first order in $r/R_p$ (Eq.~\eqref{eq:supp:dist}), the summand of Eq.~\eqref{eq:footprint} has the phase
\begin{equation}
  \begin{split}
  \Theta(u;\beta) = {}&\zeta_0\bigl[c_q\cos((u-\beta)\Delta\phi) - c_p\cos(u\Delta\phi)\bigr]\\
  &+ (\Omega_p - \Omega_q)\,u
  \end{split}
  \label{eq:supp:lemma}
\end{equation}
up to a constant, over the visible slots $|u\Delta\phi| \le 30^\circ$. If $c_p = c_q$ and $\Omega_p = \Omega_q$, then for small $\beta$, $\Theta \approx \zeta_0 c_q\Delta\phi\,\beta\sin(u\Delta\phi)$. The footprint is then a Fourier sum in $\sin(u\Delta\phi)$, which spans an interval of length one, so its mainlobe has its first null at $\beta_0 = 2\pi/(\zeta_0 c_q\Delta\phi)$: 6.9 slots for $c_q = 0.7$ and 5.4 for $c_q = 0.9$. If $c_p \ne c_q$, the phase is stationary in $u$ where $c_q\sin((u-\beta)\Delta\phi) = c_p\sin(u\Delta\phi)$, so slot $u$ maps to $\beta \approx u(c_q - c_p)/c_q$, and over the visible slots $|\beta| \le (K_v/2)|c_q - c_p|/c_q$. A ramp offset adds a linear phase that moves the stationary point by $(\Omega_q - \Omega_p)/(\zeta_0 c_q\Delta\phi^2)$, the shift of Eq.~\eqref{eq:supp:center}, without widening the footprint.

\textbf{Check.} On single points at 1, 3 and 6\,m, the 3\,dB width of $|F_p|$ is 5 to 7 slots for $c_p = c_q$ and 15 to 25 slots for $|c_p - c_q| = 0.1$, inside the predicted full width of $2\times16.5$ slots. With the two-way taper of Tab.~\ref{tab:supp:prop}, at most $5\times10^{-5}$ of the footprint's energy lies beyond $\pm33$ slots. With a hard cut at $30^\circ$ instead, 1.0 to 1.9\% does, because the cut adds sidelobes that the TI pattern, which falls to its null there, does not have.

\subsection{The approximations}
\label{app:splat:approx}
The untruncated rendered volume costs more than the per-slot render, because each point touches $2W-1$ slots per beam. We approximate it in five steps. The first two factor the splat, and the last three are the truncations of Sec.~\ref{sec:methods:splat}.

\textbf{Scalar footprint with frozen element phases.} We evaluate the eight element phases $e^{j\psi_{p,i}}$ and the range bins $\nu_{p,i}$ once, at the point's bearing slot, and sum one scalar channel across the slots, the footprint $F_p$ of Eq.~\eqref{eq:footprint}, with $A_{p,k}$ the amplitude of Eq.~\eqref{eq:supp:field} and $D_{p,k}$ the two-way path from the slot's phase center. Within the 30$^\circ$ cone, the element phases change little across the slots that see a point. On a fitted state, the scalar footprint reaches complex correlation 0.99899 with the per-slot render, against 0.99900 for the full eight-channel sum.

\textbf{First-order range walk.} Across the slots of the azimuth footprint $F_p$ (Eq.~\eqref{eq:footprint}), the range bin moves by the path change and by the kernel's delay $\Delta_h$. Writing $\Delta\nu_k$ for the total shift at slot $k$ and $t_k$ for the summand of Eq.~\eqref{eq:footprint}, a first-order expansion of $\Phi$ gives
\begin{equation}
  \begin{split}
  &\sum_k t_k\,\Phi(m-\nu-\Delta\nu_k)\\
  &\quad\approx F_p\,\Phi(m-\bar\nu) - j\,F_p\,\mathrm{Im}(\overline{\Delta\nu})\,\Phi'(m-\bar\nu),
  \end{split}
  \label{eq:supp:centroid}
\end{equation}
with the complex centroid $\overline{\Delta\nu} = \sum_k t_k\Delta\nu_k / \sum_k t_k$ and $\bar\nu = \nu + \mathrm{Re}(\overline{\Delta\nu})$. The imaginary part is needed because the kernel weights oscillate: without it, the footprint is $2\times10^{-2}$ off the exact one, and with it $5\times10^{-4}$ to $1.8\times10^{-3}$. When the column sum cancels and $|\overline{\Delta\nu}|$ exceeds 8 bins, we splat at $\nu$ without the shift.

\textbf{Why the azimuth footprint at $f_0$ suffices.} Eq.~\eqref{eq:footprint} uses $w_q$ at $n = 0$. Every phase in the summand $t_k$, the orbit and ramp terms of the kernel and the path term, is proportional to $f_n$. At frequency $n$, each term is therefore $t_k\,e^{j(f_n/f_0 - 1)\arg t_k}$, a delay of the slot's range profile, which is the range walk above. The footprint is thus wideband through the range walk, and its error is the walk's second-order remainder. On single points at 81\,GHz, the first-order walk matches the per-frequency footprint to $1\times10^{-3}$ to $8\times10^{-3}$ of its norm within $\pm33$ slots in 14 of 15 cases and to $3.9\times10^{-2}$ in one. The narrowband $\mathcal B'$ of Sec.~\ref{app:splat:roundtrip} differs: it applies $\lambda_0$ to the orbit phase before any cancellation, and that phase reaches $\zeta_0(1-\cos45^\circ) = 73$\,rad over the window, so the 5\% change of wavelength leaves up to 3.6\,rad.

\textbf{Every eighth slot.} Inside its group, the kernel cancels the orbit phase of a point, so the summand of Eq.~\eqref{eq:footprint} varies slowly across slots. We therefore sum every eighth slot and multiply by 8. For a beam within $\pm3U$ slots of $b_p$, the summand phase of Eq.~\eqref{eq:supp:lemma} changes per slot by at most $\zeta_0\Delta\phi\,(c_q\Delta\phi\cdot3U + |c_p - c_q|\sin30^\circ) = 0.27$\,rad, below the limit $\pi/8 = 0.39$\,rad, so the subsampled sum does not alias to leading order. Its remainder comes from the amplitude taper and is at most $9\times10^{-5}$ in our single-point checks.

\textbf{$\pm11$ beams on a three-slot grid.} We keep the beams within $\pm33$ slots of $b_p$, on every third slot. These are PanoRadar's values. TextRadar's longer arm and fewer slots per rotation make a point's azimuth phase advance faster per slot, so we derive a denser grid from the rig: $\pm15$ beams on every second slot, a band of $\pm1.275$\,rad per slot, and $\mathcal B$ on every second slot. The footprint's tails are the sidelobes of the cosine chirp under the Hann window, nearly the same for every range and elevation. Sec.~\ref{app:splat:lemma} bounds the footprint to $\pm21$ slots for $|c_p - c_q| \le 0.1$, so $\pm33$ slots leave a margin for these sidelobes.

\textbf{Two elevation groups.} With centers 0.7 and 0.9, every point with $c_p \ge 0.6$ ($|\vartheta_p| \le 53^\circ$) has $|c_p - c_q| \le 0.1$. Horizon points ($c_p = 1$) sit at the edge of the 0.9 group, with the same mismatch as points at $c_p = 0.8$, so a group at $c_q = 1$ would not lower the bound. Lowering it would need three groups at a spacing of 0.13, which raises the per-group cost (one inverse range DFT and one beam DFT pair per group) by half. Points steeper than $53^\circ$ join the 0.7 group with a larger mismatch, and their footprints reach beyond $\pm33$ slots at $c_p \lesssim 0.5$. On the fitted scenes, the worst elevation row of a rotation differs from the exact render by 0.5\% of its energy on average on PanoRadar (5.8\% on TextRadar), and the rows weighted by energy by 0.1\% (0.6\%).

\textbf{$\mathcal B$ on every third slot.} We deconvolve onto every third slot and run Eqs.~\eqref{eq:supp:elev} and~\eqref{eq:supp:azimuth} on those slots, still outputting every beam. The band mask before decimation keeps the out-of-band remainder of a truncated footprint from aliasing into the band. Decimation by three folds beam frequencies $2\pi/3 = 2.09$\,rad apart. The masked group signal spans at most 1.7\,rad per slot, and the azimuth kernel of Eq.~\eqref{eq:supp:azimuth} sweeps at most $\zeta_0\Delta\phi\sin(h_{\max}\Delta\phi) = 0.92$\,rad per slot over its $\pm45^\circ$ window. Their product spans at most 1.77\,rad per slot, below 2.09, so the sum over every third slot equals the full sum to leading order. The observed remainder, from the window's tails, is a relative error of $6.6\times10^{-4}$ to $1.1\times10^{-3}$ for the chain alone.

The fit adds three savings that drop only weak contributions. It skips a footprint column below $3\%$ of the noise level $\sigma$ in the radar image unless it holds at least 30\% of the point's strongest column, and a range tap below $3\%$ of $\sigma$. It merges a group holding less than 0.1\% of the points into its neighbor. It also drops the copy of a point across the rotation's seam unless that copy lies within 60 slots of the output beams. The first applies to the training renders only. The reported images use the group merge and the seam cut, but no column or tap mask.

\subsection{Complexity}
\label{app:splat:complexity}
Tab.~\ref{tab:supp:complexity} counts the work per rotation. The splat lowers the per-point cost from $K_vN_cT$ to $(2U{+}1)(N_cT + K_v/8)$, about 24k to 3.3k on PanoRadar ($N_c = 8$), and runs $\mathcal B$ on a third of the slots. It adds two transforms per group, whose cost does not depend on $P$. Each costs about $N_cN_nL\log L$ for $L$ beams, of order $10^7$ operations per group, against a saving of about $2\times10^4$ per point. The splat therefore pays off above about $10^3Q$ points per rotation, where $Q$ is the number of groups: two for a static rotation and up to twenty for a moving one. Our scenes hold $10^5$ to $10^6$ points.

\begin{table}[t]
\centering\small
\caption{Work per rotation. $P$ points, $K_v \approx 200$ visible slots, $N_c$ channels (8 or 144), $T = 15$ range taps, $U = 11$ kept beams each side, $Q$ groups, $N_\eta = 64$ rows, $W = 301$.}
\label{tab:supp:complexity}
\begin{tabular}{@{}lll@{}}
\toprule
Stage & Per-slot route & Focused splat \\
\midrule
Splat & $P K_v N_c T$ & $P(2U{+}1)(N_cT + K_v/8)$ \\
Per group & -- & $Q\cdot O(N_cN_nL\log L)$ \\
$\mathcal B$, azimuth & $N_\eta N_s W N_n$ & $N_\eta N_s W N_n/3$ \\
\bottomrule
\end{tabular}
\end{table}

The runtime table (Sec.~\ref{app:ablation}) gives the cost of each stage.

\subsection{Gradient of the splat}
\label{app:splat:grad}
The splat's position gradient flows through the amplitude $A_{p,k}$ (distance, pattern and BSDF), the range taps $\Phi(m-\nu)$ through tabulated derivatives, and the footprint $F_p$ through its summand. It omits five terms:
\begin{itemize}
  \item the change of the element phases $\psi_{p,i}$ and range bins $\nu_{p,i}$ away from the bearing slot, which the scalar footprint freezes,
  \item the second-order range walk,
  \item the jump when a point changes group,
  \item the jump when its bearing slot $k_p$ changes,
  \item the jump when its footprint moves on the three-slot beam grid.
\end{itemize}
The first two are smooth and analytic, so they can be restored. The last three make the forward model piecewise smooth in $\mathbf x_p$, and their jumps carry no gradient. The carrier phase $\bar S_p$ is held fixed in the backward pass, the subject of Sec.~\ref{sec:methods:phase}. We do not separate the contributions of the five omitted terms.

\subsection{Why the range IFFT and FFT are needed}
\label{app:splat:roundtrip}
The splat writes range bins, but $\widetilde W_q$ in Eq.~\eqref{eq:deconv} and every step of $\mathcal B$ depend on the wavelength $\lambda_n$ of each frequency, which spans 77 to 81\,GHz, 5\% of the carrier. We therefore take each rendered volume back to frequencies with an inverse range DFT, deconvolve and run $\mathcal B$ per frequency, and finish with the range DFT.

A narrowband $\mathcal B'$ with a single wavelength for all samples would commute with the range DFT and remove the round trip. We computed what it would cost. On one point target, $\mathcal B'$ keeps the azimuth and elevation widths within a few percent and the peak within about 1\,dB. However, it widens the range response by up to 41\% on along-track beams of a moving rotation. It also warps the range axis differently for each beam, by 7.5\,cm and up to 16\,cm on the fastest rotation. Its radar image would then no longer be PanoRadar's. The round trip with its adjoint costs about 1.3\,ms per rotation and iteration, 6 to 7.5\% of the forward and backward pass, so we keep the exact $\mathcal B$.

\section{Stated assumptions and their sensitivity}
\label{app:assumptions}
\begin{table*}[t]
\centering\footnotesize\setlength{\tabcolsep}{3.5pt}
\caption{Implementation constants. Values spanning both columns hold for both datasets. LR: learning rate; offset: the learned range offset; inliers: distance to a plane.}
\label{tab:supp:constants}
\begin{tabular}[t]{@{}>{\raggedright\arraybackslash}p{0.175\textwidth}ll@{}}
\toprule
Constant & PanoRadar & TextRadar \\
\midrule
\multicolumn{3}{@{}l}{\emph{Radar}} \\
Orbit radius $r$ & 7.7\,cm & 10.5\,cm \\
Slots per rotation $N_s$ & 1164--1251 & 971--1049 \\
Slot step $\Delta\phi$ & ${\approx}0.3^\circ$ & ${\approx}0.35^\circ$ \\
Orbit phase scale $\zeta$ & 249\,rad & 339\,rad \\
Channels $N_c$ (heights) & 8 & 144 (86) \\
Height spacing $d_e$ & \multicolumn{2}{l}{1.9\,mm} \\
$f_0$, $\mu$, $f_s$ & \multicolumn{2}{l}{77\,GHz, 79.95\,MHz/$\mu$s, 5.12\,MHz} \\
Band, samples $N_n$ & \multicolumn{2}{l}{77--81\,GHz, 256} \\
Bandwidth $B$, range bin $\Delta R$ & \multicolumn{2}{l}{4.0\,GHz, 3.75\,cm} \\
\addlinespace[2pt]
\multicolumn{3}{@{}l}{\emph{Image formation $\mathcal B$}} \\
Elevation rows & \multicolumn{2}{l}{64, $\pm45^\circ$} \\
Azimuth window $W$ & 301--305 & 251--253 \\
Output columns & \multicolumn{2}{l}{512} \\
\addlinespace[2pt]
\multicolumn{3}{@{}l}{\emph{Rendering}} \\
Range taps $T$ & \multicolumn{2}{l}{15} \\
Frustum & \multicolumn{2}{l}{$\pm30^\circ$, 0.1--9.0\,m} \\
\bottomrule
\end{tabular}\hfill
\begin{tabular}[t]{@{}>{\raggedright\arraybackslash}p{0.175\textwidth}ll@{}}
\toprule
Constant & PanoRadar & TextRadar \\
\midrule
\multicolumn{3}{@{}l}{\emph{Focused splat}} \\
Elevation groups $c_q$ & \multicolumn{2}{l}{0.7, 0.9} \\
Ramp grid & \multicolumn{2}{l}{0.6\,rad/slot} \\
Slots that see a point $K_v$ & \multicolumn{2}{l}{${\approx}200$} \\
Kept beams $\pm U$ & $\pm11$ & $\pm15$ \\
Beam grid, $\mathcal B$ in the render & every 3rd slot & every 2nd slot \\
Footprint sum & \multicolumn{2}{l}{every 8th slot} \\
Ridge $\gamma$ & \multicolumn{2}{l}{$10^{-3}\max|\widetilde W_q|$} \\
Band mask & $\pm0.85$\,rad/slot & $\pm1.275$\,rad/slot \\
\addlinespace[2pt]
\multicolumn{3}{@{}l}{\emph{Fit}} \\
Densify voxel, rotations & \multicolumn{2}{l}{5\,cm, 3} \\
Densify elevation offsets & $0, \pm3, \pm6^\circ$ & $0, \pm1.2^\circ$ \\
Densify rounds & 9, from it.\ 15, every 15 & 9, from it.\ 15, every 10 \\
Points per new cell & \multicolumn{2}{l}{${\le}64$} \\
LR position, normal, material & $10^{-3}$, $5{\cdot}10^{-3}$, $10^{-2}$ & $2{\cdot}10^{-3}$, $10^{-2}$, $2{\cdot}10^{-2}$ \\
LR gain, roughness, offset & \multicolumn{2}{l}{$10^{-2}$, $10^{-2}$, $2{\cdot}10^{-3}$} \\
LR warm-up & \multicolumn{2}{l}{5 it.\ from $0.3\times$} \\
LR decay & \multicolumn{2}{l}{flat to 150, cosine to $0.01\times$ at 300} \\
Gradient RMS clip & \multicolumn{2}{l}{1} \\
Roughness planes, inliers & \multicolumn{2}{l}{${\le}60$, 5\,cm} \\
Linear term $\lambda_1$ & \multicolumn{2}{l}{0.03} \\
Near range excluded & \multicolumn{2}{l}{9 bins (0.34\,m)} \\
\bottomrule
\end{tabular}
\end{table*}
Where $\mathcal B$ applies an assumption to both the render and the real ground truth, its error cancels in the comparison. Where it does not, the render inherits the error. We give the size of each effect.
\begin{itemize}
  \item \textbf{Platform motion.} The render and $\mathcal B$ use the per-rotation speed and heading $(v_s,\chi)$. A 1\% error in $v_s$ shifts a point's focused peak by about one slot at the fastest rotation ($v_s = 2.05\times10^{-4}$\,m per slot, Eq.~\eqref{eq:supp:center}). A platform turning at $30^\circ$/s rotates the frame by $3.75^\circ$ over the $W$-slot window. Our radar-native poses give each rotation its own position and heading (Sec.~\ref{app:ablation:pose}), so the remaining assumption is constant motion within a rotation. Estimating these errors from the data, as autofocus does for the phase errors they cause~\cite{wahl1994phase} and rolling-shutter bundle adjustment does for motion~\cite{hedborg2012rolling}, is future work.
  \item \textbf{Orbit radius.} PanoRadar's paper gives 8\,cm~\cite{lai2024enabling} and its released implementation 7.7\,cm. A 3\,mm error changes the orbit phase at the cone edge by $4\pi\Delta r(1-\cos30^\circ)/\lambda_0 = 1.3$\,rad.
  \item \textbf{TDM timing.} The two transmitters fire in turn within a slot, which adds a motion-dependent phase between their virtual elements~\cite{bechter2017compensation}; we place both chirps at the slot's pose. The arm moves at $2\pi rf = 0.87$\,m/s at 1.79\,Hz (1{,}207 slots of 0.463\,ms per rotation), so a separation of up to half a slot (0.23\,ms) shifts the transmitter by up to 0.2\,mm and the path by up to 0.1\,mm at the cone edge, 0.17\,rad of carrier phase between elements 0--3 and 4--7. The released data do not give the chirp spacing within a slot; back-to-back chirps would give 0.04\,rad.
  \item \textbf{Residual video phase.} The dechirped signal carries the phase $-\pi\mu\tau^2$, 0.9\,rad at 9\,m, which neither the render nor $\mathcal B$ models. It varies slowly with range and is nearly constant across the slots that see a point, so it shifts the phase of a range bin rather than its magnitude.
  \item \textbf{Range wrap-around.} The complex samples at $f_s = 5.12$\,MHz alias beat frequencies beyond $f_sc_0/(2\mu) = 9.6$\,m. The far plane excludes 9.0 to 9.6\,m, where the receiver filter attenuates the returns: on one PanoRadar sequence the power falls by 18\,dB between 9.0 and 9.3\,m. Returns beyond 9.6\,m fold onto near bins after the filter, and this folded energy is not visible above the noise.
  \item \textbf{Single-wavelength slab.} The slab is evaluated at $\lambda = 3.9$\,mm. For $\delta = 15$\,cm and $\sqrt{\varepsilon'_r} \approx 2.3$, its resonances repeat every $c_0/(2\delta\sqrt{\varepsilon'_r}) = 0.43$\,GHz, about nine across the band, and the back-face echo lies $2\delta\sqrt{\varepsilon'_r} = 69$\,cm behind the front face, which range bins resolve. For slabs thicker than about one range bin, the steady-state formula is an approximation; the fit allows $\delta$ up to 7.4\,m.
  \item \textbf{Antenna pattern.} We use the TI MMWCAS element pattern of~\cite{mmIR2026, armouti2026d}, rotated by $90^\circ$ as the board is mounted. It was recorded on the TI MMWCAS cascade, the radar of TextRadar, so its transfer to PanoRadar's single chip is an assumption.
\end{itemize}

\section{Noise floor, gain and objective}
\label{app:objective}

\textbf{Thermal floor.} As in~\cite{armouti20264d}, we add a noise floor to the rendered output. Receiver noise adds to every slot signal a zero-mean complex Gaussian term independent of the scene. Its power after $\mathcal B$ adds to the signal power, so the expected power of a cell is $g^2|H|^2 + \sigma^2$. We compare the root of this expected power, $M = \sqrt{g^2|H|^2 + \sigma^2}$, with the real ground truth. We estimate $\sigma^2$ once per sequence, from its first rotation: the median power, at range bins 240 and beyond (past the receiver's cutoff), of the cells below the 40th percentile of its log image. We keep it fixed. The floor matters because most cells of the real ground-truth radar image hold noise only: without it, the log term of Eq.~\eqref{eq:objective} would push the render toward zero in those cells.

\textbf{Gain and range offset.} $\mathcal B$ and the receiver have no absolute calibration. We therefore learn one gain $g$, shared by all rotations and points, as $\log g$, like the receiver gain of~\cite{armouti20264d}. At the first iteration we initialize it by least squares on linear magnitude, and afterwards we optimize it with the other parameters. One learned range offset absorbs the radar's fixed cable and sampling delay. It starts at 10\,cm, the shift the initialization applies to each detection (Sec.~\ref{sec:methods:init}).

\textbf{Objective.} The objective compares magnitudes only, so it does not depend on the absolute phase of a cell. That phase changes by $2\pi$ for every $\lambda/2 \approx 1.9$\,mm of two-way path, and both the radar's fixed delay, which we learn only as a range offset, and the pose errors, 8.5\,cm median against LiDAR on TextRadar (Sec.~\ref{app:results:heldout}), exceed $\lambda/4 \approx 1$\,mm. Eq.~\eqref{eq:objective} has two terms. The log term applies the output map of PanoRadar's image formation, $\ell(x) = \tfrac13\log_{10}(x + 10^{-3})$ followed by the antialiased resize to 512 azimuth columns~\cite{lai2024enabling}, to both $M$ and $|H^\star|$. The linear term compares $M$ with $|H^\star|$ on the native azimuth grid, normalized by the real ground truth's energy. $\mathcal C$ excludes the first 9 range bins (0.34\,m).

\section{Implementation constants}
\label{app:constants}
Tab.~\ref{tab:supp:constants} lists the constants that the main paper names by symbol.

\section{Full results}
\setcounter{dbltopnumber}{0}\renewcommand{\dblfloatpagefraction}{1.01}%
\label{app:results}

\subsection{Datasets and evaluation protocol}
\label{app:results:protocol}
\textbf{Sequences.} We keep the sequences whose radar and IMU poses stay within 25\,cm (90th percentile) and 50\,cm (maximum) of LiDAR odometry and within $5.0^\circ$ of its heading (90th percentile). We relaxed the heading bound from $4.3^\circ$ after scoring. This gives 18 PanoRadar sequences and 24 TextRadar windows; each window is fitted as its own sequence. On TextRadar, every method, ours included, uses all 144 channels of the raw data.

\textbf{Ground truth.} The LiDAR ground truth is merged along each trajectory with LiDAR-only odometry and loop closure. A ground-truth point counts as radar-visible if it lies 0.34--9.6\,m from a radar pose, within $\pm45^\circ$ of its elevation, and no ground-truth voxel (5\,cm) blocks the ray from at least one of up to 24 such poses; the radar poses are the method's (radar and IMU). We score at thresholds of 5, 10 and 25\,cm.

\textbf{Cuts.} Before scoring, every cloud, ours included, loses the points more than 15\,cm below the floor, the densest 10\,cm height bin below the sensor of the voted maximum-per-direction detections (Sec.~\ref{app:results:baselines}), and, to account for near-field effects, the points within 0.34\,m of the radar's path, the polyline through the rotation centers of the radar and IMU poses, following prior radar renderers that exclude returns at or near the sensor~\cite{armouti2026d, mmIR2026}. No LiDAR enters either cut.

\subsection{Radar image reconstruction: all metrics}
\label{app:results:heatmap}
At initialization, before any fitting, the render reaches a log-image correlation of 0.450 (PanoRadar) and 0.421 (TextRadar) and a linear-amplitude correlation of 0.189 and 0.179 on each fit's five evaluation rotations, against 0.826, 0.784, 0.902 and 0.830 after fitting. The values are from the fit's evaluation at iterations 0 and 300; the fitted values agree with Tab.~\ref{tab:heatmap}.

\begin{figure*}[tp]
  \centering
  \includegraphics[width=\linewidth]{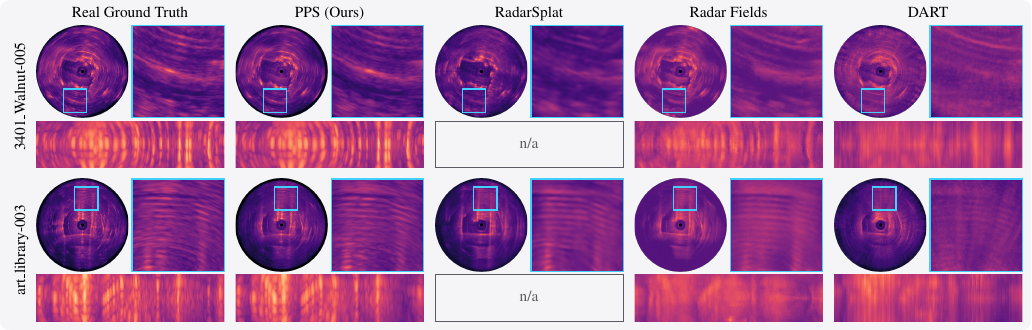}
  \caption{\textbf{Radar image reconstruction on every PanoRadar sequence} (part 1 of 3), one fitted rotation each: the rotation where the RA corr of PPS is the median over the sequence's fitted rotations. Layout, zoom box and colour scale are described in Sec.~\ref{app:results:heatmap}. n/a: RadarSplat renders range--azimuth images only. Every sequence is shown, sorted by name; per-row RA corr and $r_{\log}$ are in Tab.~\ref{tab:supp:gallery}.}
  \label{fig:supp:gallery:pano1}
  \label{fig:heatmap}%
\end{figure*}

\begin{figure*}[tp]
  \centering
  \includegraphics[width=\linewidth]{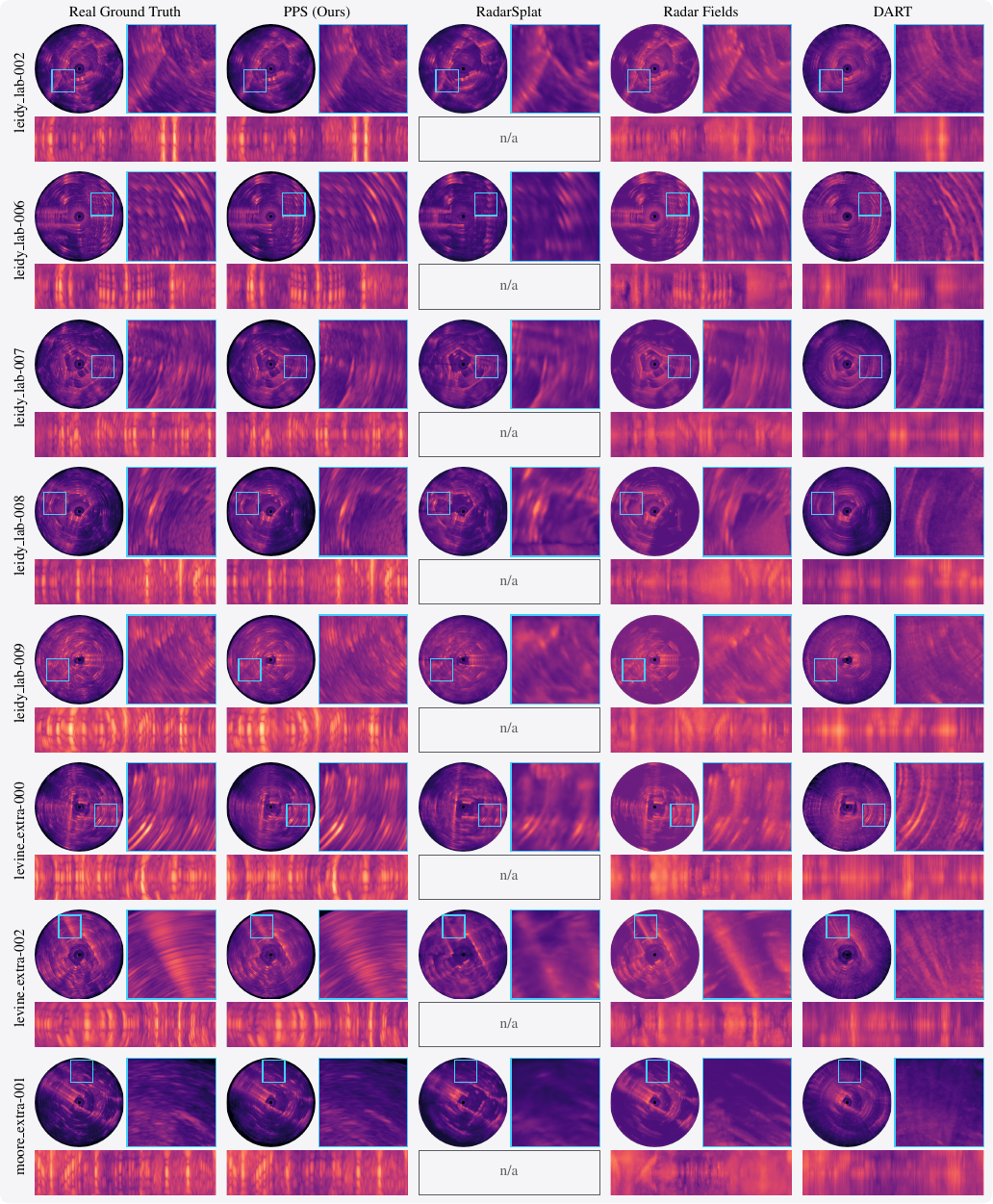}
  \caption{\textbf{Radar image reconstruction on every PanoRadar sequence} (part 2 of 3, continued from Fig.~\ref{fig:supp:gallery:pano1}).}
  \label{fig:supp:gallery:pano2}
\end{figure*}

\begin{figure*}[tp]
  \centering
  \includegraphics[width=\linewidth]{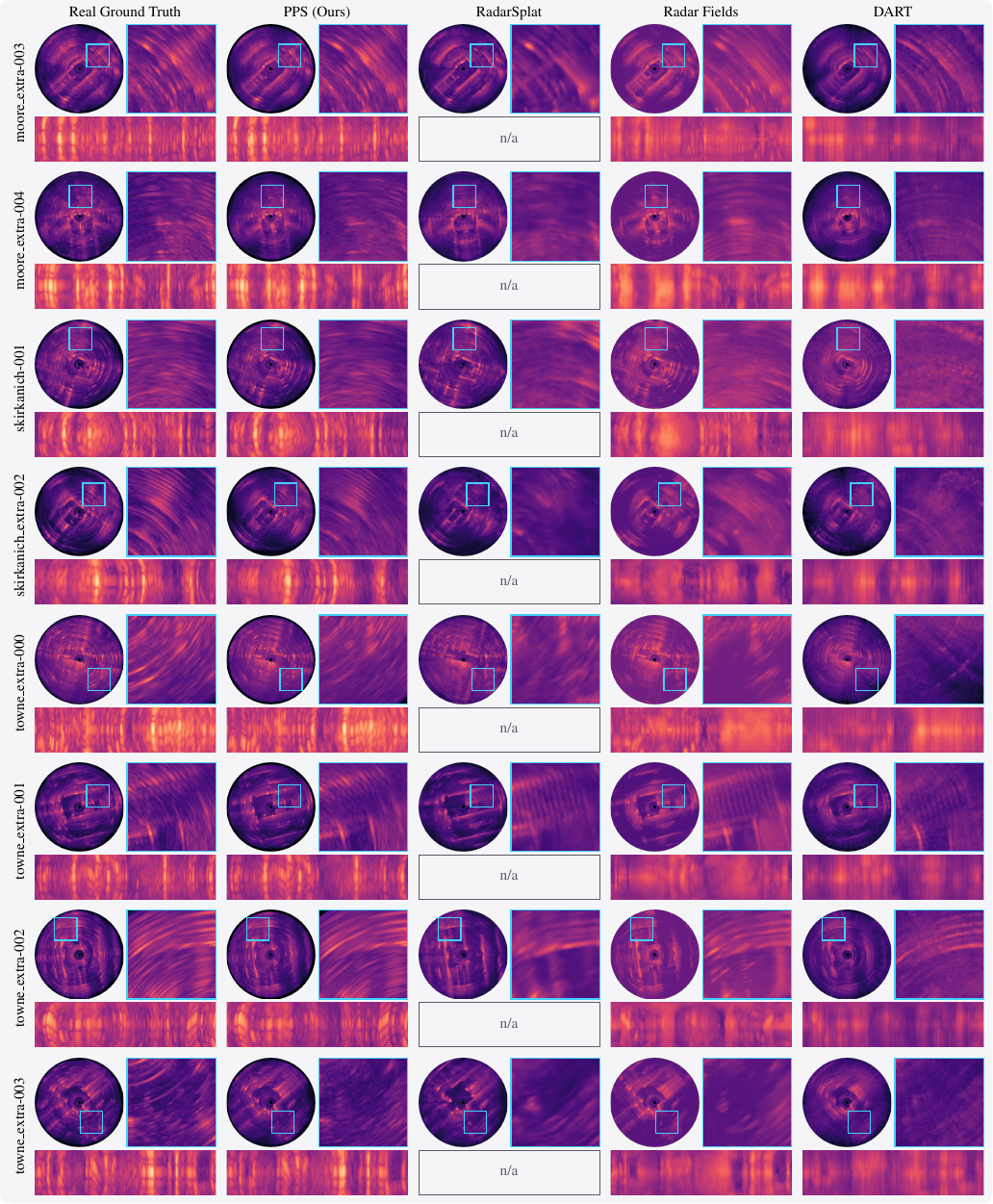}
  \caption{\textbf{Radar image reconstruction on every PanoRadar sequence} (part 3 of 3, continued from Fig.~\ref{fig:supp:gallery:pano1}).}
  \label{fig:supp:gallery:pano3}
\end{figure*}

\begin{figure*}[tp]
  \centering
  \includegraphics[width=\linewidth]{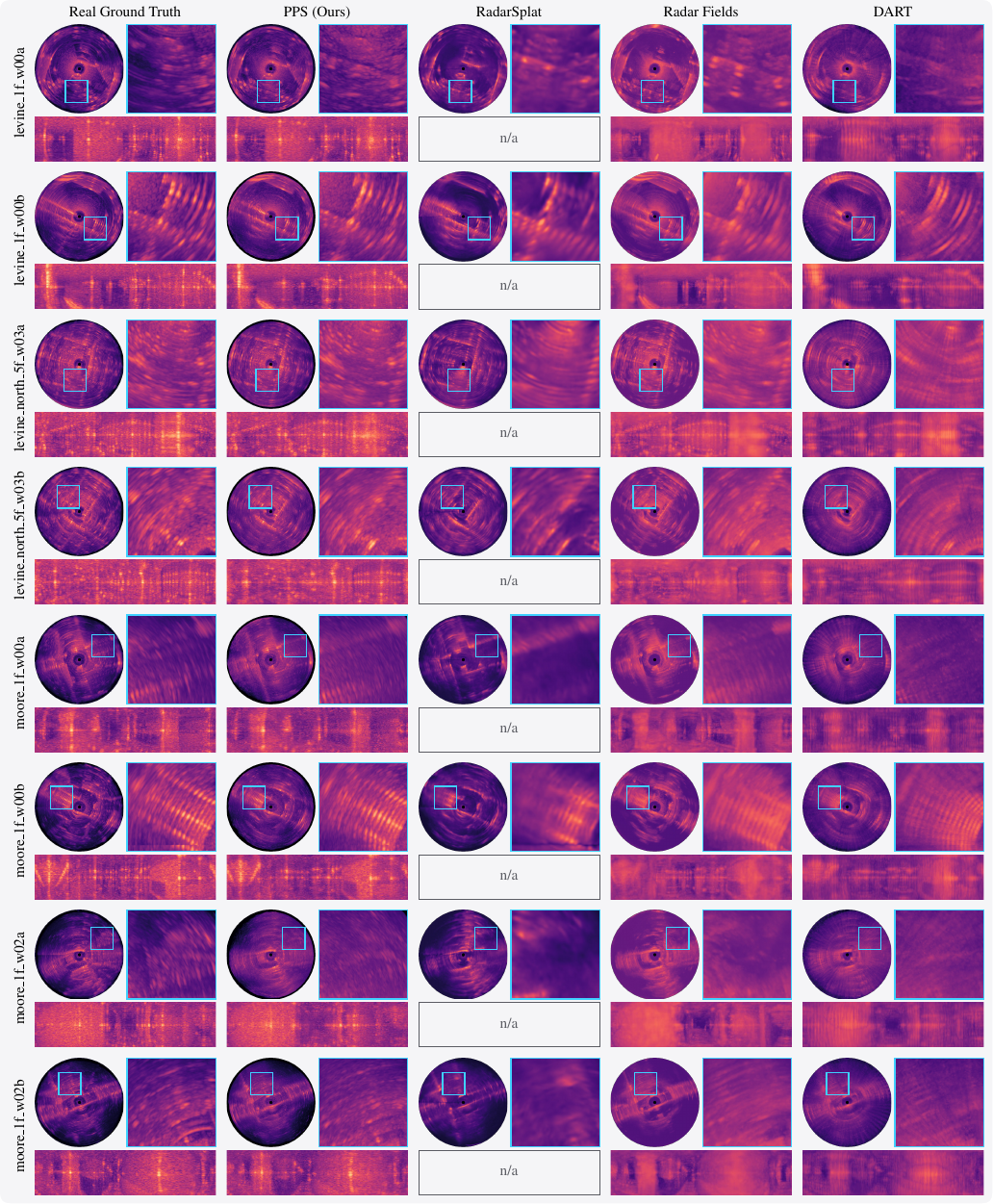}
  \caption{\textbf{Radar image reconstruction on every TextRadar window} (part 1 of 3), sorted by name. Rotation choice, cells, zoom boxes and colour scale as in Fig.~\ref{fig:supp:gallery:pano1}; per-row RA corr and $r_{\log}$ are in Tab.~\ref{tab:supp:gallery}.}
  \label{fig:supp:gallery:text1}
\end{figure*}

\begin{figure*}[tp]
  \centering
  \includegraphics[width=\linewidth]{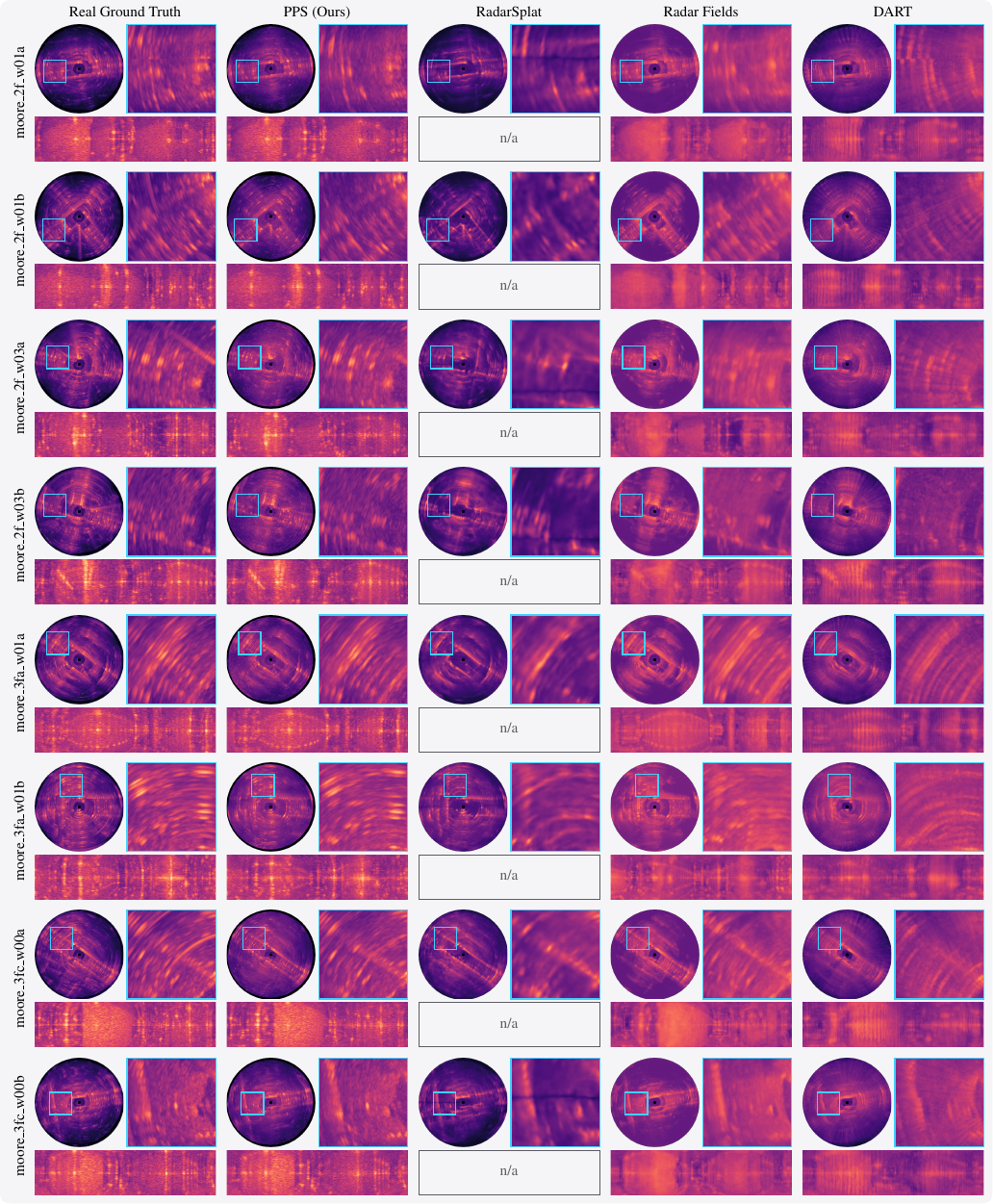}
  \caption{\textbf{Radar image reconstruction on every TextRadar window} (part 2 of 3, continued from Fig.~\ref{fig:supp:gallery:text1}).}
  \label{fig:supp:gallery:text2}
\end{figure*}

\begin{figure*}[tp]
  \centering
  \includegraphics[width=\linewidth]{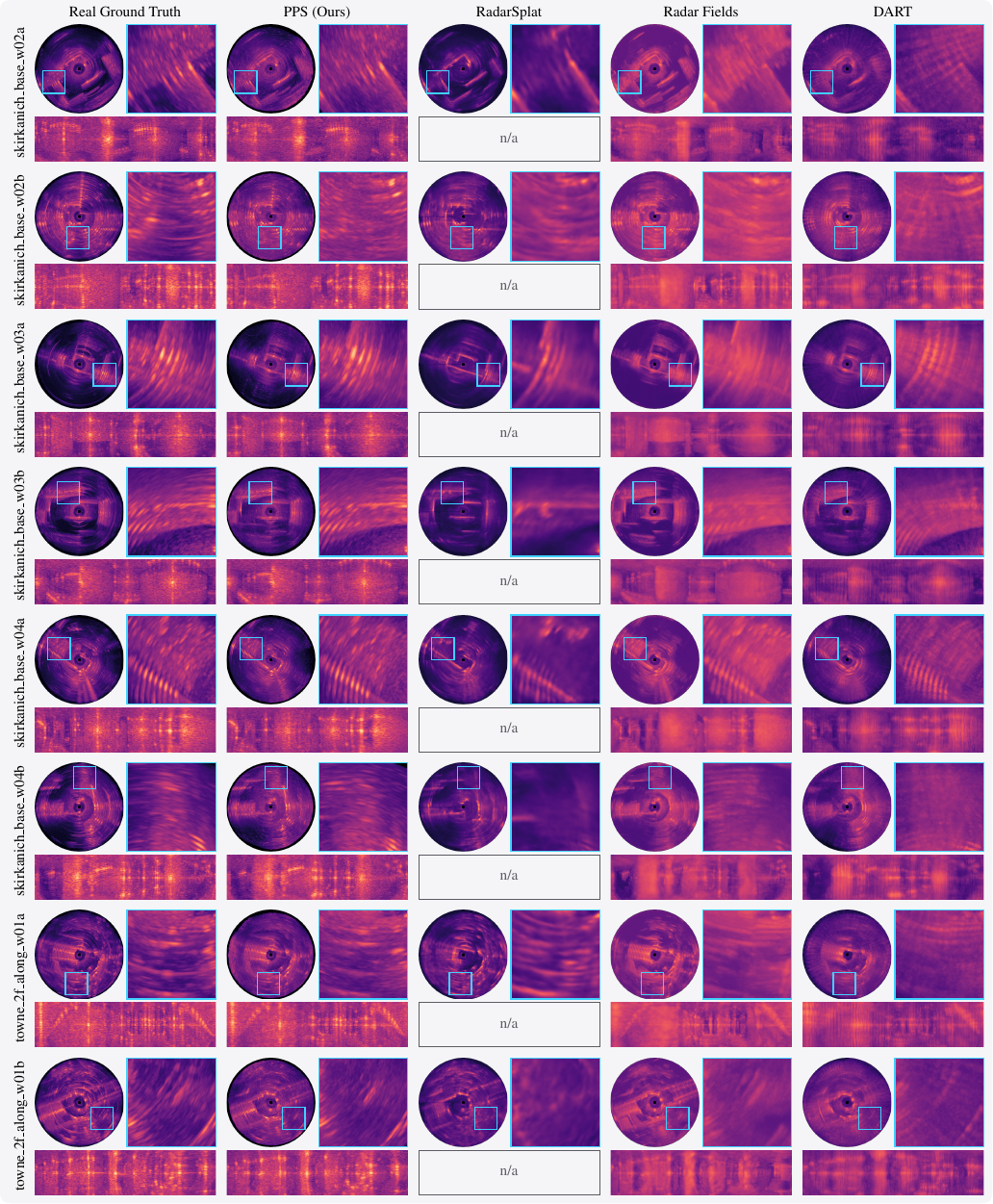}
  \caption{\textbf{Radar image reconstruction on every TextRadar window} (part 3 of 3, continued from Fig.~\ref{fig:supp:gallery:text1}).}
  \label{fig:supp:gallery:text3}
  \label{fig:supp:gallery:text4}
\end{figure*}

Tab.~\ref{tab:supp:hm_headline} gives the headline metrics, Tabs.~\ref{tab:supp:hm_ra_polar} and~\ref{tab:supp:hm_ra_cart} every metric of four families (ours, mmIR / 3DPS, 4DPS, 4DPS occupancy), and Tab.~\ref{tab:supp:hm_seq_rae_polar_a_log512_r} six metrics per sequence. Values are means over the sequences of each dataset.
Figs.~\ref{fig:supp:gallery:pano1}--\ref{fig:supp:gallery:text3} show one fitted rotation of every sequence and window. Per method, each row shows the 360$^\circ$ range--azimuth image (left; radar at the centre, radius 9.6\,m), a 3.7\,m zoom of the boxed region (right), and the azimuth--elevation image, the maximum over range (bottom). The zoom box is, among the windows inside the disc whose mean in the real ground truth is above the image median, the one where PPS's local correlation margin over the baselines is largest. Every cell shows $\ell$ of the image after the per-sequence gain of Table~\ref{tab:heatmap}, on one colour scale ($\ell$ from $-0.7$, dark, to $1.0$, bright).

\textbf{Bright returns.} The strongest specular returns dominate $r_{\mathrm{lin}}$ and RA corr. To check that each method places them, we take the brightest 1\% of cells of the real ground-truth image and count the share that lie among the method's own brightest 5\%, on every fitted rotation (3,424 PanoRadar, 1,849 TextRadar). PPS places 0.973 of them in the range--azimuth image and 0.967 in the azimuth--elevation image on PanoRadar, and 0.967 and 0.940 on TextRadar. Radar Fields places 0.844 and 0.531 on PanoRadar and 0.801 and 0.517 on TextRadar, and DART 0.710 and 0.650, and 0.651 and 0.608. RadarSplat, which renders range--azimuth images only, places 0.771 and 0.709 there. PPS leads on both images in every one of the 42 sequences and windows, and the gap is largest in the azimuth--elevation image.

\begin{table*}[tp]
\centering
\caption{\textbf{Radar image reconstruction, headline metrics} on every fitted rotation (main paper: the first four columns, with the RAE MAE in dB and the RA PSNR of the full tables). RAE: polar range--azimuth--elevation image; RA: range--azimuth image (Cartesian $399\times399$, 360$^\circ$, the mmIR / 3DPS view, for SSIM and corr; polar for $\rho$). $r_{\log}$ / $r_{\mathrm{lin}}$: Pearson $r$ after the per-sequence gain on the log512 / linear-amplitude image. SSIM, corr: mmIR / 3DPS, each image min--max normalized. $\rho$, $\rho_M$: 4DPS correlation and CFAR-masked occupancy correlation. Mean over sequences. RadarSplat is a 2D range--azimuth model: n/a for RAE.}
\label{tab:supp:hm_headline}
\scriptsize
\setlength{\tabcolsep}{2.4pt}
\resizebox{\linewidth}{!}{%
\begin{tabular}{lcccccc@{\hspace{8pt}}cccccc}\toprule
 & \multicolumn{6}{c}{PanoRadar (18)} & \multicolumn{6}{c}{TextRadar (24)} \\
\cmidrule(lr){2-7}\cmidrule(lr){8-13}
Method & RAE $r_{\log}$$\uparrow$ & RAE $r_{\mathrm{lin}}$$\uparrow$ & RA SSIM$\uparrow$ & RA corr$\uparrow$ & RA $\rho$$\uparrow$ & RAE $\rho_M$$\uparrow$ & RAE $r_{\log}$$\uparrow$ & RAE $r_{\mathrm{lin}}$$\uparrow$ & RA SSIM$\uparrow$ & RA corr$\uparrow$ & RA $\rho$$\uparrow$ & RAE $\rho_M$$\uparrow$ \\
\midrule
\multicolumn{13}{l}{\emph{Fitted radar renderers}} \\
RadarSplat~\cite{kung2025radarsplat} & n/a & n/a & 0.899 & 0.543 & 0.522 & n/a & n/a & n/a & 0.919 & 0.492 & 0.466 & n/a \\
Radar Fields~\cite{10.1145/3641519.3657510} & 0.700 & 0.519 & 0.696 & 0.565 & 0.543 & 0.481 & 0.719 & 0.461 & 0.604 & 0.511 & 0.481 & 0.428 \\
DART~\cite{huang2024dart} & 0.716 & 0.359 & 0.857 & 0.428 & 0.379 & 0.330 & 0.725 & 0.298 & 0.752 & 0.399 & 0.342 & 0.264 \\
\midrule
\multicolumn{13}{l}{\emph{Ours}} \\
\textbf{PPS (ours)} & \textbf{0.826} & \textbf{0.930} & \textbf{0.991} & \textbf{0.947} & \textbf{0.944} & \textbf{0.927} & \textbf{0.785} & \textbf{0.851} & \textbf{0.979} & \textbf{0.907} & \textbf{0.885} & \textbf{0.846} \\
\bottomrule
\end{tabular}
}
\end{table*}
\begin{table*}[tp]
\centering
\caption{\textbf{Radar image metrics, polar}: every metric of the four families, for the RA ($247\times512$) and the RAE ($247\times64\times512$) image. RS: RadarSplat; RF: Radar Fields. Mean over sequences.}
\label{tab:supp:hm_ra_polar}
\label{tab:supp:hm_rae_polar}
\scriptsize
\setlength{\tabcolsep}{2pt}
\resizebox{0.94\linewidth}{!}{%
\begin{tabular}{lcccc@{\hspace{4pt}}cccc@{\hspace{10pt}}cccc@{\hspace{4pt}}cccc}\toprule
 & \multicolumn{8}{c}{RA, polar ($247\times512$)} & \multicolumn{8}{c}{RAE, polar ($247\times64\times512$)} \\
\cmidrule(lr){2-9}\cmidrule(lr){10-17}
 & \multicolumn{4}{c}{PanoRadar (18)} & \multicolumn{4}{c}{TextRadar (24)} & \multicolumn{4}{c}{PanoRadar (18)} & \multicolumn{4}{c}{TextRadar (24)} \\
\cmidrule(lr){2-5}\cmidrule(lr){6-9}\cmidrule(lr){10-13}\cmidrule(lr){14-17}
Metric & RS & RF & DART & PPS & RS & RF & DART & PPS & RS & RF & DART & PPS & RS & RF & DART & PPS \\
\midrule
\multicolumn{17}{l}{\emph{A: ours, after the gain}} \\
MAE dB$\downarrow$ & 5.721 & 8.157 & 6.126 & \textbf{3.736} & 7.335 & 9.173 & 7.283 & \textbf{5.379} & n/a & 11.015 & 7.233 & \textbf{5.403} & n/a & 10.873 & 7.418 & \textbf{6.324} \\
NRMSE dB$\downarrow$ & 0.459 & 0.615 & 0.491 & \textbf{0.315} & 0.585 & 0.671 & 0.554 & \textbf{0.437} & n/a & 0.560 & 0.385 & \textbf{0.293} & n/a & 0.465 & 0.329 & \textbf{0.283} \\
$r$ dB$\uparrow$ & 0.792 & 0.803 & 0.775 & \textbf{0.909} & 0.735 & 0.824 & 0.786 & \textbf{0.869} & n/a & 0.694 & 0.715 & \textbf{0.823} & n/a & 0.708 & 0.723 & \textbf{0.782} \\
MAE lin$\downarrow$ & 0.717 & 0.877 & 0.795 & \textbf{0.312} & 1.122 & 1.393 & 1.224 & \textbf{0.633} & n/a & 0.332 & 0.282 & \textbf{0.143} & n/a & 0.182 & 0.161 & \textbf{0.115} \\
NRMSE lin$\downarrow$ & 0.840 & 0.827 & 0.911 & \textbf{0.291} & 0.874 & 0.864 & 0.923 & \textbf{0.436} & n/a & 0.847 & 0.922 & \textbf{0.328} & n/a & 0.879 & 0.946 & \textbf{0.495} \\
$r$ lin$\uparrow$ & 0.522 & 0.543 & 0.379 & \textbf{0.944} & 0.466 & 0.481 & 0.342 & \textbf{0.885} & n/a & 0.519 & 0.359 & \textbf{0.930} & n/a & 0.461 & 0.298 & \textbf{0.851} \\
MAE log512$\downarrow$ & 0.095 & 0.135 & 0.101 & \textbf{0.062} & 0.121 & 0.152 & 0.120 & \textbf{0.089} & n/a & 0.180 & 0.118 & \textbf{0.088} & n/a & 0.175 & 0.119 & \textbf{0.101} \\
NRMSE log512$\downarrow$ & 0.459 & 0.613 & 0.491 & \textbf{0.314} & 0.586 & 0.669 & 0.554 & \textbf{0.434} & n/a & 0.553 & 0.381 & \textbf{0.289} & n/a & 0.454 & 0.322 & \textbf{0.278} \\
$r$ log512$\uparrow$ & 0.792 & 0.805 & 0.775 & \textbf{0.909} & 0.735 & 0.826 & 0.786 & \textbf{0.870} & n/a & 0.700 & 0.716 & \textbf{0.826} & n/a & 0.719 & 0.725 & \textbf{0.785} \\
\midrule
\multicolumn{17}{l}{\emph{B: mmIR / 3DPS, min--max normalized}} \\
corr dB$\uparrow$ & 0.792 & 0.803 & 0.775 & \textbf{0.909} & 0.735 & 0.824 & 0.786 & \textbf{0.869} & n/a & 0.694 & 0.715 & \textbf{0.823} & n/a & 0.708 & 0.723 & \textbf{0.782} \\
PSNR dB$\uparrow$ & 18.37 & 13.92 & 19.72 & \textbf{22.66} & 16.45 & 15.31 & 19.52 & \textbf{22.55} & n/a & 10.90 & \textbf{18.81} & 16.32 & n/a & 12.86 & 17.35 & \textbf{18.27} \\
RMSE dB$\downarrow$ & 0.122 & 0.203 & 0.106 & \textbf{0.074} & 0.152 & 0.173 & 0.106 & \textbf{0.075} & n/a & 0.286 & \textbf{0.117} & 0.154 & n/a & 0.229 & 0.137 & \textbf{0.123} \\
SSIM dB$\uparrow$ & 0.439 & 0.313 & 0.344 & \textbf{0.581} & 0.408 & 0.366 & 0.340 & \textbf{0.510} & n/a & 0.123 & 0.270 & \textbf{0.356} & n/a & 0.148 & 0.272 & \textbf{0.280} \\
corr lin$\uparrow$ & 0.522 & 0.543 & 0.379 & \textbf{0.944} & 0.466 & 0.481 & 0.342 & \textbf{0.885} & n/a & 0.519 & 0.359 & \textbf{0.930} & n/a & 0.461 & 0.298 & \textbf{0.851} \\
PSNR lin$\uparrow$ & 29.62 & 27.61 & 31.14 & \textbf{46.81} & 29.95 & 24.23 & 28.20 & \textbf{42.63} & n/a & 34.38 & 37.01 & \textbf{53.27} & n/a & 33.09 & 37.18 & \textbf{55.82} \\
RMSE lin$\downarrow$ & 0.034 & 0.043 & 0.029 & \textbf{0.005} & 0.033 & 0.063 & 0.040 & \textbf{0.008} & n/a & 0.020 & 0.015 & \textbf{0.003} & n/a & 0.023 & 0.014 & \textbf{0.002} \\
SSIM lin$\uparrow$ & 0.854 & 0.703 & 0.791 & \textbf{0.986} & 0.878 & 0.554 & 0.655 & \textbf{0.966} & n/a & 0.877 & 0.853 & \textbf{0.994} & n/a & 0.852 & 0.835 & \textbf{0.996} \\
corr log512$\uparrow$ & 0.792 & 0.805 & 0.775 & \textbf{0.909} & 0.735 & 0.826 & 0.786 & \textbf{0.870} & n/a & 0.700 & 0.716 & \textbf{0.826} & n/a & 0.719 & 0.725 & \textbf{0.785} \\
PSNR log512$\uparrow$ & 18.70 & 14.28 & 19.63 & \textbf{23.00} & 16.79 & 15.69 & 19.25 & \textbf{22.55} & n/a & 11.09 & \textbf{18.82} & 16.41 & n/a & 12.93 & \textbf{18.19} & 17.98 \\
RMSE log512$\downarrow$ & 0.117 & 0.194 & 0.108 & \textbf{0.071} & 0.146 & 0.166 & 0.110 & \textbf{0.075} & n/a & 0.280 & \textbf{0.118} & 0.152 & n/a & 0.227 & \textbf{0.125} & 0.127 \\
SSIM log512$\uparrow$ & 0.440 & 0.317 & 0.340 & \textbf{0.581} & 0.410 & 0.370 & 0.335 & \textbf{0.507} & n/a & 0.125 & 0.273 & \textbf{0.357} & n/a & 0.149 & \textbf{0.286} & 0.279 \\
\midrule
\multicolumn{17}{l}{\emph{C: 4DPS, after the gain}} \\
NRMSE dB$\downarrow$ & 0.459 & 0.615 & 0.491 & \textbf{0.315} & 0.585 & 0.671 & 0.554 & \textbf{0.437} & n/a & 0.560 & 0.385 & \textbf{0.293} & n/a & 0.465 & 0.329 & \textbf{0.283} \\
PSNR dB$\uparrow$ & 22.22 & 19.58 & 21.62 & \textbf{25.41} & 20.60 & 19.32 & 20.98 & \textbf{23.09} & n/a & 18.26 & 21.53 & \textbf{23.89} & n/a & 18.70 & 21.71 & \textbf{23.02} \\
$\rho$ dB$\uparrow$ & 0.792 & 0.803 & 0.775 & \textbf{0.909} & 0.735 & 0.824 & 0.786 & \textbf{0.869} & n/a & 0.694 & 0.715 & \textbf{0.823} & n/a & 0.708 & 0.723 & \textbf{0.782} \\
SSIM dB$\uparrow$ & 0.388 & 0.292 & 0.284 & \textbf{0.558} & 0.337 & 0.256 & 0.262 & \textbf{0.431} & n/a & 0.247 & 0.251 & \textbf{0.416} & n/a & 0.306 & 0.281 & \textbf{0.334} \\
NRMSE lin$\downarrow$ & 0.840 & 0.827 & 0.911 & \textbf{0.291} & 0.874 & 0.864 & 0.923 & \textbf{0.436} & n/a & 0.847 & 0.922 & \textbf{0.328} & n/a & 0.879 & 0.946 & \textbf{0.495} \\
PSNR lin$\uparrow$ & 38.16 & 38.28 & 37.44 & \textbf{48.24} & 38.68 & 38.78 & 38.19 & \textbf{45.18} & n/a & 45.94 & 45.19 & \textbf{54.93} & n/a & 53.43 & 52.79 & \textbf{58.76} \\
$\rho$ lin$\uparrow$ & 0.522 & 0.543 & 0.379 & \textbf{0.944} & 0.466 & 0.481 & 0.342 & \textbf{0.885} & n/a & 0.519 & 0.359 & \textbf{0.930} & n/a & 0.461 & 0.298 & \textbf{0.851} \\
SSIM lin$\uparrow$ & 0.959 & 0.954 & 0.953 & \textbf{0.991} & 0.955 & 0.952 & 0.958 & \textbf{0.989} & n/a & 0.986 & 0.985 & \textbf{0.997} & n/a & 0.997 & 0.996 & \textbf{0.999} \\
NRMSE log512$\downarrow$ & 0.459 & 0.613 & 0.491 & \textbf{0.314} & 0.586 & 0.669 & 0.554 & \textbf{0.434} & n/a & 0.553 & 0.381 & \textbf{0.289} & n/a & 0.454 & 0.322 & \textbf{0.278} \\
PSNR log512$\uparrow$ & 22.14 & 19.53 & 21.54 & \textbf{25.38} & 20.50 & 19.25 & 20.90 & \textbf{23.05} & n/a & 18.37 & 21.63 & \textbf{24.02} & n/a & 19.02 & 22.02 & \textbf{23.30} \\
$\rho$ log512$\uparrow$ & 0.792 & 0.805 & 0.775 & \textbf{0.909} & 0.735 & 0.826 & 0.786 & \textbf{0.870} & n/a & 0.700 & 0.716 & \textbf{0.826} & n/a & 0.719 & 0.725 & \textbf{0.785} \\
SSIM log512$\uparrow$ & 0.387 & 0.291 & 0.282 & \textbf{0.557} & 0.336 & 0.255 & 0.260 & \textbf{0.429} & n/a & 0.253 & 0.256 & \textbf{0.421} & n/a & 0.322 & 0.296 & \textbf{0.347} \\
\midrule
\multicolumn{17}{l}{\emph{D: 4DPS occupancy, CFAR mask}} \\
$L_U$$\to$1 & 1.108 & 2.393 & 1.480 & \textbf{1.065} & \textbf{0.971} & 2.835 & 2.050 & 1.568 & n/a & 3.136 & 1.957 & \textbf{1.276} & n/a & 3.113 & 2.049 & \textbf{1.530} \\
$P_M$$\to$1 & 0.272 & 0.274 & 0.135 & \textbf{0.879} & 0.222 & 0.213 & 0.113 & \textbf{0.767} & n/a & 0.248 & 0.117 & \textbf{0.852} & n/a & 0.195 & 0.082 & \textbf{0.708} \\
$\rho_M$$\uparrow$ & 0.476 & 0.490 & 0.333 & \textbf{0.940} & 0.426 & 0.428 & 0.285 & \textbf{0.876} & n/a & 0.481 & 0.330 & \textbf{0.927} & n/a & 0.428 & 0.264 & \textbf{0.846} \\
$\sigma_U$$\to$1 & 2.164 & 3.251 & 4.060 & \textbf{1.311} & 2.050 & 3.843 & 4.588 & \textbf{2.020} & n/a & 3.089 & 4.877 & \textbf{1.837} & n/a & 3.058 & 4.565 & \textbf{2.859} \\
\bottomrule
\end{tabular}
}
\end{table*}

\begin{table*}[tp]
\centering
\caption{\textbf{Radar image metrics, Cartesian}: every metric of the four families, for the RA ($399\times399$, 360$^\circ$) and the RAE ($64\times399\times399$) image. RS: RadarSplat; RF: Radar Fields. Mean over sequences.}
\label{tab:supp:hm_ra_cart}
\label{tab:supp:hm_rae_cart}
\scriptsize
\setlength{\tabcolsep}{2pt}
\resizebox{0.94\linewidth}{!}{%
\begin{tabular}{lcccc@{\hspace{4pt}}cccc@{\hspace{10pt}}cccc@{\hspace{4pt}}cccc}\toprule
 & \multicolumn{8}{c}{RA, Cartesian ($399\times399$, 360$^\circ$)} & \multicolumn{8}{c}{RAE, Cartesian ($64\times399\times399$)} \\
\cmidrule(lr){2-9}\cmidrule(lr){10-17}
 & \multicolumn{4}{c}{PanoRadar (18)} & \multicolumn{4}{c}{TextRadar (24)} & \multicolumn{4}{c}{PanoRadar (18)} & \multicolumn{4}{c}{TextRadar (24)} \\
\cmidrule(lr){2-5}\cmidrule(lr){6-9}\cmidrule(lr){10-13}\cmidrule(lr){14-17}
Metric & RS & RF & DART & PPS & RS & RF & DART & PPS & RS & RF & DART & PPS & RS & RF & DART & PPS \\
\midrule
\multicolumn{17}{l}{\emph{A: ours, after the gain}} \\
MAE dB$\downarrow$ & 4.302 & 6.796 & 4.594 & \textbf{2.649} & 5.403 & 7.790 & 5.743 & \textbf{4.117} & n/a & 8.944 & 5.162 & \textbf{3.510} & n/a & 8.961 & 5.351 & \textbf{4.240} \\
NRMSE dB$\downarrow$ & 0.199 & 0.299 & 0.210 & \textbf{0.132} & 0.247 & 0.331 & 0.249 & \textbf{0.195} & n/a & 0.342 & 0.207 & \textbf{0.143} & n/a & 0.319 & 0.198 & \textbf{0.159} \\
$r$ dB$\uparrow$ & 0.957 & 0.946 & 0.957 & \textbf{0.982} & 0.940 & 0.943 & 0.948 & \textbf{0.965} & n/a & 0.895 & 0.930 & \textbf{0.961} & n/a & 0.869 & 0.912 & \textbf{0.935} \\
MAE lin$\downarrow$ & 0.382 & 0.495 & 0.407 & \textbf{0.168} & 0.605 & 0.798 & 0.639 & \textbf{0.344} & n/a & 0.200 & 0.147 & \textbf{0.077} & n/a & 0.111 & 0.083 & \textbf{0.060} \\
NRMSE lin$\downarrow$ & 0.829 & 0.817 & 0.893 & \textbf{0.289} & 0.863 & 0.851 & 0.903 & \textbf{0.401} & n/a & 0.837 & 0.907 & \textbf{0.326} & n/a & 0.869 & 0.931 & \textbf{0.461} \\
$r$ lin$\uparrow$ & 0.543 & 0.565 & 0.428 & \textbf{0.947} & 0.492 & 0.511 & 0.399 & \textbf{0.907} & n/a & 0.538 & 0.399 & \textbf{0.932} & n/a & 0.483 & 0.343 & \textbf{0.875} \\
MAE log512$\downarrow$ & 0.071 & 0.112 & 0.076 & \textbf{0.043} & 0.089 & 0.129 & 0.095 & \textbf{0.067} & n/a & 0.146 & 0.084 & \textbf{0.057} & n/a & 0.144 & 0.085 & \textbf{0.067} \\
NRMSE log512$\downarrow$ & 0.198 & 0.296 & 0.209 & \textbf{0.130} & 0.246 & 0.328 & 0.247 & \textbf{0.191} & n/a & 0.335 & 0.203 & \textbf{0.140} & n/a & 0.307 & 0.190 & \textbf{0.154} \\
$r$ log512$\uparrow$ & 0.958 & 0.948 & 0.958 & \textbf{0.982} & 0.941 & 0.945 & 0.950 & \textbf{0.967} & n/a & 0.902 & 0.934 & \textbf{0.963} & n/a & 0.884 & 0.919 & \textbf{0.940} \\
\midrule
\multicolumn{17}{l}{\emph{B: mmIR / 3DPS, min--max normalized}} \\
corr dB$\uparrow$ & 0.957 & 0.946 & 0.957 & \textbf{0.982} & 0.940 & 0.943 & 0.948 & \textbf{0.965} & n/a & 0.895 & 0.930 & \textbf{0.961} & n/a & 0.869 & 0.912 & \textbf{0.935} \\
PSNR dB$\uparrow$ & 22.38 & 16.85 & 21.64 & \textbf{28.09} & 22.04 & 15.38 & 18.14 & \textbf{24.48} & n/a & 15.36 & 19.88 & \textbf{26.36} & n/a & 14.31 & 18.07 & \textbf{24.90} \\
RMSE dB$\downarrow$ & 0.077 & 0.145 & 0.086 & \textbf{0.040} & 0.080 & 0.171 & 0.125 & \textbf{0.060} & n/a & 0.171 & 0.104 & \textbf{0.049} & n/a & 0.193 & 0.126 & \textbf{0.057} \\
SSIM dB$\uparrow$ & 0.665 & 0.646 & 0.577 & \textbf{0.761} & 0.645 & 0.632 & 0.554 & \textbf{0.679} & n/a & 0.487 & 0.479 & \textbf{0.612} & n/a & 0.482 & 0.467 & \textbf{0.532} \\
corr lin$\uparrow$ & 0.543 & 0.565 & 0.428 & \textbf{0.947} & 0.492 & 0.511 & 0.399 & \textbf{0.907} & n/a & 0.538 & 0.399 & \textbf{0.932} & n/a & 0.483 & 0.343 & \textbf{0.875} \\
PSNR lin$\uparrow$ & 33.71 & 30.52 & 34.89 & \textbf{50.22} & 33.81 & 26.98 & 31.42 & \textbf{46.02} & n/a & 37.22 & 40.60 & \textbf{56.78} & n/a & 36.17 & 40.56 & \textbf{59.55} \\
RMSE lin$\downarrow$ & 0.021 & 0.031 & 0.019 & \textbf{0.004} & 0.021 & 0.046 & 0.028 & \textbf{0.006} & n/a & 0.014 & 0.010 & \textbf{0.002} & n/a & 0.016 & 0.010 & \textbf{0.001} \\
SSIM lin$\uparrow$ & 0.899 & 0.696 & 0.857 & \textbf{0.991} & 0.919 & 0.604 & 0.752 & \textbf{0.979} & n/a & 0.795 & 0.896 & \textbf{0.996} & n/a & 0.786 & 0.883 & \textbf{0.998} \\
corr log512$\uparrow$ & 0.958 & 0.948 & 0.958 & \textbf{0.982} & 0.941 & 0.945 & 0.950 & \textbf{0.967} & n/a & 0.902 & 0.934 & \textbf{0.963} & n/a & 0.884 & 0.919 & \textbf{0.940} \\
PSNR log512$\uparrow$ & 22.44 & 16.91 & 21.70 & \textbf{28.24} & 22.12 & 15.43 & 18.20 & \textbf{24.64} & n/a & 15.49 & 20.01 & \textbf{26.62} & n/a & 14.51 & 18.25 & \textbf{25.28} \\
RMSE log512$\downarrow$ & 0.076 & 0.144 & 0.085 & \textbf{0.039} & 0.079 & 0.170 & 0.124 & \textbf{0.059} & n/a & 0.169 & 0.103 & \textbf{0.047} & n/a & 0.189 & 0.123 & \textbf{0.055} \\
SSIM log512$\uparrow$ & 0.668 & 0.649 & 0.580 & \textbf{0.764} & 0.648 & 0.636 & 0.557 & \textbf{0.683} & n/a & 0.498 & 0.489 & \textbf{0.620} & n/a & 0.500 & 0.486 & \textbf{0.550} \\
\midrule
\multicolumn{17}{l}{\emph{C: 4DPS, after the gain}} \\
NRMSE dB$\downarrow$ & 0.199 & 0.299 & 0.210 & \textbf{0.132} & 0.247 & 0.331 & 0.249 & \textbf{0.195} & n/a & 0.342 & 0.207 & \textbf{0.143} & n/a & 0.319 & 0.198 & \textbf{0.159} \\
PSNR dB$\uparrow$ & 24.64 & 21.05 & 24.18 & \textbf{28.17} & 22.99 & 20.45 & 22.89 & \textbf{25.07} & n/a & 18.95 & 23.38 & \textbf{26.53} & n/a & 19.24 & 23.39 & \textbf{25.28} \\
$\rho$ dB$\uparrow$ & 0.957 & 0.946 & 0.957 & \textbf{0.982} & 0.940 & 0.943 & 0.948 & \textbf{0.965} & n/a & 0.895 & 0.930 & \textbf{0.961} & n/a & 0.869 & 0.912 & \textbf{0.935} \\
SSIM dB$\uparrow$ & 0.591 & 0.496 & 0.526 & \textbf{0.721} & 0.542 & 0.449 & 0.491 & \textbf{0.611} & n/a & 0.450 & 0.477 & \textbf{0.602} & n/a & 0.494 & 0.496 & \textbf{0.531} \\
NRMSE lin$\downarrow$ & 0.829 & 0.817 & 0.893 & \textbf{0.289} & 0.863 & 0.851 & 0.903 & \textbf{0.401} & n/a & 0.837 & 0.907 & \textbf{0.326} & n/a & 0.869 & 0.931 & \textbf{0.461} \\
PSNR lin$\uparrow$ & 41.39 & 41.51 & 40.73 & \textbf{51.34} & 41.59 & 41.71 & 41.19 & \textbf{48.62} & n/a & 49.21 & 48.51 & \textbf{58.10} & n/a & 56.63 & 56.02 & \textbf{62.40} \\
$\rho$ lin$\uparrow$ & 0.543 & 0.565 & 0.428 & \textbf{0.947} & 0.492 & 0.511 & 0.399 & \textbf{0.907} & n/a & 0.538 & 0.399 & \textbf{0.932} & n/a & 0.483 & 0.343 & \textbf{0.875} \\
SSIM lin$\uparrow$ & 0.972 & 0.968 & 0.970 & \textbf{0.994} & 0.968 & 0.965 & 0.972 & \textbf{0.992} & n/a & 0.990 & 0.991 & \textbf{0.998} & n/a & 0.998 & 0.998 & \textbf{0.999} \\
NRMSE log512$\downarrow$ & 0.198 & 0.296 & 0.209 & \textbf{0.130} & 0.246 & 0.328 & 0.247 & \textbf{0.191} & n/a & 0.335 & 0.203 & \textbf{0.140} & n/a & 0.307 & 0.190 & \textbf{0.154} \\
PSNR log512$\uparrow$ & 24.72 & 21.16 & 24.27 & \textbf{28.32} & 23.07 & 20.56 & 23.00 & \textbf{25.25} & n/a & 19.18 & 23.62 & \textbf{26.79} & n/a & 19.66 & 23.83 & \textbf{25.68} \\
$\rho$ log512$\uparrow$ & 0.958 & 0.948 & 0.958 & \textbf{0.982} & 0.941 & 0.945 & 0.950 & \textbf{0.967} & n/a & 0.902 & 0.934 & \textbf{0.963} & n/a & 0.884 & 0.919 & \textbf{0.940} \\
SSIM log512$\uparrow$ & 0.593 & 0.499 & 0.529 & \textbf{0.724} & 0.545 & 0.452 & 0.494 & \textbf{0.614} & n/a & 0.460 & 0.487 & \textbf{0.610} & n/a & 0.513 & 0.516 & \textbf{0.548} \\
\midrule
\multicolumn{17}{l}{\emph{D: 4DPS occupancy, CFAR mask}} \\
$L_U$$\to$1 & 1.164 & 2.466 & 1.314 & \textbf{1.001} & \textbf{1.066} & 3.064 & 1.965 & 1.520 & n/a & 3.312 & 1.731 & \textbf{1.178} & n/a & 3.382 & 1.852 & \textbf{1.396} \\
$P_M$$\to$1 & 0.312 & 0.339 & 0.133 & \textbf{0.901} & 0.258 & 0.286 & 0.124 & \textbf{0.872} & n/a & 0.276 & 0.118 & \textbf{0.871} & n/a & 0.233 & 0.086 & \textbf{0.789} \\
$\rho_M$$\uparrow$ & 0.494 & 0.510 & 0.369 & \textbf{0.942} & 0.451 & 0.453 & 0.326 & \textbf{0.899} & n/a & 0.496 & 0.356 & \textbf{0.928} & n/a & 0.447 & 0.295 & \textbf{0.870} \\
$\sigma_U$$\to$1 & 2.101 & 3.117 & 2.733 & \textbf{1.200} & 2.160 & 4.182 & 3.382 & \textbf{1.982} & n/a & 2.531 & 3.240 & \textbf{1.549} & n/a & 2.789 & 3.109 & \textbf{2.368} \\
\bottomrule
\end{tabular}
}
\end{table*}

\begin{table*}[tp]
\centering
\caption{\textbf{Per sequence: radar image metrics}, RAE $r_{\log}$, $r_{\mathrm{lin}}$ and $\rho_M$, and RA SSIM, corr and $\rho$. RS: RadarSplat, RF: Radar Fields. RadarSplat renders range--azimuth images only, so it has no RAE columns. Bold = best.}
\label{tab:supp:hm_seq_rae_polar_a_log512_r}
\label{tab:supp:hm_seq_rae_polar_a_lin_r}
\label{tab:supp:hm_seq_rae_polar_d_lin_rho_m}
\label{tab:supp:hm_seq_ra_cart_b_lin_ssim}
\label{tab:supp:hm_seq_ra_cart_b_lin_corr}
\label{tab:supp:hm_seq_ra_polar_c_lin_rho}
\scriptsize
\setlength{\tabcolsep}{2pt}
\resizebox{\linewidth}{!}{%
\begin{tabular}{l@{\hspace{5pt}}ccc@{\hspace{5pt}}ccc@{\hspace{5pt}}ccc@{\hspace{5pt}}cccc@{\hspace{5pt}}cccc@{\hspace{5pt}}cccc}\toprule
Sequence & \multicolumn{3}{c}{RAE $r_{\log}$} & \multicolumn{3}{c}{RAE $r_{\mathrm{lin}}$} & \multicolumn{3}{c}{RAE $\rho_M$} & \multicolumn{4}{c}{RA SSIM} & \multicolumn{4}{c}{RA corr} & \multicolumn{4}{c}{RA $\rho$} \\
\cmidrule(lr){2-4}\cmidrule(lr){5-7}\cmidrule(lr){8-10}\cmidrule(lr){11-14}\cmidrule(lr){15-18}\cmidrule(lr){19-22}
 & RF & DART & PPS & RF & DART & PPS & RF & DART & PPS & RS & RF & DART & PPS & RS & RF & DART & PPS & RS & RF & DART & PPS \\
\midrule
\multicolumn{22}{l}{\emph{PanoRadar (18)}} \\
3401\_Walnut-005 & 0.702 & 0.643 & \textbf{0.866} & 0.539 & 0.398 & \textbf{0.979} & 0.506 & 0.372 & \textbf{0.978} & 0.930 & 0.737 & 0.637 & \textbf{0.996} & 0.583 & 0.585 & 0.477 & \textbf{0.989} & 0.566 & 0.583 & 0.459 & \textbf{0.985} \\
art\_library-003 & 0.760 & 0.776 & \textbf{0.867} & 0.511 & 0.366 & \textbf{0.942} & 0.472 & 0.325 & \textbf{0.939} & 0.908 & 0.707 & 0.888 & \textbf{0.993} & 0.525 & 0.552 & 0.426 & \textbf{0.957} & 0.502 & 0.532 & 0.390 & \textbf{0.953} \\
leidy\_lab-002 & 0.738 & 0.740 & \textbf{0.856} & 0.514 & 0.370 & \textbf{0.974} & 0.489 & 0.350 & \textbf{0.974} & 0.855 & 0.676 & 0.913 & \textbf{0.998} & 0.582 & 0.540 & 0.453 & \textbf{0.981} & 0.557 & 0.519 & 0.399 & \textbf{0.979} \\
leidy\_lab-006 & 0.709 & 0.647 & \textbf{0.851} & 0.561 & 0.373 & \textbf{0.977} & 0.518 & 0.339 & \textbf{0.976} & 0.893 & 0.644 & 0.742 & \textbf{0.996} & 0.622 & 0.587 & 0.427 & \textbf{0.983} & 0.615 & 0.569 & 0.382 & \textbf{0.983} \\
leidy\_lab-007 & 0.705 & 0.725 & \textbf{0.820} & 0.514 & 0.351 & \textbf{0.947} & 0.469 & 0.319 & \textbf{0.945} & 0.890 & 0.695 & 0.829 & \textbf{0.992} & 0.554 & 0.546 & 0.419 & \textbf{0.955} & 0.532 & 0.521 & 0.355 & \textbf{0.956} \\
leidy\_lab-008 & 0.723 & 0.746 & \textbf{0.825} & 0.538 & 0.364 & \textbf{0.953} & 0.499 & 0.333 & \textbf{0.951} & 0.893 & 0.719 & 0.886 & \textbf{0.993} & 0.534 & 0.594 & 0.438 & \textbf{0.965} & 0.506 & 0.557 & 0.377 & \textbf{0.963} \\
leidy\_lab-009 & 0.630 & 0.737 & \textbf{0.787} & 0.477 & 0.360 & \textbf{0.851} & 0.422 & 0.324 & \textbf{0.843} & 0.877 & 0.526 & 0.825 & \textbf{0.974} & 0.523 & 0.535 & 0.452 & \textbf{0.889} & 0.484 & 0.500 & 0.380 & \textbf{0.880} \\
levine\_extra-000 & 0.669 & 0.698 & \textbf{0.827} & 0.459 & 0.341 & \textbf{0.949} & 0.419 & 0.321 & \textbf{0.948} & 0.873 & 0.602 & 0.865 & \textbf{0.992} & 0.442 & 0.490 & 0.389 & \textbf{0.964} & 0.427 & 0.481 & 0.365 & \textbf{0.962} \\
levine\_extra-002 & 0.663 & 0.692 & \textbf{0.800} & 0.472 & 0.337 & \textbf{0.902} & 0.431 & 0.313 & \textbf{0.898} & 0.902 & 0.610 & 0.889 & \textbf{0.985} & 0.464 & 0.512 & 0.402 & \textbf{0.923} & 0.458 & 0.497 & 0.355 & \textbf{0.921} \\
moore\_extra-001 & 0.698 & 0.709 & \textbf{0.800} & 0.492 & 0.358 & \textbf{0.900} & 0.454 & 0.324 & \textbf{0.896} & 0.910 & 0.698 & 0.836 & \textbf{0.985} & 0.493 & 0.553 & 0.424 & \textbf{0.927} & 0.465 & 0.518 & 0.373 & \textbf{0.919} \\
moore\_extra-003 & 0.728 & 0.754 & \textbf{0.826} & 0.509 & 0.337 & \textbf{0.903} & 0.476 & 0.313 & \textbf{0.899} & 0.911 & 0.745 & 0.921 & \textbf{0.993} & 0.549 & 0.544 & 0.410 & \textbf{0.922} & 0.516 & 0.536 & 0.348 & \textbf{0.921} \\
moore\_extra-004 & 0.716 & 0.765 & \textbf{0.833} & 0.564 & 0.350 & \textbf{0.927} & 0.537 & 0.321 & \textbf{0.924} & 0.938 & 0.855 & 0.942 & \textbf{0.995} & 0.574 & 0.614 & 0.432 & \textbf{0.946} & 0.539 & 0.586 & 0.364 & \textbf{0.939} \\
skirkanich\_extra-002 & 0.675 & 0.719 & \textbf{0.794} & 0.536 & 0.375 & \textbf{0.879} & 0.507 & 0.351 & \textbf{0.874} & 0.939 & 0.747 & 0.899 & \textbf{0.988} & 0.536 & 0.570 & 0.440 & \textbf{0.895} & 0.545 & 0.578 & 0.394 & \textbf{0.901} \\
skirkanich-001 & 0.696 & 0.654 & \textbf{0.862} & 0.528 & 0.307 & \textbf{0.976} & 0.505 & 0.300 & \textbf{0.976} & 0.908 & 0.722 & 0.793 & \textbf{0.997} & 0.624 & 0.592 & 0.391 & \textbf{0.985} & 0.617 & 0.569 & 0.352 & \textbf{0.981} \\
towne\_extra-000 & 0.668 & 0.691 & \textbf{0.840} & 0.538 & 0.358 & \textbf{0.931} & 0.481 & 0.319 & \textbf{0.926} & 0.844 & 0.657 & 0.905 & \textbf{0.989} & 0.508 & 0.585 & 0.411 & \textbf{0.940} & 0.504 & 0.557 & 0.362 & \textbf{0.944} \\
towne\_extra-001 & 0.735 & 0.739 & \textbf{0.808} & 0.529 & 0.395 & \textbf{0.920} & 0.490 & 0.365 & \textbf{0.916} & 0.904 & 0.718 & 0.886 & \textbf{0.991} & 0.540 & 0.593 & 0.464 & \textbf{0.943} & 0.503 & 0.554 & 0.414 & \textbf{0.939} \\
towne\_extra-002 & 0.697 & 0.740 & \textbf{0.815} & 0.559 & 0.330 & \textbf{0.949} & 0.530 & 0.292 & \textbf{0.948} & 0.900 & 0.761 & 0.930 & \textbf{0.993} & 0.631 & 0.622 & 0.389 & \textbf{0.963} & 0.600 & 0.596 & 0.342 & \textbf{0.961} \\
towne\_extra-003 & 0.692 & 0.712 & \textbf{0.790} & 0.494 & 0.383 & \textbf{0.881} & 0.454 & 0.357 & \textbf{0.875} & 0.909 & 0.703 & 0.843 & \textbf{0.982} & 0.494 & 0.555 & 0.468 & \textbf{0.911} & 0.464 & 0.519 & 0.404 & \textbf{0.906} \\
\midrule
\multicolumn{22}{l}{\emph{TextRadar (24)}} \\
levine\_1f\_w00a & 0.701 & 0.667 & \textbf{0.762} & 0.421 & 0.299 & \textbf{0.896} & 0.390 & 0.267 & \textbf{0.894} & 0.884 & 0.512 & 0.635 & \textbf{0.986} & 0.504 & 0.446 & 0.386 & \textbf{0.927} & 0.474 & 0.419 & 0.339 & \textbf{0.915} \\
levine\_1f\_w00b & 0.714 & 0.719 & \textbf{0.785} & 0.456 & 0.313 & \textbf{0.894} & 0.430 & 0.281 & \textbf{0.891} & 0.877 & 0.533 & 0.755 & \textbf{0.979} & 0.438 & 0.513 & 0.394 & \textbf{0.926} & 0.431 & 0.466 & 0.352 & \textbf{0.921} \\
levine\_north\_5f\_w03a & 0.704 & 0.728 & \textbf{0.786} & 0.526 & 0.323 & \textbf{0.761} & 0.484 & 0.276 & \textbf{0.747} & 0.885 & 0.563 & 0.699 & \textbf{0.964} & 0.552 & 0.621 & 0.416 & \textbf{0.887} & 0.501 & 0.552 & 0.345 & \textbf{0.823} \\
levine\_north\_5f\_w03b & 0.686 & 0.743 & \textbf{0.792} & 0.488 & 0.294 & \textbf{0.834} & 0.443 & 0.247 & \textbf{0.826} & 0.867 & 0.524 & 0.761 & \textbf{0.973} & 0.531 & 0.533 & 0.413 & \textbf{0.883} & 0.484 & 0.474 & 0.314 & \textbf{0.859} \\
moore\_1f\_w00a & 0.711 & 0.716 & \textbf{0.779} & 0.489 & 0.332 & \textbf{0.857} & 0.451 & 0.293 & \textbf{0.853} & 0.918 & 0.535 & 0.781 & \textbf{0.982} & 0.511 & 0.518 & 0.423 & \textbf{0.911} & 0.485 & 0.498 & 0.364 & \textbf{0.892} \\
moore\_1f\_w00b & 0.729 & 0.716 & \textbf{0.773} & 0.437 & 0.291 & \textbf{0.820} & 0.404 & 0.257 & \textbf{0.814} & 0.924 & 0.606 & 0.736 & \textbf{0.974} & 0.437 & 0.496 & 0.398 & \textbf{0.893} & 0.406 & 0.463 & 0.349 & \textbf{0.859} \\
moore\_1f\_w02a & 0.689 & 0.684 & \textbf{0.759} & 0.426 & 0.262 & \textbf{0.840} & 0.392 & 0.225 & \textbf{0.836} & 0.909 & 0.558 & 0.662 & \textbf{0.979} & 0.437 & 0.478 & 0.345 & \textbf{0.893} & 0.421 & 0.460 & 0.296 & \textbf{0.878} \\
moore\_1f\_w02b & 0.718 & 0.717 & \textbf{0.791} & 0.446 & 0.296 & \textbf{0.787} & 0.403 & 0.254 & \textbf{0.779} & 0.912 & 0.522 & 0.650 & \textbf{0.964} & 0.439 & 0.494 & 0.406 & \textbf{0.866} & 0.419 & 0.451 & 0.339 & \textbf{0.832} \\
moore\_2f\_w01a & 0.729 & 0.756 & \textbf{0.805} & 0.454 & 0.315 & \textbf{0.843} & 0.418 & 0.284 & \textbf{0.838} & 0.928 & 0.630 & 0.772 & \textbf{0.972} & 0.527 & 0.533 & 0.438 & \textbf{0.908} & 0.483 & 0.490 & 0.363 & \textbf{0.885} \\
moore\_2f\_w01b & 0.729 & 0.747 & \textbf{0.798} & 0.475 & 0.308 & \textbf{0.865} & 0.444 & 0.279 & \textbf{0.861} & 0.931 & 0.630 & 0.766 & \textbf{0.981} & 0.514 & 0.532 & 0.418 & \textbf{0.912} & 0.494 & 0.501 & 0.357 & \textbf{0.899} \\
moore\_2f\_w03a & 0.721 & 0.760 & \textbf{0.788} & 0.438 & 0.300 & \textbf{0.825} & 0.402 & 0.265 & \textbf{0.820} & 0.937 & 0.625 & 0.734 & \textbf{0.977} & 0.462 & 0.512 & 0.416 & \textbf{0.887} & 0.438 & 0.478 & 0.341 & \textbf{0.872} \\
moore\_2f\_w03b & 0.717 & 0.723 & \textbf{0.765} & 0.445 & 0.315 & \textbf{0.835} & 0.410 & 0.282 & \textbf{0.830} & 0.926 & 0.628 & 0.778 & \textbf{0.972} & 0.455 & 0.501 & 0.414 & \textbf{0.899} & 0.426 & 0.475 & 0.360 & \textbf{0.878} \\
moore\_3fa\_w01a & 0.736 & 0.734 & \textbf{0.799} & 0.464 & 0.281 & \textbf{0.863} & 0.430 & 0.247 & \textbf{0.859} & 0.933 & 0.671 & 0.804 & \textbf{0.988} & 0.512 & 0.487 & 0.366 & \textbf{0.908} & 0.496 & 0.478 & 0.319 & \textbf{0.900} \\
moore\_3fa\_w01b & 0.670 & 0.686 & \textbf{0.765} & 0.422 & 0.238 & \textbf{0.832} & 0.390 & 0.203 & \textbf{0.829} & 0.915 & 0.629 & 0.684 & \textbf{0.985} & 0.470 & 0.506 & 0.335 & \textbf{0.904} & 0.428 & 0.473 & 0.277 & \textbf{0.878} \\
moore\_3fc\_w00a & 0.756 & 0.780 & \textbf{0.825} & 0.563 & 0.342 & \textbf{0.905} & 0.534 & 0.303 & \textbf{0.902} & 0.931 & 0.773 & 0.842 & \textbf{0.993} & 0.563 & 0.579 & 0.428 & \textbf{0.950} & 0.547 & 0.575 & 0.389 & \textbf{0.929} \\
moore\_3fc\_w00b & 0.725 & 0.769 & \textbf{0.809} & 0.514 & 0.366 & \textbf{0.880} & 0.467 & 0.324 & \textbf{0.875} & 0.922 & 0.635 & 0.695 & \textbf{0.985} & 0.509 & 0.542 & 0.443 & \textbf{0.934} & 0.491 & 0.518 & 0.399 & \textbf{0.921} \\
skirkanich\_base\_w02a & 0.705 & 0.728 & \textbf{0.771} & 0.431 & 0.267 & \textbf{0.867} & 0.404 & 0.239 & \textbf{0.865} & 0.922 & 0.595 & 0.783 & \textbf{0.983} & 0.542 & 0.485 & 0.375 & \textbf{0.909} & 0.507 & 0.461 & 0.321 & \textbf{0.889} \\
skirkanich\_base\_w02b & 0.707 & 0.729 & \textbf{0.772} & 0.441 & 0.313 & \textbf{0.860} & 0.418 & 0.290 & \textbf{0.858} & 0.933 & 0.622 & 0.799 & \textbf{0.982} & 0.460 & 0.495 & 0.415 & \textbf{0.907} & 0.450 & 0.473 & 0.369 & \textbf{0.882} \\
skirkanich\_base\_w03a & 0.775 & 0.756 & \textbf{0.802} & 0.442 & 0.312 & \textbf{0.884} & 0.420 & 0.284 & \textbf{0.882} & 0.949 & 0.623 & 0.775 & \textbf{0.989} & 0.502 & 0.462 & 0.409 & \textbf{0.915} & 0.466 & 0.448 & 0.368 & \textbf{0.902} \\
skirkanich\_base\_w03b & 0.781 & 0.746 & \textbf{0.799} & 0.448 & 0.272 & \textbf{0.829} & 0.421 & 0.240 & \textbf{0.825} & 0.935 & 0.586 & 0.793 & \textbf{0.975} & 0.470 & 0.502 & 0.403 & \textbf{0.903} & 0.436 & 0.442 & 0.325 & \textbf{0.864} \\
skirkanich\_base\_w04a & 0.738 & 0.731 & \textbf{0.793} & 0.516 & 0.248 & \textbf{0.908} & 0.493 & 0.220 & \textbf{0.906} & 0.944 & 0.669 & 0.813 & \textbf{0.990} & 0.534 & 0.574 & 0.349 & \textbf{0.948} & 0.518 & 0.555 & 0.309 & \textbf{0.933} \\
skirkanich\_base\_w04b & 0.743 & 0.733 & \textbf{0.786} & 0.461 & 0.311 & \textbf{0.838} & 0.434 & 0.280 & \textbf{0.834} & 0.920 & 0.599 & 0.805 & \textbf{0.974} & 0.475 & 0.476 & 0.423 & \textbf{0.896} & 0.467 & 0.469 & 0.360 & \textbf{0.873} \\
towne\_2f\_along\_w01a & 0.675 & 0.665 & \textbf{0.766} & 0.412 & 0.269 & \textbf{0.836} & 0.383 & 0.245 & \textbf{0.833} & 0.933 & 0.653 & 0.768 & \textbf{0.978} & 0.509 & 0.486 & 0.375 & \textbf{0.894} & 0.472 & 0.457 & 0.320 & \textbf{0.872} \\
towne\_2f\_along\_w01b & 0.694 & 0.664 & \textbf{0.764} & 0.443 & 0.277 & \textbf{0.856} & 0.412 & 0.251 & \textbf{0.852} & 0.927 & 0.583 & 0.753 & \textbf{0.980} & 0.465 & 0.491 & 0.396 & \textbf{0.899} & 0.447 & 0.470 & 0.337 & \textbf{0.879} \\
\bottomrule
\end{tabular}
}
\end{table*}

\begin{table*}[tp]
\centering
\caption{\textbf{Per-row metrics of the radar image gallery} (Figs.~\ref{fig:supp:gallery:pano1}--\ref{fig:supp:gallery:text3}): RA corr and $r_{\log}$ on the shown rotation, for every method, from the per-rotation scores. Rotation: the index among the fitted rotations of the sequence or window. RS: RadarSplat; RF: Radar Fields. n/a: RadarSplat renders range--azimuth images only.}
\label{tab:supp:gallery}
\scriptsize
\setlength{\tabcolsep}{3.2pt}
\begin{tabular}{llr cccc c ccc}\toprule
 & & & \multicolumn{4}{c}{RA corr$\uparrow$} & & \multicolumn{3}{c}{$r_{\log}$$\uparrow$} \\
\cmidrule(lr){4-7}\cmidrule(lr){9-11}
Dataset & Sequence / window & Rotation & PPS & RS & RF & DART & & PPS & RF & DART \\
\midrule
PanoRadar & 3401\_Walnut-005 & 8 & \textbf{0.991} & 0.452 & 0.498 & 0.449 & & \textbf{0.862} & 0.717 & 0.646 \\
PanoRadar & art\_library-003 & 82 & \textbf{0.966} & 0.535 & 0.467 & 0.358 & & \textbf{0.867} & 0.767 & 0.781 \\
PanoRadar & leidy\_lab-002 & 25 & \textbf{0.985} & 0.533 & 0.427 & 0.386 & & \textbf{0.846} & 0.723 & 0.722 \\
PanoRadar & leidy\_lab-006 & 21 & \textbf{0.987} & 0.657 & 0.560 & 0.371 & & \textbf{0.814} & 0.658 & 0.592 \\
PanoRadar & leidy\_lab-007 & 109 & \textbf{0.962} & 0.647 & 0.600 & 0.425 & & \textbf{0.818} & 0.722 & 0.717 \\
PanoRadar & leidy\_lab-008 & 88 & \textbf{0.972} & 0.549 & 0.616 & 0.419 & & \textbf{0.836} & 0.752 & 0.759 \\
PanoRadar & leidy\_lab-009 & 361 & \textbf{0.911} & 0.479 & 0.485 & 0.409 & & \textbf{0.796} & 0.646 & 0.729 \\
PanoRadar & levine\_extra-000 & 74 & \textbf{0.974} & 0.403 & 0.423 & 0.227 & & \textbf{0.823} & 0.683 & 0.723 \\
PanoRadar & levine\_extra-002 & 98 & \textbf{0.936} & 0.507 & 0.602 & 0.483 & & \textbf{0.784} & 0.618 & 0.697 \\
PanoRadar & moore\_extra-001 & 0 & \textbf{0.964} & 0.578 & 0.608 & 0.459 & & \textbf{0.844} & 0.756 & 0.763 \\
PanoRadar & moore\_extra-003 & 132 & \textbf{0.933} & 0.489 & 0.527 & 0.303 & & \textbf{0.807} & 0.752 & 0.756 \\
PanoRadar & moore\_extra-004 & 27 & \textbf{0.954} & 0.597 & 0.609 & 0.415 & & \textbf{0.829} & 0.733 & 0.759 \\
PanoRadar & skirkanich-001 & 5 & \textbf{0.991} & 0.601 & 0.640 & 0.421 & & \textbf{0.874} & 0.701 & 0.676 \\
PanoRadar & skirkanich\_extra-002 & 156 & \textbf{0.913} & 0.456 & 0.357 & 0.556 & & \textbf{0.793} & 0.612 & 0.678 \\
PanoRadar & towne\_extra-000 & 60 & \textbf{0.953} & 0.541 & 0.575 & 0.330 & & \textbf{0.847} & 0.709 & 0.698 \\
PanoRadar & towne\_extra-001 & 162 & \textbf{0.965} & 0.527 & 0.617 & 0.495 & & \textbf{0.801} & 0.723 & 0.717 \\
PanoRadar & towne\_extra-002 & 9 & \textbf{0.975} & 0.565 & 0.613 & 0.406 & & \textbf{0.787} & 0.621 & 0.673 \\
PanoRadar & towne\_extra-003 & 125 & \textbf{0.947} & 0.398 & 0.466 & 0.420 & & \textbf{0.788} & 0.687 & 0.724 \\
\midrule
TextRadar & levine\_1f\_w00a & 51 & \textbf{0.938} & 0.537 & 0.350 & 0.336 & & \textbf{0.769} & 0.663 & 0.673 \\
TextRadar & levine\_1f\_w00b & 23 & \textbf{0.939} & 0.464 & 0.446 & 0.388 & & \textbf{0.790} & 0.746 & 0.745 \\
TextRadar & levine\_north\_5f\_w03a & 42 & \textbf{0.908} & 0.603 & 0.698 & 0.448 & & \textbf{0.777} & 0.733 & 0.736 \\
TextRadar & levine\_north\_5f\_w03b & 27 & \textbf{0.893} & 0.514 & 0.533 & 0.445 & & \textbf{0.792} & 0.682 & 0.753 \\
TextRadar & moore\_1f\_w00a & 70 & \textbf{0.933} & 0.361 & 0.396 & 0.352 & & \textbf{0.781} & 0.728 & 0.747 \\
TextRadar & moore\_1f\_w00b & 59 & \textbf{0.925} & 0.498 & 0.490 & 0.393 & & \textbf{0.792} & 0.737 & 0.725 \\
TextRadar & moore\_1f\_w02a & 36 & \textbf{0.916} & 0.503 & 0.518 & 0.364 & & \textbf{0.782} & 0.652 & 0.711 \\
TextRadar & moore\_1f\_w02b & 26 & \textbf{0.901} & 0.358 & 0.478 & 0.335 & & \textbf{0.801} & 0.711 & 0.707 \\
TextRadar & moore\_2f\_w01a & 58 & \textbf{0.931} & 0.508 & 0.541 & 0.480 & & \textbf{0.818} & 0.727 & 0.777 \\
TextRadar & moore\_2f\_w01b & 18 & \textbf{0.927} & 0.509 & 0.565 & 0.459 & & \textbf{0.806} & 0.732 & 0.763 \\
TextRadar & moore\_2f\_w03a & 24 & \textbf{0.915} & 0.419 & 0.520 & 0.431 & & \textbf{0.773} & 0.721 & 0.743 \\
TextRadar & moore\_2f\_w03b & 27 & \textbf{0.925} & 0.378 & 0.521 & 0.388 & & \textbf{0.778} & 0.754 & 0.730 \\
TextRadar & moore\_3fa\_w01a & 56 & \textbf{0.922} & 0.591 & 0.515 & 0.345 & & \textbf{0.798} & 0.763 & 0.723 \\
TextRadar & moore\_3fa\_w01b & 3 & \textbf{0.914} & 0.565 & 0.470 & 0.315 & & \textbf{0.720} & 0.658 & 0.618 \\
TextRadar & moore\_3fc\_w00a & 33 & \textbf{0.953} & 0.597 & 0.553 & 0.430 & & \textbf{0.806} & 0.731 & 0.758 \\
TextRadar & moore\_3fc\_w00b & 2 & \textbf{0.940} & 0.520 & 0.606 & 0.493 & & \textbf{0.830} & 0.726 & 0.783 \\
TextRadar & skirkanich\_base\_w02a & 0 & \textbf{0.922} & 0.422 & 0.528 & 0.408 & & \textbf{0.755} & 0.654 & 0.672 \\
TextRadar & skirkanich\_base\_w02b & 10 & \textbf{0.927} & 0.525 & 0.491 & 0.353 & & \textbf{0.762} & 0.710 & 0.714 \\
TextRadar & skirkanich\_base\_w03a & 67 & \textbf{0.923} & 0.372 & 0.403 & 0.256 & & \textbf{0.809} & 0.774 & 0.769 \\
TextRadar & skirkanich\_base\_w03b & 35 & \textbf{0.918} & 0.458 & 0.493 & 0.419 & & \textbf{0.797} & 0.781 & 0.750 \\
TextRadar & skirkanich\_base\_w04a & 32 & \textbf{0.964} & 0.545 & 0.529 & 0.289 & & \textbf{0.807} & 0.752 & 0.748 \\
TextRadar & skirkanich\_base\_w04b & 24 & \textbf{0.900} & 0.449 & 0.409 & 0.516 & & \textbf{0.789} & 0.729 & 0.738 \\
TextRadar & towne\_2f\_along\_w01a & 19 & \textbf{0.911} & 0.557 & 0.487 & 0.385 & & \textbf{0.810} & 0.716 & 0.720 \\
TextRadar & towne\_2f\_along\_w01b & 38 & \textbf{0.923} & 0.381 & 0.438 & 0.288 & & \textbf{0.754} & 0.667 & 0.627 \\
\bottomrule
\end{tabular}
\end{table*}

\subsection{Held-out views}
\label{app:results:heldout}
\begin{figure*}[tp]
  \centering
  \includegraphics[width=\linewidth]{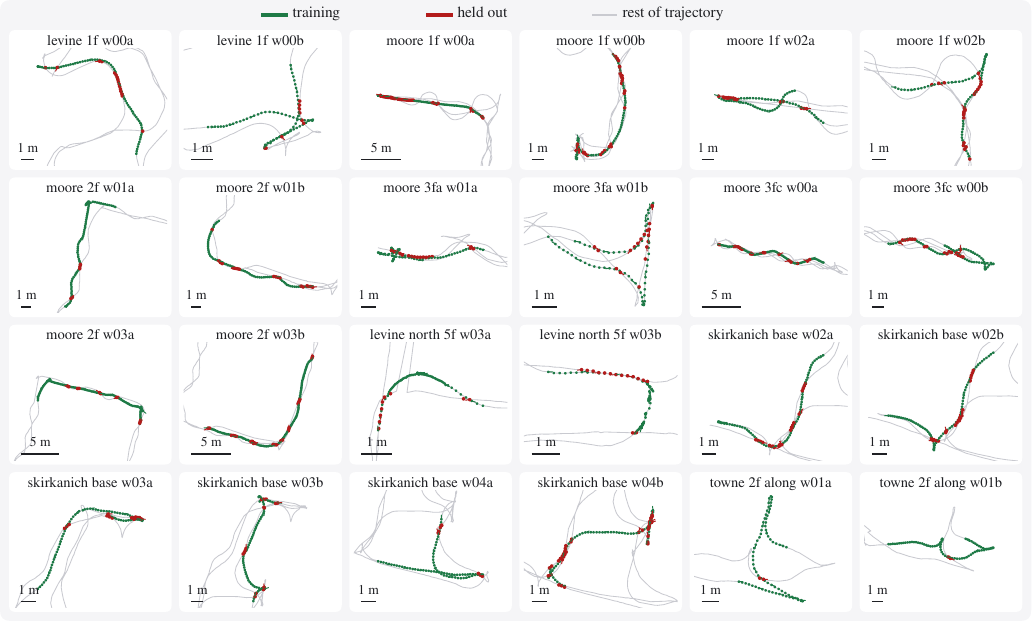}
  \caption{\textbf{Training and held-out poses} of the 24 TextRadar windows, top view, from the radar and IMU poses. Green: the 1{,}849 rotations the windows were fitted on. Red: the 428 held-out views. Grey: the rest of the trajectory. Ticks: heading.}
  \label{fig:supp:heldout:poses}
\end{figure*}

\textbf{Held-out rule.} For each TextRadar window, a held-out view is a rotation of the same trajectory from another pass: it is not one of the window's rotations and lies at least 30 rotations from all of them. It also lies within 0.10\,m (horizontal) of the nearest one, by the radar and IMU poses. The bound is half the median spacing of consecutive training rotations (0.20\,m), so the held-out views lie between training rotations and do not test extrapolation to unseen space. We drop the views whose radar and IMU pose differs from the LiDAR poses by more than 50\,cm or $5^\circ$, the bound every training rotation meets, with both trajectories anchored at the window's first rotation. This drops 4 of 432 candidates and leaves 428 held-out views in all 24 windows, 2 to 43 each (2 in each window of towne\_2f\_along w01; Fig.~\ref{fig:supp:heldout:poses}). PanoRadar held-out views are not included.

\textbf{Comparison with prior hold-outs.} RadarSplat holds out every fifth frame of each of its 13 driving sequences~\cite{kung2025radarsplat}, and Radar Fields one consecutive block of 20\% of the frames of each of its 15 sequences~\cite{10.1145/3641519.3657510}. Both hold out views along the training trajectory, as we do. Our fits use every rotation of a window, so our held-out views come from other passes. They lie a median 0.066\,m from the nearest training rotation, but lie a median 290 rotations from it, on earlier and later passes, and their heading differs from its heading by a median $154^\circ$; 61\% differ by more than $135^\circ$, so they were driven in the opposite direction. RadarSplat's test frames lie in the same pass as its training frames, so we consider ours the harder setting. Radar Fields' sequences of 40 to 90 frames give it at most about 270 test frames; we score 428.

\textbf{Pose check.} Against LiDAR, the training poses have position errors of 8.5, 16.6 and 49.7\,cm (median, 90th percentile, maximum) and heading errors of 0.72, 2.04 and $4.66^\circ$. The held-out poses have 9.6, 17.6 and 47.4\,cm and 0.80, 2.28 and $4.32^\circ$. Relative to its nearest training pose, a held-out pose is off by 4.0\,cm (median) and 7.5\,cm (90th percentile).

\textbf{Rendering and scoring.} No method is retrained. Each fitted model renders the held-out pose, and DART and PPS use the platform motion of the held-out rotation, as in training. Each method keeps the per-sequence gain fitted on its training views: Table~\ref{tab:heatmap} fits the gain on the views it scores, which on held-out views would calibrate on the test images. We score with the metrics of Table~\ref{tab:heatmap} against the real radar image of the held-out rotation. A window's value is the mean over its held-out views, and the tables give the mean over the 24 windows.

\begin{figure*}[tp]
  \centering
  \includegraphics[width=\linewidth,height=0.86\textheight,keepaspectratio]{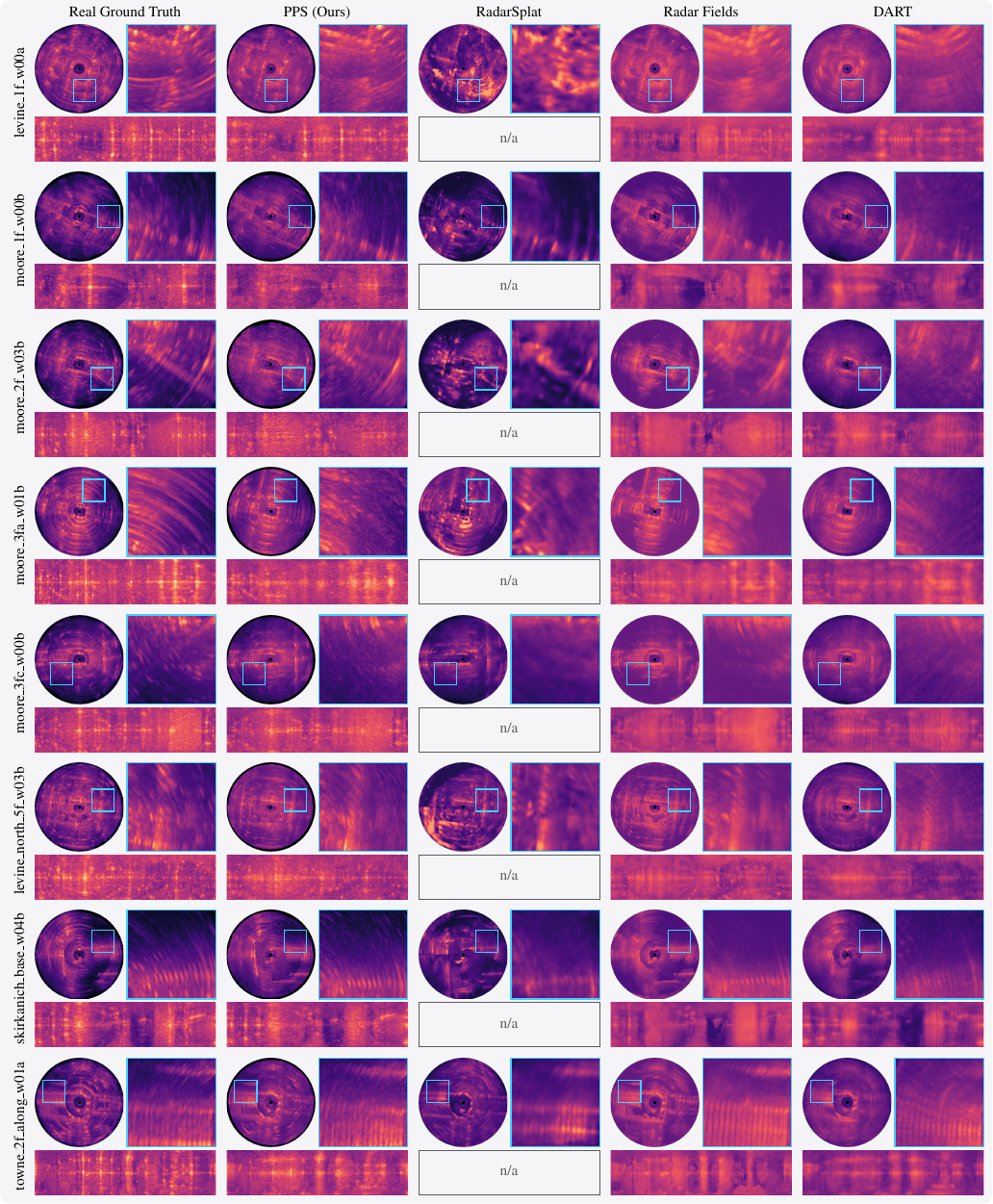}%
  \caption{\textbf{Held-out views on every TextRadar trajectory}, one row each: the trajectory's window with the most held-out views and, among them, the view at the median PPS RA corr. Zoom box: the 3.7\,m window, 1.5 to 9.3\,m from the radar, where the real ground truth has the most structure, chosen on the real ground truth alone. Layout, gain and colour scale as in Fig.~\ref{fig:heldout}. Distance to the training path and heading difference, top to bottom: 0.09\,m and $126^\circ$, 0.06\,m and $174^\circ$, 0.07\,m and $153^\circ$, 0.08\,m and $176^\circ$, 0.07\,m and $38^\circ$, 0.02\,m and $176^\circ$, 0.05\,m and $174^\circ$, 0.09\,m and $16^\circ$.}
  \label{fig:supp:heldout:gallery}
\end{figure*}

\textbf{Results.} Tabs.~\ref{tab:supp:nvs_hm_headline}--\ref{tab:supp:nvs_hm_seq_rae_polar_d_lin_rho_m} give every metric on the held-out views, overall and per window. Fig.~\ref{fig:supp:heldout:gallery} shows one held-out view per trajectory. Fig.~\ref{fig:heldout} shows moore\_2f w01a and moore\_3fa w01a and, from another building, skirkanich\_base w03b, the window where PPS's margin over the best baseline is largest. In each, among the views where PPS's RA corr and $r_{\log}$ are at or above its mean, we chose the view and the zoom box where PPS's margin over the baselines is largest; on these views PPS reaches RA corr 0.638--0.820 and the baselines 0.325--0.545. Distance to the training path and heading difference, top to bottom: 0.05\,m and $160^\circ$, 0.10\,m and $3^\circ$, 0.03\,m and $33^\circ$.

\textbf{Fine detail.}\label{app:results:heldout:detail} PPS's RA corr falls from 0.907 on training views to 0.579 on held-out views, and its $r_{\mathrm{lin}}$ from 0.851 to 0.463, more than any baseline's (Tab.~\ref{tab:heldout}). Most of the drop is detail finer than about 20\,cm, which differs even between two real images. The real image of the next training rotation, a median 0.20\,m away, used as a prediction of the current one, reaches an RA corr of only 0.306 and an $r_{\mathrm{lin}}$ of 0.277. We blur the rendered and the real range--azimuth image alike with a Gaussian of standard deviation $\sigma$ before scoring, on all 428 held-out views and on 10 evenly spaced training views per window, pooling over views (so without blur the values differ slightly from Tab.~\ref{tab:heldout}, which averages over windows). PPS's drop from training to held-out views falls from 0.313 without blur to 0.242, 0.170, 0.096 and 0.046 at $\sigma = 5$, 10, 19 and 38\,cm. The drops of Radar Fields (0.035 to 0.045) and DART (0.006 to 0.014) stay small at every $\sigma$, because their renders are smooth, and RadarSplat's grows from 0.219 to 0.278. PPS has the highest held-out RA corr at every $\sigma$, from 0.582 without blur to 0.933 at 38\,cm, against 0.460 to 0.823 for Radar Fields, 0.388 to 0.873 for DART and 0.259 to 0.515 for RadarSplat.

The point renderer of~\cite{armouti2026d}, which reports both training and held-out views, shows the same pattern. On six ColoRadar scenes, its RA corr falls from 0.812 on training views to 0.587 on held-out views, the largest drop of the six renderers it compares, and it still leads on held-out views. RadarSplat falls from 0.365 to 0.339 and Radar Fields from 0.218 to 0.133 there, and DART rises from 0.033 to 0.112. RadarSplat~\cite{kung2025radarsplat}, Radar Fields~\cite{10.1145/3641519.3657510} and DART~\cite{huang2024dart} report image metrics on held-out views only.

The fine detail follows from the radar's specular returns and the spacing of the training views. Most indoor surfaces are smooth at the 3.8\,mm wavelength and reflect like mirrors, so a return seen from one pose can vanish a few centimetres away. Within a coherent render, the returns of nearby points also combine differently at a new pose. PPS's RA corr falls with the distance to the nearest training rotation. By quartile of the distance to the nearest training rotation (edges 4.5, 6.6 and 8.5\,cm), it is 0.608, 0.579, 0.578 and 0.563, against 0.476, 0.458, 0.455 and 0.451 for Radar Fields and 0.410, 0.384, 0.376 and 0.384 for DART. Within windows the trend is weak: the rank correlation is $-0.12$ for PPS and $-0.08$ for both baselines (22 windows with at least five views). PPS also scores lower on opposite-direction views, 0.568 against 0.611 on same-direction views. We have not separated specular visibility from interference. At $\sigma = 38$\,cm PPS's drop is still above DART's, so a small part of its fit is specific to the training views at coarse scale too.

\begin{table*}[tp]
\centering
\caption{\textbf{Radar image reconstruction on held-out views, headline metrics}: the 428 held-out views within 0.10\,m of the training path (the test set) of the 24 TextRadar windows, next to the same models on their training views (Table~\ref{tab:supp:hm_headline}); each method keeps the gain fitted on its training views. RAE: polar range--azimuth--elevation image; RA: range--azimuth image (Cartesian $399\times399$, 360$^\circ$, the mmIR / 3DPS view, for SSIM and corr; polar for $\rho$). $r_{\log}$ / $r_{\mathrm{lin}}$: Pearson $r$ after the per-sequence gain on the log512 / linear-amplitude image. SSIM, corr: mmIR / 3DPS, each image min--max normalized. $\rho$, $\rho_M$: 4DPS correlation and CFAR-masked occupancy correlation. Mean over windows. RadarSplat is a 2D range--azimuth model: n/a for RAE.}
\label{tab:supp:nvs_hm_headline}
\scriptsize
\setlength{\tabcolsep}{2.4pt}
\resizebox{\linewidth}{!}{%
\begin{tabular}{lcccccc@{\hspace{8pt}}cccccc}\toprule
 & \multicolumn{6}{c}{Training views (24)} & \multicolumn{6}{c}{Held-out views (24)} \\
\cmidrule(lr){2-7}\cmidrule(lr){8-13}
Method & RAE $r_{\log}$$\uparrow$ & RAE $r_{\mathrm{lin}}$$\uparrow$ & RA SSIM$\uparrow$ & RA corr$\uparrow$ & RA $\rho$$\uparrow$ & RAE $\rho_M$$\uparrow$ & RAE $r_{\log}$$\uparrow$ & RAE $r_{\mathrm{lin}}$$\uparrow$ & RA SSIM$\uparrow$ & RA corr$\uparrow$ & RA $\rho$$\uparrow$ & RAE $\rho_M$$\uparrow$ \\
\midrule
\multicolumn{13}{l}{\emph{Fitted radar renderers}} \\
RadarSplat~\cite{kung2025radarsplat} & n/a & n/a & 0.919 & 0.492 & 0.466 & n/a & n/a & n/a & 0.895 & 0.264 & 0.258 & n/a \\
Radar Fields~\cite{10.1145/3641519.3657510} & 0.719 & 0.461 & 0.604 & 0.511 & 0.481 & 0.428 & 0.682 & 0.400 & 0.609 & 0.458 & 0.426 & 0.366 \\
DART~\cite{huang2024dart} & 0.725 & 0.298 & 0.752 & 0.399 & 0.342 & 0.264 & 0.701 & 0.277 & 0.766 & 0.383 & 0.324 & 0.247 \\
\midrule
\multicolumn{13}{l}{\emph{Ours}} \\
\textbf{PPS (ours)} & \textbf{0.785} & \textbf{0.851} & \textbf{0.979} & \textbf{0.907} & \textbf{0.885} & \textbf{0.846} & \textbf{0.703} & \textbf{0.463} & \textbf{0.936} & \textbf{0.579} & \textbf{0.532} & \textbf{0.442} \\
\bottomrule
\end{tabular}
}
\end{table*}
\begin{table*}[tp]
\centering
\caption{\textbf{Radar image metrics on held-out views}: every metric of the four families, polar (left) and Cartesian (right), for the RA and the RAE image (polar $247\times512$ and $247\times64\times512$, Cartesian $399\times399$, 360$^\circ$, and $64\times399\times399$). The same models on their training views are the TextRadar columns of Tabs.~\ref{tab:supp:hm_ra_polar} and~\ref{tab:supp:hm_ra_cart}. RS: RadarSplat; RF: Radar Fields. Mean over windows.}
\label{tab:supp:nvs_hm_ra_polar}
\label{tab:supp:nvs_hm_rae_polar}
\label{tab:supp:nvs_hm_ra_cart}
\label{tab:supp:nvs_hm_rae_cart}
\scriptsize
\setlength{\tabcolsep}{2pt}
\resizebox{0.94\linewidth}{!}{%
\begin{tabular}{lcccc@{\hspace{4pt}}cccc@{\hspace{10pt}}cccc@{\hspace{4pt}}cccc}\toprule
 & \multicolumn{8}{c}{Polar} & \multicolumn{8}{c}{Cartesian} \\
\cmidrule(lr){2-9}\cmidrule(lr){10-17}
 & \multicolumn{4}{c}{RA} & \multicolumn{4}{c}{RAE} & \multicolumn{4}{c}{RA} & \multicolumn{4}{c}{RAE} \\
\cmidrule(lr){2-5}\cmidrule(lr){6-9}\cmidrule(lr){10-13}\cmidrule(lr){14-17}
Metric & RS & RF & DART & PPS & RS & RF & DART & PPS & RS & RF & DART & PPS & RS & RF & DART & PPS \\
\midrule
\multicolumn{17}{l}{\emph{A: ours, after the gain}} \\
MAE dB$\downarrow$ & 9.428 & 9.439 & 7.572 & \textbf{6.740} & n/a & 11.118 & 7.682 & \textbf{7.476} & 7.227 & 7.944 & 5.931 & \textbf{4.918} & n/a & 9.108 & 5.536 & \textbf{4.942} \\
NRMSE dB$\downarrow$ & 0.744 & 0.690 & 0.572 & \textbf{0.536} & n/a & 0.473 & 0.340 & \textbf{0.335} & 0.329 & 0.338 & 0.257 & \textbf{0.226} & n/a & 0.323 & 0.204 & \textbf{0.185} \\
$r$ dB$\uparrow$ & 0.574 & 0.790 & 0.766 & \textbf{0.802} & n/a & 0.672 & 0.699 & \textbf{0.702} & 0.892 & 0.938 & 0.944 & \textbf{0.953} & n/a & 0.862 & 0.905 & \textbf{0.912} \\
MAE lin$\downarrow$ & 1.837 & 1.486 & 1.272 & \textbf{1.144} & n/a & 0.200 & \textbf{0.169} & 0.175 & 1.065 & 0.840 & 0.661 & \textbf{0.593} & n/a & 0.118 & \textbf{0.086} & 0.087 \\
NRMSE lin$\downarrow$ & 1.178 & 0.894 & 0.931 & \textbf{0.840} & n/a & 0.911 & 0.953 & \textbf{0.897} & 1.263 & 0.884 & 0.911 & \textbf{0.816} & n/a & 0.903 & 0.938 & \textbf{0.877} \\
$r$ lin$\uparrow$ & 0.258 & 0.426 & 0.324 & \textbf{0.532} & n/a & 0.400 & 0.277 & \textbf{0.463} & 0.264 & 0.458 & 0.383 & \textbf{0.579} & n/a & 0.422 & 0.324 & \textbf{0.507} \\
MAE log512$\downarrow$ & 0.156 & 0.156 & 0.125 & \textbf{0.111} & n/a & 0.179 & 0.123 & \textbf{0.120} & 0.119 & 0.131 & 0.098 & \textbf{0.081} & n/a & 0.146 & 0.088 & \textbf{0.079} \\
NRMSE log512$\downarrow$ & 0.745 & 0.688 & 0.571 & \textbf{0.534} & n/a & 0.463 & 0.333 & \textbf{0.330} & 0.327 & 0.335 & 0.255 & \textbf{0.223} & n/a & 0.311 & 0.196 & \textbf{0.180} \\
$r$ log512$\uparrow$ & 0.574 & 0.791 & 0.766 & \textbf{0.803} & n/a & 0.682 & 0.701 & \textbf{0.703} & 0.893 & 0.939 & 0.946 & \textbf{0.955} & n/a & 0.877 & 0.913 & \textbf{0.918} \\
\midrule
\multicolumn{17}{l}{\emph{B: mmIR / 3DPS, min--max normalized}} \\
corr dB$\uparrow$ & 0.574 & 0.790 & 0.766 & \textbf{0.802} & n/a & 0.672 & 0.699 & \textbf{0.702} & 0.892 & 0.938 & 0.944 & \textbf{0.953} & n/a & 0.862 & 0.905 & \textbf{0.912} \\
PSNR dB$\uparrow$ & 15.11 & 14.95 & 19.15 & \textbf{20.32} & n/a & 12.76 & 17.13 & \textbf{17.84} & 19.74 & 15.29 & 18.15 & \textbf{22.39} & n/a & 14.25 & 18.09 & \textbf{23.17} \\
RMSE dB$\downarrow$ & 0.178 & 0.180 & 0.111 & \textbf{0.097} & n/a & 0.231 & 0.141 & \textbf{0.129} & 0.105 & 0.173 & 0.125 & \textbf{0.077} & n/a & 0.194 & 0.126 & \textbf{0.070} \\
SSIM dB$\uparrow$ & 0.310 & 0.318 & 0.338 & \textbf{0.380} & n/a & 0.124 & \textbf{0.270} & 0.184 & 0.572 & \textbf{0.607} & 0.553 & 0.599 & n/a & \textbf{0.466} & 0.466 & 0.453 \\
corr lin$\uparrow$ & 0.258 & 0.426 & 0.324 & \textbf{0.532} & n/a & 0.400 & 0.277 & \textbf{0.463} & 0.264 & 0.458 & 0.383 & \textbf{0.579} & n/a & 0.422 & 0.324 & \textbf{0.507} \\
PSNR lin$\uparrow$ & 25.76 & 24.18 & 28.34 & \textbf{35.59} & n/a & 33.02 & 37.30 & \textbf{49.05} & 29.24 & 27.00 & 31.93 & \textbf{38.52} & n/a & 36.16 & 41.05 & \textbf{52.41} \\
RMSE lin$\downarrow$ & 0.059 & 0.064 & 0.039 & \textbf{0.017} & n/a & 0.023 & 0.014 & \textbf{0.004} & 0.041 & 0.046 & 0.026 & \textbf{0.013} & n/a & 0.016 & 0.009 & \textbf{0.003} \\
SSIM lin$\uparrow$ & 0.849 & 0.563 & 0.670 & \textbf{0.899} & n/a & 0.852 & 0.843 & \textbf{0.985} & 0.895 & 0.609 & 0.766 & \textbf{0.936} & n/a & 0.787 & 0.892 & \textbf{0.992} \\
corr log512$\uparrow$ & 0.574 & 0.791 & 0.766 & \textbf{0.803} & n/a & 0.682 & 0.701 & \textbf{0.703} & 0.893 & 0.939 & 0.946 & \textbf{0.955} & n/a & 0.877 & 0.913 & \textbf{0.918} \\
PSNR log512$\uparrow$ & 15.36 & 15.30 & 18.91 & \textbf{20.25} & n/a & 12.83 & \textbf{17.95} & 17.61 & 19.81 & 15.34 & 18.20 & \textbf{22.51} & n/a & 14.44 & 18.27 & \textbf{23.48} \\
RMSE log512$\downarrow$ & 0.173 & 0.173 & 0.114 & \textbf{0.098} & n/a & 0.230 & \textbf{0.129} & 0.133 & 0.104 & 0.172 & 0.124 & \textbf{0.076} & n/a & 0.190 & 0.123 & \textbf{0.067} \\
SSIM log512$\uparrow$ & 0.311 & 0.322 & 0.333 & \textbf{0.377} & n/a & 0.126 & \textbf{0.285} & 0.185 & 0.576 & \textbf{0.610} & 0.556 & 0.604 & n/a & 0.484 & \textbf{0.485} & 0.472 \\
\midrule
\multicolumn{17}{l}{\emph{C: 4DPS, after the gain}} \\
NRMSE dB$\downarrow$ & 0.744 & 0.690 & 0.572 & \textbf{0.536} & n/a & 0.473 & 0.340 & \textbf{0.335} & 0.329 & 0.338 & 0.257 & \textbf{0.226} & n/a & 0.323 & 0.204 & \textbf{0.185} \\
PSNR dB$\uparrow$ & 18.61 & 19.04 & 20.67 & \textbf{21.29} & n/a & 18.55 & 21.43 & \textbf{21.58} & 20.66 & 20.28 & 22.63 & \textbf{23.78} & n/a & 19.15 & 23.13 & \textbf{23.99} \\
$\rho$ dB$\uparrow$ & 0.574 & 0.790 & 0.766 & \textbf{0.802} & n/a & 0.672 & 0.699 & \textbf{0.702} & 0.892 & 0.938 & 0.944 & \textbf{0.953} & n/a & 0.862 & 0.905 & \textbf{0.912} \\
SSIM dB$\uparrow$ & 0.255 & 0.245 & 0.256 & \textbf{0.300} & n/a & \textbf{0.287} & 0.278 & 0.232 & 0.471 & 0.441 & 0.485 & \textbf{0.524} & n/a & 0.481 & \textbf{0.494} & 0.457 \\
NRMSE lin$\downarrow$ & 1.178 & 0.894 & 0.931 & \textbf{0.840} & n/a & 0.911 & 0.953 & \textbf{0.897} & 1.263 & 0.884 & 0.911 & \textbf{0.816} & n/a & 0.903 & 0.938 & \textbf{0.877} \\
PSNR lin$\uparrow$ & 36.23 & 38.32 & 37.97 & \textbf{38.91} & n/a & 52.87 & 52.48 & \textbf{53.03} & 38.78 & 41.44 & 41.17 & \textbf{42.20} & n/a & 56.30 & 55.96 & \textbf{56.58} \\
$\rho$ lin$\uparrow$ & 0.258 & 0.426 & 0.324 & \textbf{0.532} & n/a & 0.400 & 0.277 & \textbf{0.463} & 0.264 & 0.458 & 0.383 & \textbf{0.579} & n/a & 0.422 & 0.324 & \textbf{0.507} \\
SSIM lin$\uparrow$ & 0.931 & 0.947 & 0.955 & \textbf{0.966} & n/a & 0.996 & 0.996 & \textbf{0.996} & 0.950 & 0.962 & 0.971 & \textbf{0.978} & n/a & 0.997 & 0.998 & \textbf{0.998} \\
NRMSE log512$\downarrow$ & 0.745 & 0.688 & 0.571 & \textbf{0.534} & n/a & 0.463 & 0.333 & \textbf{0.330} & 0.327 & 0.335 & 0.255 & \textbf{0.223} & n/a & 0.311 & 0.196 & \textbf{0.180} \\
PSNR log512$\uparrow$ & 18.50 & 18.96 & 20.59 & \textbf{21.23} & n/a & 18.87 & 21.73 & \textbf{21.83} & 20.73 & 20.38 & 22.74 & \textbf{23.93} & n/a & 19.56 & 23.56 & \textbf{24.34} \\
$\rho$ log512$\uparrow$ & 0.574 & 0.791 & 0.766 & \textbf{0.803} & n/a & 0.682 & 0.701 & \textbf{0.703} & 0.893 & 0.939 & 0.946 & \textbf{0.955} & n/a & 0.877 & 0.913 & \textbf{0.918} \\
SSIM log512$\uparrow$ & 0.254 & 0.244 & 0.254 & \textbf{0.298} & n/a & \textbf{0.304} & 0.293 & 0.244 & 0.474 & 0.444 & 0.488 & \textbf{0.527} & n/a & 0.501 & \textbf{0.513} & 0.474 \\
\midrule
\multicolumn{17}{l}{\emph{D: 4DPS occupancy, CFAR mask}} \\
$L_U$$\to$1 & 2.170 & 2.974 & 2.090 & \textbf{1.929} & n/a & 3.243 & 2.092 & \textbf{1.832} & 2.594 & 3.178 & 1.996 & \textbf{1.797} & n/a & 3.477 & 1.873 & \textbf{1.582} \\
$P_M$$\to$1 & \textbf{0.515} & 0.198 & 0.112 & 0.398 & n/a & 0.180 & 0.080 & \textbf{0.399} & \textbf{0.635} & 0.260 & 0.118 & 0.511 & n/a & 0.210 & 0.081 & \textbf{0.491} \\
$\rho_M$$\uparrow$ & 0.234 & 0.365 & 0.272 & \textbf{0.494} & n/a & 0.366 & 0.247 & \textbf{0.442} & 0.242 & 0.391 & 0.312 & \textbf{0.537} & n/a & 0.382 & 0.279 & \textbf{0.482} \\
$\sigma_U$$\to$1 & 11.821 & 4.491 & 4.959 & \textbf{3.583} & n/a & \textbf{3.905} & 4.992 & 4.931 & 14.216 & 4.742 & 3.501 & \textbf{3.335} & n/a & 3.347 & \textbf{3.252} & 3.805 \\
\bottomrule
\end{tabular}%
}
\end{table*}
\begin{table*}[tp]
\centering
\caption{\textbf{Per window, held-out views: radar image metrics}, RAE $r_{\log}$, $r_{\mathrm{lin}}$ and $\rho_M$, and RA SSIM, corr and $\rho$. RS: RadarSplat, RF: Radar Fields. RadarSplat renders range--azimuth images only, so it has no RAE columns. Bold = best.}
\label{tab:supp:nvs_hm_seq_rae_polar_a_log512_r}
\label{tab:supp:nvs_hm_seq_rae_polar_a_lin_r}
\label{tab:supp:nvs_hm_seq_rae_polar_d_lin_rho_m}
\label{tab:supp:nvs_hm_seq_ra_cart_b_lin_ssim}
\label{tab:supp:nvs_hm_seq_ra_cart_b_lin_corr}
\label{tab:supp:nvs_hm_seq_ra_polar_c_lin_rho}
\scriptsize
\setlength{\tabcolsep}{2pt}
\resizebox{\linewidth}{!}{%
\begin{tabular}{l@{\hspace{5pt}}ccc@{\hspace{5pt}}ccc@{\hspace{5pt}}ccc@{\hspace{5pt}}cccc@{\hspace{5pt}}cccc@{\hspace{5pt}}cccc}\toprule
Window & \multicolumn{3}{c}{RAE $r_{\log}$} & \multicolumn{3}{c}{RAE $r_{\mathrm{lin}}$} & \multicolumn{3}{c}{RAE $\rho_M$} & \multicolumn{4}{c}{RA SSIM} & \multicolumn{4}{c}{RA corr} & \multicolumn{4}{c}{RA $\rho$} \\
\cmidrule(lr){2-4}\cmidrule(lr){5-7}\cmidrule(lr){8-10}\cmidrule(lr){11-14}\cmidrule(lr){15-18}\cmidrule(lr){19-22}
 & RF & DART & PPS & RF & DART & PPS & RF & DART & PPS & RS & RF & DART & PPS & RS & RF & DART & PPS & RS & RF & DART & PPS \\
\midrule
\multicolumn{22}{l}{\emph{Held-out views (24)}} \\
levine\_1f\_w00a & 0.636 & 0.660 & \textbf{0.677} & 0.360 & 0.282 & \textbf{0.520} & 0.321 & 0.248 & \textbf{0.503} & 0.837 & 0.538 & 0.651 & \textbf{0.953} & 0.146 & 0.406 & 0.348 & \textbf{0.637} & 0.133 & 0.373 & 0.313 & \textbf{0.583} \\
levine\_1f\_w00b & 0.687 & \textbf{0.722} & 0.705 & 0.339 & 0.289 & \textbf{0.397} & 0.309 & 0.259 & \textbf{0.378} & 0.843 & 0.530 & 0.757 & \textbf{0.950} & 0.201 & 0.333 & 0.339 & \textbf{0.478} & 0.207 & 0.329 & 0.306 & \textbf{0.438} \\
levine\_north\_5f\_w03a & 0.640 & 0.692 & \textbf{0.707} & \textbf{0.407} & 0.316 & 0.369 & \textbf{0.360} & 0.277 & 0.328 & 0.840 & 0.566 & 0.703 & \textbf{0.892} & 0.239 & 0.491 & 0.414 & \textbf{0.527} & 0.226 & \textbf{0.423} & 0.335 & 0.422 \\
levine\_north\_5f\_w03b & 0.640 & \textbf{0.714} & 0.698 & 0.398 & 0.333 & \textbf{0.491} & 0.345 & 0.290 & \textbf{0.463} & 0.811 & 0.520 & 0.770 & \textbf{0.945} & 0.109 & 0.471 & 0.433 & \textbf{0.579} & 0.131 & 0.403 & 0.366 & \textbf{0.556} \\
moore\_1f\_w00a & 0.658 & \textbf{0.670} & 0.659 & \textbf{0.398} & 0.232 & 0.374 & \textbf{0.362} & 0.197 & 0.347 & 0.878 & 0.511 & 0.820 & \textbf{0.893} & 0.123 & 0.433 & 0.299 & \textbf{0.489} & 0.122 & 0.426 & 0.253 & \textbf{0.447} \\
moore\_1f\_w00b & 0.655 & \textbf{0.662} & 0.656 & \textbf{0.349} & 0.269 & 0.327 & \textbf{0.313} & 0.247 & 0.306 & 0.900 & 0.617 & 0.769 & \textbf{0.906} & 0.241 & 0.423 & 0.384 & \textbf{0.435} & 0.247 & \textbf{0.394} & 0.334 & 0.393 \\
moore\_1f\_w02a & \textbf{0.697} & 0.686 & 0.681 & 0.386 & 0.257 & \textbf{0.416} & 0.350 & 0.219 & \textbf{0.392} & 0.886 & 0.554 & 0.681 & \textbf{0.890} & 0.251 & 0.440 & 0.342 & \textbf{0.538} & 0.246 & 0.413 & 0.282 & \textbf{0.498} \\
moore\_1f\_w02b & 0.668 & 0.687 & \textbf{0.698} & 0.375 & 0.287 & \textbf{0.400} & 0.324 & 0.245 & \textbf{0.366} & \textbf{0.898} & 0.532 & 0.739 & 0.877 & 0.251 & 0.449 & 0.412 & \textbf{0.566} & 0.247 & 0.392 & 0.342 & \textbf{0.493} \\
moore\_2f\_w01a & 0.714 & 0.730 & \textbf{0.740} & \textbf{0.472} & 0.273 & 0.440 & \textbf{0.434} & 0.236 & 0.409 & 0.914 & 0.649 & 0.769 & \textbf{0.953} & 0.311 & 0.513 & 0.410 & \textbf{0.573} & 0.302 & 0.478 & 0.347 & \textbf{0.506} \\
moore\_2f\_w01b & 0.683 & \textbf{0.708} & 0.702 & 0.432 & 0.310 & \textbf{0.481} & 0.399 & 0.281 & \textbf{0.460} & 0.896 & 0.595 & 0.775 & \textbf{0.934} & 0.303 & 0.499 & 0.413 & \textbf{0.596} & 0.307 & 0.474 & 0.362 & \textbf{0.556} \\
moore\_2f\_w03a & 0.689 & \textbf{0.724} & 0.711 & 0.341 & 0.260 & \textbf{0.391} & 0.299 & 0.227 & \textbf{0.364} & 0.927 & 0.630 & 0.757 & \textbf{0.943} & 0.253 & 0.459 & 0.392 & \textbf{0.590} & 0.208 & 0.379 & 0.301 & \textbf{0.481} \\
moore\_2f\_w03b & 0.662 & \textbf{0.677} & 0.666 & 0.394 & 0.290 & \textbf{0.446} & 0.355 & 0.258 & \textbf{0.423} & 0.889 & 0.616 & 0.829 & \textbf{0.915} & 0.214 & 0.455 & 0.399 & \textbf{0.565} & 0.204 & 0.429 & 0.350 & \textbf{0.521} \\
moore\_3fa\_w01a & 0.727 & 0.730 & \textbf{0.738} & 0.456 & 0.300 & \textbf{0.543} & 0.420 & 0.267 & \textbf{0.523} & 0.930 & 0.666 & 0.815 & \textbf{0.964} & 0.447 & 0.488 & 0.416 & \textbf{0.644} & 0.430 & 0.476 & 0.353 & \textbf{0.611} \\
moore\_3fa\_w01b & 0.652 & 0.681 & \textbf{0.692} & 0.377 & 0.227 & \textbf{0.450} & 0.348 & 0.202 & \textbf{0.433} & 0.867 & 0.663 & 0.699 & \textbf{0.958} & 0.231 & 0.475 & 0.334 & \textbf{0.571} & 0.218 & 0.437 & 0.274 & \textbf{0.524} \\
moore\_3fc\_w00a & 0.716 & \textbf{0.771} & 0.763 & 0.477 & 0.357 & \textbf{0.557} & 0.437 & 0.319 & \textbf{0.533} & 0.888 & 0.774 & 0.815 & \textbf{0.968} & 0.323 & 0.542 & 0.426 & \textbf{0.681} & 0.322 & 0.505 & 0.388 & \textbf{0.628} \\
moore\_3fc\_w00b & 0.716 & \textbf{0.766} & 0.758 & 0.494 & 0.356 & \textbf{0.577} & 0.450 & 0.320 & \textbf{0.551} & 0.924 & 0.647 & 0.732 & \textbf{0.961} & 0.395 & 0.534 & 0.437 & \textbf{0.693} & 0.411 & 0.512 & 0.389 & \textbf{0.655} \\
skirkanich\_base\_w02a & 0.659 & \textbf{0.702} & 0.685 & 0.360 & 0.301 & \textbf{0.513} & 0.330 & 0.278 & \textbf{0.501} & 0.896 & 0.632 & 0.818 & \textbf{0.962} & 0.163 & 0.441 & 0.425 & \textbf{0.643} & 0.151 & 0.404 & 0.365 & \textbf{0.583} \\
skirkanich\_base\_w02b & 0.661 & \textbf{0.710} & 0.694 & 0.396 & 0.289 & \textbf{0.527} & 0.372 & 0.264 & \textbf{0.516} & 0.924 & 0.654 & 0.806 & \textbf{0.966} & 0.233 & 0.464 & 0.396 & \textbf{0.644} & 0.240 & 0.435 & 0.341 & \textbf{0.591} \\
skirkanich\_base\_w03a & 0.740 & \textbf{0.746} & 0.735 & 0.383 & 0.248 & \textbf{0.445} & 0.359 & 0.218 & \textbf{0.431} & 0.934 & 0.640 & 0.821 & \textbf{0.970} & 0.263 & 0.396 & 0.336 & \textbf{0.486} & 0.265 & 0.393 & 0.296 & \textbf{0.493} \\
skirkanich\_base\_w03b & \textbf{0.753} & 0.729 & 0.729 & 0.434 & 0.279 & \textbf{0.554} & 0.409 & 0.249 & \textbf{0.540} & 0.923 & 0.585 & 0.819 & \textbf{0.948} & 0.321 & 0.479 & 0.418 & \textbf{0.659} & 0.287 & 0.431 & 0.330 & \textbf{0.623} \\
skirkanich\_base\_w04a & 0.664 & 0.684 & \textbf{0.694} & 0.408 & 0.286 & \textbf{0.435} & 0.387 & 0.264 & \textbf{0.425} & 0.915 & 0.632 & 0.805 & \textbf{0.931} & 0.322 & 0.447 & 0.410 & \textbf{0.511} & 0.327 & 0.428 & 0.331 & \textbf{0.490} \\
skirkanich\_base\_w04b & 0.733 & 0.736 & \textbf{0.744} & 0.459 & 0.281 & \textbf{0.529} & 0.433 & 0.250 & \textbf{0.512} & 0.917 & 0.622 & 0.816 & \textbf{0.929} & 0.373 & 0.485 & 0.413 & \textbf{0.646} & 0.366 & 0.473 & 0.319 & \textbf{0.602} \\
towne\_2f\_along\_w01a & 0.652 & 0.638 & \textbf{0.679} & 0.370 & 0.163 & \textbf{0.478} & 0.345 & 0.158 & \textbf{0.465} & 0.927 & 0.635 & 0.761 & \textbf{0.934} & 0.315 & 0.444 & 0.280 & \textbf{0.597} & 0.318 & 0.426 & 0.226 & \textbf{0.562} \\
towne\_2f\_along\_w01b & 0.660 & 0.608 & \textbf{0.666} & 0.347 & 0.168 & \textbf{0.453} & 0.323 & 0.151 & \textbf{0.443} & \textbf{0.919} & 0.599 & 0.669 & 0.918 & 0.298 & 0.423 & 0.326 & \textbf{0.550} & 0.275 & 0.383 & 0.276 & \textbf{0.511} \\
\bottomrule
\end{tabular}
}
\end{table*}

\subsection{3D geometry: all metrics}
\label{app:results:geometry}
Back-projection is reported over 1, 2, 4 and 10 rotations. Values are means over the sequences of each dataset, and clouds are scored at their native point counts, with the scoring and cuts of Sec.~\ref{app:results:protocol}. In Fig.~\ref{fig:geometry}, every panel shows the output after the floor and sensor-trail cuts; each row uses one camera, and points more than 0.5\,m above the sensor are not drawn. In each scene we chose the wall where the PPS wall is straight and continuous and back-projection deviates most from the LiDAR wall; only in the third row is the PPS wall as thin as the LiDAR's. On these sequences PPS reaches an F-score at 10\,cm of 0.748--0.810, coherent BP 0.597--0.694 and Radar Fields 0.102--0.227.
\begin{table*}[tp]
\centering
\caption{\textbf{3D geometry at 5, 10 and 25\,cm, distances and point counts, LiDAR ground truth (merged with LiDAR-only odometry and loop closure)}. P: share of the method's points within $t$ of the full LiDAR ground truth; C: share of the radar-visible ground truth (range, $\pm45^\circ$ elevation, line of sight) within $t$ of the method's points; F: harmonic mean. HD: modified Hausdorff, $\max$ of the two mean directed distances (cm); CD: pooled RMS of both directed distances (cm). Points: size of the scored cloud (more is not better; not bolded by meaning). Our initialization: all initial points at their initial positions, before fitting. Mean over sequences.}
\label{tab:supp:geo_main_5cm}
\label{tab:supp:geo_main_10cm}
\label{tab:supp:geo_main_25cm}
\label{tab:supp:geo_main_dist}
\scriptsize
\setlength{\tabcolsep}{2.4pt}
\resizebox{\linewidth}{!}{%
\begin{tabular}{l@{\hspace{6pt}}ccc@{\hspace{6pt}}ccc@{\hspace{6pt}}ccc@{\hspace{6pt}}ccc}\toprule
 & \multicolumn{3}{c}{5\,cm} & \multicolumn{3}{c}{10\,cm} & \multicolumn{3}{c}{25\,cm} & \multicolumn{3}{c}{Distances and points} \\
\cmidrule(lr){2-4}\cmidrule(lr){5-7}\cmidrule(lr){8-10}\cmidrule(lr){11-13}
Method & P@5$\uparrow$ & C@5$\uparrow$ & F@5$\uparrow$ & P@10$\uparrow$ & C@10$\uparrow$ & F@10$\uparrow$ & P@25$\uparrow$ & C@25$\uparrow$ & F@25$\uparrow$ & HD$\downarrow$ & CD$\downarrow$ & points$\uparrow$ \\
\midrule
\multicolumn{13}{l}{\textbf{PanoRadar (18)}} \\
\multicolumn{13}{l}{\emph{Fitted radar renderers}} \\
RadarSplat~\cite{kung2025radarsplat} & 0.024 & 0.018 & 0.020 & 0.059 & 0.046 & 0.050 & 0.156 & 0.113 & 0.124 & 203.7 & 180.2 & 171004 \\
RadarSplat, ungated & 0.016 & 0.018 & 0.017 & 0.039 & 0.046 & 0.041 & 0.104 & 0.113 & 0.102 & 324.4 & 249.2 & 256534 \\
RadarSplat, centres & 0.026 & 0.004 & 0.007 & 0.063 & 0.031 & 0.040 & 0.159 & 0.255 & 0.186 & 204.1 & 114.8 & 13188 \\
RadarSplat, centres, ungated & 0.018 & 0.004 & 0.006 & 0.042 & 0.031 & 0.034 & 0.107 & 0.255 & 0.144 & 317.4 & 127.7 & 19732 \\
Radar Fields~\cite{10.1145/3641519.3657510} & 0.045 & 0.385 & 0.080 & 0.109 & 0.911 & 0.194 & 0.240 & 0.973 & 0.381 & 127.2 & 131.2 & 869784 \\
Radar Fields, occupancy & 0.019 & 0.431 & 0.036 & 0.049 & \textbf{0.971} & 0.094 & 0.124 & \textbf{0.993} & 0.219 & 208.2 & 232.1 & 2628780 \\
DART~\cite{huang2024dart} & 0.036 & 0.367 & 0.065 & 0.079 & 0.853 & 0.144 & 0.184 & 0.955 & 0.306 & 188.9 & 192.1 & 932977 \\
\multicolumn{13}{l}{\emph{Signal processing (raw clouds)}} \\
Coherent BP~\cite{pieraccini2017arcsar} & 0.298 & 0.676 & 0.411 & 0.506 & 0.835 & 0.629 & 0.792 & 0.952 & 0.864 & 21.6 & 40.5 & 5843023 \\
Coherent BP, 2 rot. & 0.303 & 0.617 & 0.404 & 0.514 & 0.804 & 0.625 & 0.798 & 0.942 & 0.863 & 21.0 & 37.4 & 2977480 \\
Coherent BP, 4 rot. & 0.308 & 0.538 & 0.389 & 0.521 & 0.756 & 0.615 & 0.804 & 0.924 & 0.859 & 20.3 & 34.3 & 1544024 \\
Coherent BP, 10 rot. & 0.308 & 0.408 & 0.347 & 0.524 & 0.659 & 0.581 & 0.804 & 0.883 & 0.841 & 20.2 & 32.3 & 656660 \\
Incoherent BP & 0.275 & 0.517 & 0.357 & 0.458 & 0.632 & 0.528 & 0.727 & 0.775 & 0.748 & 29.5 & 39.9 & 7564841 \\
Incoherent BP, 2 rot. & 0.280 & 0.457 & 0.344 & 0.464 & 0.583 & 0.514 & 0.732 & 0.739 & 0.734 & 32.3 & 43.1 & 3704259 \\
Incoherent BP, 4 rot. & 0.282 & 0.388 & 0.323 & 0.466 & 0.531 & 0.494 & 0.735 & 0.705 & 0.718 & 34.8 & 48.4 & 1799382 \\
Incoherent BP, 10 rot. & 0.282 & 0.279 & 0.276 & 0.465 & 0.439 & 0.448 & 0.731 & 0.650 & 0.686 & 41.1 & 62.5 & 680755 \\
Beamforming + CFAR~\cite{lai2024enabling} & 0.354 & 0.412 & 0.374 & 0.579 & 0.495 & 0.527 & 0.878 & 0.636 & 0.731 & 36.5 & 42.2 & 8638204 \\
Beamforming, argmax & 0.245 & \textbf{0.767} & 0.369 & 0.415 & 0.896 & 0.566 & 0.665 & 0.979 & 0.791 & 47.3 & 93.2 & 15007688 \\
Capon~\cite{capon1969high} & 0.256 & 0.488 & 0.331 & 0.451 & 0.757 & 0.561 & 0.731 & 0.953 & 0.826 & 44.1 & 94.6 & \textbf{17725845} \\
MUSIC~\cite{schmidt1986multiple} & 0.258 & 0.491 & 0.333 & 0.457 & 0.760 & 0.567 & 0.736 & 0.952 & 0.829 & 43.3 & 93.5 & 17377217 \\
Occupancy grid~\cite{elfes1989using} & 0.024 & 0.124 & 0.040 & 0.058 & 0.393 & 0.100 & 0.152 & 0.739 & 0.249 & 172.2 & 147.9 & 606930 \\
\multicolumn{13}{l}{\emph{Ours}} \\
Our initialization & 0.207 & 0.225 & 0.192 & 0.386 & 0.607 & 0.432 & 0.621 & 0.792 & 0.669 & 62.7 & 51.8 & 91099 \\
\textbf{PPS (ours)} & \textbf{0.474} & 0.505 & \textbf{0.486} & \textbf{0.694} & 0.723 & \textbf{0.707} & \textbf{0.911} & 0.906 & \textbf{0.908} & \textbf{14.1} & \textbf{29.0} & 1436335 \\
\midrule
\multicolumn{13}{l}{\textbf{TextRadar (24)}} \\
\multicolumn{13}{l}{\emph{Fitted radar renderers}} \\
RadarSplat~\cite{kung2025radarsplat} & 0.023 & 0.018 & 0.020 & 0.057 & 0.045 & 0.049 & 0.157 & 0.111 & 0.126 & 189.8 & 167.2 & 183592 \\
RadarSplat, ungated & 0.015 & 0.018 & 0.016 & 0.037 & 0.045 & 0.040 & 0.102 & 0.111 & 0.102 & 332.1 & 246.0 & 284671 \\
RadarSplat, centres & 0.026 & 0.003 & 0.006 & 0.061 & 0.026 & 0.036 & 0.161 & 0.232 & 0.185 & 191.0 & 112.0 & 12855 \\
RadarSplat, centres, ungated & 0.017 & 0.003 & 0.005 & 0.040 & 0.026 & 0.031 & 0.105 & 0.232 & 0.141 & 325.3 & 125.1 & 19785 \\
Radar Fields~\cite{10.1145/3641519.3657510} & 0.043 & 0.369 & 0.077 & 0.099 & 0.903 & 0.178 & 0.214 & 0.979 & 0.347 & 137.9 & 132.9 & 955090 \\
Radar Fields, occupancy & 0.019 & 0.431 & 0.036 & 0.049 & \textbf{0.979} & 0.093 & 0.124 & \textbf{0.998} & 0.219 & 210.1 & 230.7 & 2900990 \\
DART~\cite{huang2024dart} & 0.034 & 0.334 & 0.062 & 0.074 & 0.807 & 0.134 & 0.173 & 0.959 & 0.289 & 179.4 & 175.0 & 999513 \\
\multicolumn{13}{l}{\emph{Signal processing (raw clouds)}} \\
Coherent BP~\cite{pieraccini2017arcsar} & 0.275 & 0.555 & 0.365 & 0.469 & 0.783 & 0.584 & 0.779 & 0.967 & 0.862 & 22.0 & 37.6 & 2417329 \\
Coherent BP, 2 rot. & 0.277 & 0.480 & 0.348 & 0.473 & 0.734 & 0.573 & 0.785 & 0.956 & 0.861 & 21.5 & 33.7 & 1250223 \\
Coherent BP, 4 rot. & 0.274 & 0.388 & 0.319 & 0.472 & 0.664 & 0.549 & 0.788 & 0.936 & 0.855 & 21.2 & 29.9 & 642468 \\
Coherent BP, 10 rot. & 0.263 & 0.252 & 0.255 & 0.458 & 0.534 & 0.491 & 0.778 & 0.886 & 0.827 & 21.9 & 27.8 & 268632 \\
Incoherent BP & 0.293 & 0.453 & 0.353 & 0.487 & 0.589 & 0.530 & 0.772 & 0.768 & 0.768 & 25.2 & 43.2 & 2883987 \\
Incoherent BP, 2 rot. & 0.295 & 0.378 & 0.329 & 0.490 & 0.533 & 0.507 & 0.776 & 0.731 & 0.751 & 27.2 & 46.5 & 1422127 \\
Incoherent BP, 4 rot. & 0.291 & 0.286 & 0.287 & 0.488 & 0.460 & 0.470 & 0.776 & 0.684 & 0.725 & 30.8 & 51.8 & 689320 \\
Incoherent BP, 10 rot. & 0.276 & 0.164 & 0.204 & 0.469 & 0.328 & 0.383 & 0.757 & 0.589 & 0.660 & 38.7 & 62.8 & 257819 \\
Beamforming + CFAR~\cite{lai2024enabling} & 0.292 & 0.358 & 0.317 & 0.511 & 0.481 & 0.491 & 0.857 & 0.679 & 0.756 & 32.3 & 46.0 & 3824628 \\
Beamforming, argmax & 0.247 & \textbf{0.656} & 0.357 & 0.412 & 0.851 & 0.553 & 0.672 & 0.986 & 0.798 & 42.5 & 82.9 & 6439355 \\
Capon~\cite{capon1969high} & 0.229 & 0.367 & 0.280 & 0.386 & 0.610 & 0.470 & 0.657 & 0.925 & 0.767 & 43.1 & 84.3 & \textbf{7303102} \\
MUSIC~\cite{schmidt1986multiple} & 0.224 & 0.418 & 0.289 & 0.384 & 0.703 & 0.493 & 0.663 & 0.964 & 0.784 & 42.7 & 83.6 & 7183830 \\
Occupancy grid~\cite{elfes1989using} & 0.031 & 0.109 & 0.048 & 0.070 & 0.363 & 0.115 & 0.179 & 0.782 & 0.287 & 157.2 & 119.4 & 436655 \\
\multicolumn{13}{l}{\emph{Ours}} \\
Our initialization & 0.321 & 0.170 & 0.218 & 0.528 & 0.501 & 0.506 & 0.778 & 0.760 & 0.763 & 32.7 & 44.3 & 33160 \\
\textbf{PPS (ours)} & \textbf{0.444} & 0.516 & \textbf{0.475} & \textbf{0.653} & 0.727 & \textbf{0.685} & \textbf{0.885} & 0.930 & \textbf{0.906} & \textbf{13.4} & \textbf{24.7} & 1186827 \\
\bottomrule
\end{tabular}
}
\end{table*}

\begin{table*}[tp]
\centering
\caption{\textbf{Voted clouds, LiDAR ground truth (merged with LiDAR-only odometry and loop closure)}: each signal-processing baseline's per-rotation detections kept where seen from at least 12 rotations, the rule of our initialization. Definitions as in Table~\ref{tab:supp:geo_main_5cm}. --: undefined (precision and distances) because the voted cloud is empty on some sequences; coverage and F count an empty cloud as 0. Empty clouds (sequences): PanoRadar Coherent BP, 10 rot. 6/18; PanoRadar Coherent BP, 4 rot. 2/18; PanoRadar Incoherent BP, 10 rot. 7/18; PanoRadar Incoherent BP, 2 rot. 1/18; PanoRadar Incoherent BP, 4 rot. 2/18; TextRadar Coherent BP, 10 rot. 24/24; TextRadar Incoherent BP, 10 rot. 24/24; TextRadar Incoherent BP, 4 rot. 13/24.}
\label{tab:supp:geo_main_voted}
\scriptsize
\setlength{\tabcolsep}{2.4pt}
\resizebox{\linewidth}{!}{%
\begin{tabular}{lcccccc@{\hspace{8pt}}cccccc}\toprule
 & \multicolumn{6}{c}{PanoRadar (18)} & \multicolumn{6}{c}{TextRadar (24)} \\
\cmidrule(lr){2-7}\cmidrule(lr){8-13}
Method & P@10$\uparrow$ & C@10$\uparrow$ & F@10$\uparrow$ & F@25$\uparrow$ & HD$\downarrow$ & CD$\downarrow$ & P@10$\uparrow$ & C@10$\uparrow$ & F@10$\uparrow$ & F@25$\uparrow$ & HD$\downarrow$ & CD$\downarrow$ \\
\midrule
\multicolumn{13}{l}{\emph{Signal processing, voted with our initialization rule (seen from $\geq$12 rotations)}} \\
Coherent BP, voted & 0.471 & 0.466 & 0.444 & 0.716 & 33.0 & 54.1 & 0.492 & 0.298 & 0.365 & 0.726 & 34.9 & 59.9 \\
Coherent BP, 2 rot., voted & 0.545 & 0.350 & 0.392 & 0.645 & 58.5 & 87.5 & 0.552 & 0.134 & 0.208 & 0.564 & 62.7 & 100.6 \\
Coherent BP, 4 rot., voted & -- & 0.215 & 0.291 & 0.539 & -- & -- & 0.618 & 0.021 & 0.037 & 0.188 & 178.1 & 233.9 \\
Coherent BP, 10 rot., voted & -- & 0.055 & 0.093 & 0.245 & -- & -- & -- & 0.000 & 0.000 & 0.000 & -- & -- \\
Incoherent BP, voted & 0.379 & 0.295 & 0.315 & 0.522 & 72.7 & 113.4 & 0.493 & 0.104 & 0.168 & 0.378 & 96.5 & 136.1 \\
Incoherent BP, 2 rot., voted & -- & 0.173 & 0.231 & 0.405 & -- & -- & 0.566 & 0.023 & 0.042 & 0.138 & 205.2 & 258.8 \\
Incoherent BP, 4 rot., voted & -- & 0.072 & 0.119 & 0.249 & -- & -- & -- & 0.003 & 0.005 & 0.019 & -- & -- \\
Incoherent BP, 10 rot., voted & -- & 0.006 & 0.013 & 0.046 & -- & -- & -- & 0.000 & 0.000 & 0.000 & -- & -- \\
Beamforming + CFAR, voted & 0.514 & 0.317 & 0.378 & 0.553 & 69.3 & 102.0 & 0.523 & 0.228 & 0.313 & 0.530 & 75.5 & 112.1 \\
Beamforming, argmax, voted & 0.338 & 0.568 & 0.390 & 0.647 & 63.9 & 52.7 & 0.444 & 0.428 & 0.429 & 0.723 & 34.6 & 45.0 \\
Capon, voted & 0.499 & 0.229 & 0.290 & 0.585 & 54.8 & 68.9 & 0.416 & 0.159 & 0.225 & 0.515 & 47.8 & 57.9 \\
MUSIC, voted & 0.506 & 0.224 & 0.287 & 0.589 & 54.5 & 68.8 & 0.458 & 0.165 & 0.237 & 0.553 & 45.2 & 58.6 \\
\midrule
\multicolumn{13}{l}{\emph{Ours}} \\
Our initialization & 0.386 & 0.607 & 0.432 & 0.669 & 62.7 & 51.8 & 0.528 & 0.501 & 0.506 & 0.763 & 32.7 & 44.3 \\
\textbf{PPS (ours)} & \textbf{0.694} & \textbf{0.723} & \textbf{0.707} & \textbf{0.908} & \textbf{14.1} & \textbf{29.0} & \textbf{0.653} & \textbf{0.727} & \textbf{0.685} & \textbf{0.906} & \textbf{13.4} & \textbf{24.7} \\
\bottomrule
\end{tabular}
}
\end{table*}
\begin{table*}[tp]
\centering
\caption{\textbf{Metrics of mmIR}~\cite{mmIR2026} (left) \textbf{and of RadarHD and mmNorm} (right), with their definitions, LiDAR ground truth. mmIR: 50\,cm threshold; RMSE = mean of the two directed RMSEs (cm); R-CD as defined by RadarSplat~\cite{kung2025radarsplat}, the squared Chamfer distance over the squared LiDAR diameter. CD (RadarHD): mean of the two mean directed distances; MHD (RadarHD): the larger of the two median directed distances; HD (classic): the larger of the two maximum directed distances; F@1.5 (mmNorm): F-score at 1.5\,cm. Distances in cm.}
\label{tab:supp:geo_mmir}
\label{tab:supp:geo_other}
\scriptsize
\setlength{\tabcolsep}{2pt}
\resizebox{\linewidth}{!}{%
\begin{tabular}{lcccccccccccc@{\hspace{10pt}}cccccccc}\toprule
 & \multicolumn{12}{c}{mmIR} & \multicolumn{8}{c}{RadarHD and mmNorm} \\
\cmidrule(lr){2-13}\cmidrule(lr){14-21}
 & \multicolumn{6}{c}{PanoRadar (18)} & \multicolumn{6}{c}{TextRadar (24)} & \multicolumn{4}{c}{PanoRadar (18)} & \multicolumn{4}{c}{TextRadar (24)} \\
\cmidrule(lr){2-7}\cmidrule(lr){8-13}\cmidrule(lr){14-17}\cmidrule(lr){18-21}
Method & Prec.@50$\uparrow$ & Rec.@50$\uparrow$ & F1@50$\uparrow$ & Acc.@50$\uparrow$ & RMSE$\downarrow$ & R-CD$\downarrow$ & Prec.@50$\uparrow$ & Rec.@50$\uparrow$ & F1@50$\uparrow$ & Acc.@50$\uparrow$ & RMSE$\downarrow$ & R-CD$\downarrow$ & CD (RadarHD)$\downarrow$ & MHD (RadarHD)$\downarrow$ & HD (classic)$\downarrow$ & F@1.5 (mmNorm)$\uparrow$ & CD (RadarHD)$\downarrow$ & MHD (RadarHD)$\downarrow$ & HD (classic)$\downarrow$ & F@1.5 (mmNorm)$\uparrow$ \\
\midrule
\multicolumn{21}{l}{\emph{Fitted radar renderers}} \\
RadarSplat & 0.259 & 0.233 & 0.234 & 0.235 & 209.7 & 0.022 & 0.280 & 0.231 & 0.245 & 0.236 & 196.8 & 0.021 & 161.2 & 157.5 & 801.3 & 0.002 & 150.7 & 146.7 & 778.1 & 0.002 \\
RadarSplat, ungated & 0.173 & 0.233 & 0.189 & 0.215 & 284.1 & 0.044 & 0.182 & 0.231 & 0.197 & 0.216 & 286.4 & 0.048 & 221.6 & 267.2 & 1219.9 & 0.002 & 222.3 & 266.5 & 1231.6 & 0.002 \\
RadarSplat, centres & 0.262 & 0.478 & 0.324 & 0.469 & 190.8 & 0.020 & 0.282 & 0.437 & 0.335 & 0.432 & 182.4 & 0.019 & 142.4 & 154.7 & 790.8 & 0.000 & 135.5 & 143.1 & 770.5 & 0.000 \\
RadarSplat, centres, ungated & 0.176 & 0.478 & 0.248 & 0.465 & 259.8 & 0.040 & 0.185 & 0.437 & 0.253 & 0.429 & 265.5 & 0.045 & 199.0 & 262.2 & 1195.4 & 0.000 & 202.7 & 263.5 & 1206.9 & 0.000 \\
Radar Fields & 0.384 & 0.991 & 0.548 & 0.668 & 96.8 & 0.007 & 0.344 & 0.994 & 0.506 & 0.664 & 98.8 & 0.009 & 67.4 & 84.8 & 742.3 & 0.000 & 72.5 & 101.1 & 677.3 & 0.000 \\
Radar Fields, occupancy & 0.215 & \textbf{0.996} & 0.350 & 0.394 & 137.6 & 0.015 & 0.219 & \textbf{0.999} & 0.355 & 0.411 & 136.2 & 0.016 & 107.2 & 177.0 & 754.1 & 0.000 & 107.7 & 181.1 & 733.4 & 0.000 \\
DART & 0.300 & 0.975 & 0.453 & 0.604 & 140.1 & 0.016 & 0.293 & 0.977 & 0.443 & 0.621 & 133.3 & 0.015 & 99.5 & 134.6 & 820.5 & 0.008 & 95.4 & 133.0 & 795.9 & 0.008 \\
\midrule
\multicolumn{21}{l}{\emph{Signal processing (raw clouds)}} \\
Coherent BP & 0.910 & 0.986 & 0.946 & 0.923 & 30.4 & 0.001 & 0.913 & 0.994 & 0.951 & 0.934 & 27.7 & 0.001 & 14.7 & 10.1 & 593.4 & 0.128 & 14.7 & 11.3 & 582.6 & 0.102 \\
Coherent BP, 2 rot. & 0.914 & 0.983 & 0.947 & 0.933 & 30.4 & 0.001 & 0.916 & 0.992 & 0.952 & 0.947 & 28.0 & 0.000 & 14.9 & 9.8 & 577.9 & 0.117 & 15.0 & 11.1 & 569.6 & 0.086 \\
Coherent BP, 4 rot. & 0.918 & 0.977 & 0.946 & 0.940 & 30.9 & 0.001 & 0.919 & 0.989 & 0.952 & 0.958 & 28.8 & 0.000 & 15.4 & 9.6 & 568.4 & 0.101 & 15.7 & 11.1 & 554.6 & 0.064 \\
Coherent BP, 10 rot. & 0.920 & 0.960 & 0.939 & 0.938 & 32.8 & 0.001 & 0.914 & 0.980 & 0.946 & 0.961 & 31.5 & 0.001 & 16.9 & 9.8 & 535.5 & 0.073 & 17.7 & 11.7 & 526.1 & 0.036 \\
Incoherent BP & 0.885 & 0.871 & 0.876 & 0.882 & 46.1 & 0.001 & 0.904 & 0.888 & 0.895 & 0.897 & 44.3 & 0.001 & 24.2 & 12.5 & 596.4 & 0.130 & 22.1 & 11.0 & 553.9 & 0.116 \\
Incoherent BP, 2 rot. & 0.888 & 0.848 & 0.867 & 0.877 & 48.6 & 0.001 & 0.906 & 0.868 & 0.886 & 0.886 & 46.1 & 0.001 & 25.9 & 12.5 & 608.2 & 0.117 & 23.6 & 11.4 & 559.7 & 0.093 \\
Incoherent BP, 4 rot. & 0.890 & 0.828 & 0.856 & 0.862 & 50.3 & 0.002 & 0.908 & 0.841 & 0.872 & 0.861 & 48.2 & 0.001 & 27.5 & 13.2 & 621.2 & 0.098 & 25.7 & 13.3 & 581.8 & 0.065 \\
Incoherent BP, 10 rot. & 0.888 & 0.796 & 0.837 & 0.825 & 55.9 & 0.002 & 0.901 & 0.784 & 0.837 & 0.799 & 52.9 & 0.001 & 31.1 & 16.1 & 647.1 & 0.067 & 30.1 & 19.6 & 617.2 & 0.034 \\
Beamforming + CFAR & 0.955 & 0.763 & 0.844 & 0.925 & 50.5 & 0.001 & 0.947 & 0.816 & 0.875 & 0.918 & 50.0 & 0.001 & 26.2 & 14.5 & \textbf{483.4} & \textbf{0.147} & 25.4 & 12.5 & \textbf{478.1} & 0.108 \\
Beamforming, argmax & 0.785 & 0.995 & 0.877 & 0.802 & 54.3 & 0.002 & 0.809 & 0.999 & 0.894 & 0.833 & 48.7 & 0.002 & 26.3 & 13.9 & 724.4 & 0.120 & 24.0 & 13.8 & 703.4 & 0.111 \\
Capon & 0.829 & 0.991 & 0.902 & 0.839 & 56.4 & 0.002 & 0.816 & 0.993 & 0.895 & 0.835 & 52.1 & 0.002 & 26.5 & 12.1 & 718.9 & 0.076 & 26.8 & 15.1 & 706.0 & 0.078 \\
MUSIC & 0.832 & 0.990 & 0.903 & 0.842 & 55.9 & 0.002 & 0.817 & 0.996 & 0.897 & 0.837 & 50.4 & 0.002 & 26.1 & 11.8 & 719.8 & 0.076 & 25.6 & 14.9 & 705.9 & 0.076 \\
Occupancy grid & 0.263 & 0.895 & 0.402 & 0.624 & 128.3 & 0.011 & 0.311 & 0.975 & 0.465 & 0.760 & 115.0 & 0.011 & 97.3 & 141.8 & 726.8 & 0.004 & 87.1 & 121.3 & 705.0 & 0.003 \\
\midrule
\multicolumn{21}{l}{\emph{Ours}} \\
\textbf{PPS (ours)} & \textbf{0.962} & 0.970 & \textbf{0.966} & \textbf{0.963} & \textbf{26.9} & \textbf{0.000} & \textbf{0.963} & 0.983 & \textbf{0.973} & \textbf{0.970} & \textbf{23.0} & \textbf{0.000} & \textbf{12.2} & \textbf{6.0} & 597.0 & 0.139 & \textbf{11.4} & \textbf{6.5} & 583.8 & \textbf{0.143} \\
\bottomrule
\end{tabular}
}
\end{table*}

\begin{table*}[tp]
\centering
\caption{\textbf{Per sequence: F@10 (left), CD (cm, middle) and P@10 (right), LiDAR ground truth}. P@10 is given for the four methods of the geometry gallery (Figs.~\ref{fig:supp:geogallery:panoradar:1}--\ref{fig:supp:geogallery:textradar:3}). RS: RadarSplat, RF: Radar Fields, BP: coherent back-projection, BP10: coherent back-projection over 10 rotations, BF: beamforming + CFAR, BFa: beamforming argmax, Init.: our initialization. Bold = best in the F@10 and CD blocks.}
\label{tab:supp:geo_seq_main_f}
\label{tab:supp:geo_seq_main_cd}
\scriptsize
\setlength{\tabcolsep}{2pt}
\resizebox{\linewidth}{!}{%
\begin{tabular}{lcccccccccc@{\hspace{10pt}}cccccccccc@{\hspace{10pt}}cccc}\toprule
 & \multicolumn{10}{c}{F@10$\uparrow$} & \multicolumn{10}{c}{CD (cm)$\downarrow$} & \multicolumn{4}{c}{P@10$\uparrow$ (gallery methods)} \\
\cmidrule(lr){2-11}\cmidrule(lr){12-21}\cmidrule(lr){22-25}
Sequence & RS & RF & DART & BP & BP10 & BF & BFa & Capon & Init. & \textbf{PPS} & RS & RF & DART & BP & BP10 & BF & BFa & Capon & Init. & \textbf{PPS} & BP & BF & RF & \textbf{PPS} \\
\midrule
\multicolumn{25}{l}{\emph{PanoRadar (18)}} \\
3401\_Walnut-005 & 0.036 & 0.149 & 0.098 & 0.528 & 0.429 & 0.497 & 0.465 & 0.432 & 0.342 & \textbf{0.630} & 189.8 & 150.1 & 190.7 & 46.6 & 34.4 & 41.3 & 100.8 & 103.1 & 80.9 & \textbf{31.4} & 0.432 & 0.544 & 0.081 & 0.639 \\
art\_library-003 & 0.054 & 0.218 & 0.135 & 0.660 & 0.637 & 0.548 & 0.600 & 0.662 & 0.511 & \textbf{0.734} & 231.5 & 135.3 & 285.4 & \textbf{31.5} & 38.6 & 39.3 & 90.4 & 86.9 & 57.4 & 32.5 & 0.538 & 0.520 & 0.123 & 0.704 \\
leidy\_lab-002 & 0.049 & 0.227 & 0.191 & 0.599 & 0.538 & 0.425 & 0.551 & 0.541 & 0.468 & \textbf{0.706} & 145.4 & 100.4 & 114.4 & 40.2 & 31.5 & 50.2 & 85.3 & 81.0 & 40.4 & \textbf{24.6} & 0.474 & 0.567 & 0.129 & 0.692 \\
leidy\_lab-006 & 0.043 & 0.182 & 0.167 & 0.533 & 0.484 & 0.353 & 0.495 & 0.542 & 0.411 & \textbf{0.623} & 149.9 & 108.4 & 140.0 & 59.8 & 42.8 & 51.2 & 87.8 & 83.4 & 55.0 & \textbf{39.8} & 0.437 & 0.608 & 0.102 & 0.655 \\
leidy\_lab-007 & 0.046 & 0.204 & 0.141 & 0.648 & 0.625 & 0.525 & 0.573 & 0.573 & 0.462 & \textbf{0.757} & 192.1 & 101.8 & 192.7 & 29.9 & 30.9 & 43.7 & 87.4 & 100.0 & 51.9 & \textbf{27.4} & 0.518 & 0.531 & 0.114 & 0.759 \\
leidy\_lab-008 & 0.055 & 0.241 & 0.163 & 0.627 & 0.597 & 0.500 & 0.566 & 0.544 & 0.409 & \textbf{0.744} & 184.3 & 85.5 & 168.7 & 29.8 & \textbf{28.3} & 41.7 & 89.4 & 97.8 & 55.9 & 29.7 & 0.498 & 0.547 & 0.138 & 0.758 \\
leidy\_lab-009 & 0.064 & 0.237 & 0.189 & 0.733 & 0.687 & 0.581 & 0.672 & 0.689 & 0.557 & \textbf{0.793} & 145.5 & 102.3 & 141.3 & 36.7 & 27.8 & 25.8 & 73.1 & 63.6 & 30.7 & \textbf{23.0} & 0.622 & 0.711 & 0.136 & 0.819 \\
levine\_extra-000 & 0.051 & 0.157 & 0.133 & 0.570 & 0.505 & 0.535 & 0.521 & 0.515 & 0.475 & \textbf{0.700} & 168.1 & 132.9 & 183.2 & 41.2 & 30.1 & 29.1 & 80.3 & 79.7 & 34.2 & \textbf{21.6} & 0.436 & 0.534 & 0.087 & 0.665 \\
levine\_extra-002 & 0.050 & 0.150 & 0.122 & 0.600 & 0.538 & 0.556 & 0.534 & 0.542 & 0.456 & \textbf{0.715} & 186.1 & 151.4 & 234.9 & 46.1 & 33.4 & 34.2 & 105.5 & 105.0 & 37.0 & \textbf{30.0} & 0.452 & 0.529 & 0.082 & 0.678 \\
moore\_extra-001 & 0.051 & 0.214 & 0.192 & 0.710 & 0.659 & 0.622 & 0.637 & 0.630 & 0.464 & \textbf{0.770} & 170.9 & 125.4 & 176.5 & 29.4 & 23.7 & 34.5 & 100.1 & 104.4 & 56.6 & \textbf{20.9} & 0.589 & 0.654 & 0.121 & 0.796 \\
moore\_extra-003 & 0.037 & 0.106 & 0.068 & 0.633 & 0.605 & 0.582 & 0.571 & 0.507 & 0.372 & \textbf{0.717} & 220.1 & 214.9 & 302.4 & 62.2 & \textbf{40.1} & 63.4 & 148.1 & 151.0 & 73.3 & 45.9 & 0.494 & 0.564 & 0.056 & 0.610 \\
moore\_extra-004 & 0.043 & 0.144 & 0.097 & 0.682 & 0.688 & 0.545 & 0.592 & 0.589 & 0.351 & \textbf{0.713} & 202.8 & 220.8 & 270.5 & 37.7 & 29.3 & 56.4 & 100.1 & 115.2 & 68.4 & \textbf{22.8} & 0.554 & 0.554 & 0.078 & 0.712 \\
skirkanich\_extra-002 & 0.060 & 0.189 & 0.162 & \textbf{0.756} & 0.692 & 0.659 & 0.687 & 0.696 & 0.469 & 0.738 & 152.9 & 115.9 & 143.8 & 30.5 & 23.9 & 23.9 & 68.2 & 66.5 & 36.5 & \textbf{23.1} & 0.645 & 0.741 & 0.106 & 0.709 \\
skirkanich-001 & 0.040 & 0.129 & 0.087 & 0.461 & 0.352 & 0.388 & 0.404 & 0.368 & 0.290 & \textbf{0.488} & 182.5 & 136.7 & 230.7 & 56.5 & 42.2 & 52.2 & 111.8 & 115.1 & 59.1 & \textbf{40.5} & 0.392 & 0.511 & 0.071 & 0.498 \\
towne\_extra-000 & 0.058 & 0.223 & 0.154 & 0.661 & 0.605 & 0.538 & 0.610 & 0.544 & 0.497 & \textbf{0.716} & 157.5 & 133.5 & 143.4 & 38.0 & 29.4 & 37.3 & 73.3 & 73.7 & 35.0 & \textbf{22.1} & 0.536 & 0.599 & 0.127 & 0.669 \\
towne\_extra-001 & 0.052 & 0.208 & 0.131 & 0.603 & 0.580 & 0.550 & 0.529 & 0.507 & 0.368 & \textbf{0.716} & 202.0 & 148.3 & 213.3 & 41.2 & 36.5 & 56.9 & 125.3 & 129.8 & 75.2 & \textbf{32.8} & 0.450 & 0.542 & 0.117 & 0.674 \\
towne\_extra-002 & 0.051 & 0.283 & 0.218 & 0.627 & 0.581 & 0.480 & 0.578 & 0.619 & 0.448 & \textbf{0.687} & 187.2 & 103.4 & 159.5 & 33.7 & 30.3 & 34.4 & 64.8 & 63.7 & 38.9 & \textbf{25.2} & 0.504 & 0.551 & 0.166 & 0.704 \\
towne\_extra-003 & 0.054 & 0.227 & 0.150 & 0.686 & 0.662 & 0.604 & 0.597 & 0.604 & 0.428 & \textbf{0.770} & 175.3 & 95.2 & 165.8 & 37.8 & 28.5 & 44.4 & 86.6 & 83.1 & 46.3 & \textbf{28.3} & 0.542 & 0.622 & 0.129 & 0.754 \\
\midrule
\multicolumn{25}{l}{\emph{TextRadar (24)}} \\
levine\_1f\_w00a & 0.043 & 0.172 & 0.158 & 0.557 & 0.481 & 0.499 & 0.531 & 0.476 & 0.505 & \textbf{0.643} & 192.7 & 140.7 & 149.0 & 47.0 & 30.5 & 58.3 & 68.1 & 68.3 & 67.9 & \textbf{28.8} & 0.457 & 0.501 & 0.096 & 0.631 \\
levine\_1f\_w00b & 0.036 & 0.222 & 0.143 & 0.570 & 0.505 & 0.454 & 0.521 & 0.517 & 0.488 & \textbf{0.644} & 245.0 & 80.3 & 161.8 & 40.7 & 26.6 & 79.7 & 80.9 & 75.0 & 66.3 & \textbf{25.3} & 0.451 & 0.414 & 0.127 & 0.611 \\
levine\_north\_5f\_w03a & 0.049 & 0.157 & 0.112 & 0.525 & 0.467 & 0.450 & 0.497 & 0.411 & 0.380 & \textbf{0.646} & 167.3 & 153.4 & 215.3 & 57.8 & \textbf{34.8} & 59.2 & 113.8 & 114.8 & 45.7 & 43.4 & 0.402 & 0.537 & 0.086 & 0.582 \\
levine\_north\_5f\_w03b & 0.046 & 0.138 & 0.092 & 0.581 & 0.492 & 0.460 & 0.527 & 0.423 & 0.400 & \textbf{0.644} & 164.7 & 187.3 & 225.3 & 52.2 & 34.8 & 47.7 & 115.7 & 122.4 & 40.0 & \textbf{24.5} & 0.466 & 0.467 & 0.074 & 0.560 \\
moore\_1f\_w00a & 0.049 & 0.213 & 0.178 & 0.565 & 0.454 & 0.430 & 0.545 & 0.453 & 0.481 & \textbf{0.677} & 132.1 & 104.0 & 142.5 & 31.3 & 26.3 & 42.4 & 64.4 & 62.1 & 38.7 & \textbf{20.3} & 0.441 & 0.502 & 0.121 & 0.630 \\
moore\_1f\_w00b & 0.052 & 0.247 & 0.196 & \textbf{0.591} & 0.473 & 0.505 & 0.558 & 0.490 & 0.373 & 0.589 & 151.7 & 102.9 & 136.9 & 27.9 & 26.7 & 35.7 & 73.7 & 76.1 & 51.5 & \textbf{19.6} & 0.530 & 0.628 & 0.146 & 0.691 \\
moore\_1f\_w02a & 0.049 & 0.203 & 0.200 & 0.609 & 0.484 & 0.467 & 0.565 & 0.466 & 0.490 & \textbf{0.696} & 138.8 & 106.7 & 103.6 & 35.0 & 29.4 & 46.0 & 67.8 & 68.2 & 47.2 & \textbf{24.0} & 0.484 & 0.526 & 0.115 & 0.659 \\
moore\_1f\_w02b & 0.046 & 0.234 & 0.212 & 0.490 & 0.394 & 0.420 & 0.478 & 0.419 & 0.340 & \textbf{0.547} & 133.4 & 83.6 & 90.7 & 26.8 & 29.9 & 32.9 & 44.7 & 41.8 & 63.8 & \textbf{21.4} & 0.383 & 0.514 & 0.135 & 0.512 \\
moore\_2f\_w01a & 0.058 & 0.195 & 0.157 & 0.694 & 0.593 & 0.555 & 0.647 & 0.568 & 0.595 & \textbf{0.810} & 135.0 & 104.9 & 110.7 & 24.6 & 23.7 & 30.2 & 62.5 & 56.4 & 36.5 & \textbf{17.6} & 0.587 & 0.640 & 0.109 & 0.812 \\
moore\_2f\_w01b & 0.057 & 0.183 & 0.140 & 0.607 & 0.493 & 0.519 & 0.583 & 0.491 & 0.530 & \textbf{0.740} & 137.9 & 94.5 & 104.1 & 25.8 & 23.6 & 32.8 & 60.1 & 55.8 & 44.6 & \textbf{18.7} & 0.491 & 0.574 & 0.102 & 0.718 \\
moore\_2f\_w03a & 0.056 & 0.125 & 0.083 & 0.575 & 0.493 & 0.528 & 0.546 & 0.426 & 0.558 & \textbf{0.698} & 163.0 & 179.5 & 215.5 & 43.6 & 33.7 & 34.3 & 87.3 & 87.8 & 31.0 & \textbf{28.5} & 0.460 & 0.521 & 0.068 & 0.683 \\
moore\_2f\_w03b & 0.052 & 0.133 & 0.093 & 0.460 & 0.395 & 0.428 & 0.442 & 0.415 & 0.417 & \textbf{0.557} & 170.0 & 150.2 & 202.4 & 36.7 & 28.9 & 39.9 & 78.1 & 76.0 & 30.5 & \textbf{23.6} & 0.327 & 0.367 & 0.072 & 0.479 \\
moore\_3fa\_w01a & 0.041 & 0.102 & 0.081 & 0.597 & 0.519 & 0.510 & 0.547 & 0.437 & 0.522 & \textbf{0.748} & 207.8 & 182.5 & 249.4 & 46.5 & 28.4 & 62.8 & 127.7 & 134.2 & 37.2 & \textbf{25.4} & 0.464 & 0.486 & 0.054 & 0.715 \\
moore\_3fa\_w01b & 0.057 & 0.138 & 0.096 & 0.509 & 0.422 & 0.477 & 0.487 & 0.369 & 0.485 & \textbf{0.711} & 141.4 & 144.1 & 179.1 & 53.9 & 33.4 & 44.5 & 96.0 & 94.4 & \textbf{26.2} & 28.6 & 0.363 & 0.442 & 0.074 & 0.643 \\
moore\_3fc\_w00a & 0.053 & 0.152 & 0.103 & 0.704 & 0.582 & 0.560 & 0.639 & 0.502 & 0.597 & \textbf{0.791} & 108.6 & 127.5 & 123.6 & 29.8 & 23.5 & 26.5 & 67.3 & 56.4 & 32.1 & \textbf{17.2} & 0.602 & 0.619 & 0.083 & 0.748 \\
moore\_3fc\_w00b & 0.054 & 0.161 & 0.113 & 0.624 & 0.504 & 0.502 & 0.576 & 0.441 & 0.533 & \textbf{0.730} & 116.9 & 119.4 & 113.7 & 26.2 & 20.2 & 26.9 & 65.8 & 56.6 & 26.2 & \textbf{15.7} & 0.505 & 0.528 & 0.087 & 0.674 \\
skirkanich\_base\_w02a & 0.049 & 0.166 & 0.116 & 0.564 & 0.465 & 0.493 & 0.572 & 0.479 & 0.620 & \textbf{0.686} & 190.5 & 196.2 & 233.8 & 59.4 & 35.3 & 63.8 & 104.1 & 111.7 & 49.8 & \textbf{35.1} & 0.434 & 0.476 & 0.091 & 0.606 \\
skirkanich\_base\_w02b & 0.049 & 0.138 & 0.123 & 0.547 & 0.444 & 0.449 & 0.544 & 0.448 & 0.425 & \textbf{0.602} & 188.8 & 194.9 & 228.2 & 57.6 & 36.4 & 60.1 & 101.5 & 109.1 & 56.8 & \textbf{35.4} & 0.450 & 0.456 & 0.075 & 0.578 \\
skirkanich\_base\_w03a & 0.040 & 0.198 & 0.117 & 0.609 & 0.519 & 0.530 & 0.594 & 0.502 & 0.592 & \textbf{0.728} & 223.3 & 119.0 & 248.6 & 25.5 & \textbf{19.7} & 48.8 & 103.7 & 118.7 & 57.2 & 26.3 & 0.480 & 0.492 & 0.110 & 0.701 \\
skirkanich\_base\_w03b & 0.045 & 0.178 & 0.119 & 0.589 & 0.506 & 0.506 & 0.577 & 0.495 & 0.533 & \textbf{0.611} & 195.0 & 134.7 & 227.7 & 26.5 & \textbf{23.9} & 42.3 & 84.4 & 93.1 & 45.1 & 26.3 & 0.510 & 0.561 & 0.100 & 0.552 \\
skirkanich\_base\_w04a & 0.045 & 0.180 & 0.122 & 0.543 & 0.436 & 0.454 & 0.538 & 0.455 & 0.555 & \textbf{0.706} & 194.4 & 139.8 & 238.6 & 33.1 & 26.5 & 51.7 & 102.1 & 110.1 & 56.6 & \textbf{24.9} & 0.412 & 0.412 & 0.099 & 0.648 \\
skirkanich\_base\_w04b & 0.049 & 0.175 & 0.159 & 0.543 & 0.456 & 0.466 & 0.538 & 0.461 & 0.487 & \textbf{0.600} & 182.1 & 165.2 & 203.4 & 39.0 & \textbf{26.0} & 50.5 & 83.3 & 89.2 & 40.7 & 26.7 & 0.432 & 0.498 & 0.097 & 0.569 \\
towne\_2f\_along\_w01a & 0.055 & 0.225 & 0.161 & 0.691 & 0.617 & 0.579 & 0.619 & 0.571 & 0.642 & \textbf{0.854} & 166.7 & 89.7 & 143.8 & 27.7 & 21.3 & 42.4 & 65.8 & 70.3 & 33.9 & \textbf{16.6} & 0.563 & 0.556 & 0.128 & 0.862 \\
towne\_2f\_along\_w01b & 0.053 & 0.229 & 0.142 & 0.671 & 0.580 & 0.551 & 0.603 & 0.566 & 0.596 & \textbf{0.790} & 164.6 & 88.6 & 151.2 & 28.1 & 23.2 & 45.5 & 72.0 & 75.0 & 38.7 & \textbf{18.2} & 0.560 & 0.555 & 0.130 & 0.818 \\
\bottomrule
\end{tabular}
}
\end{table*}

\begin{figure*}[tp]
  \centering
  \includegraphics[width=\linewidth]{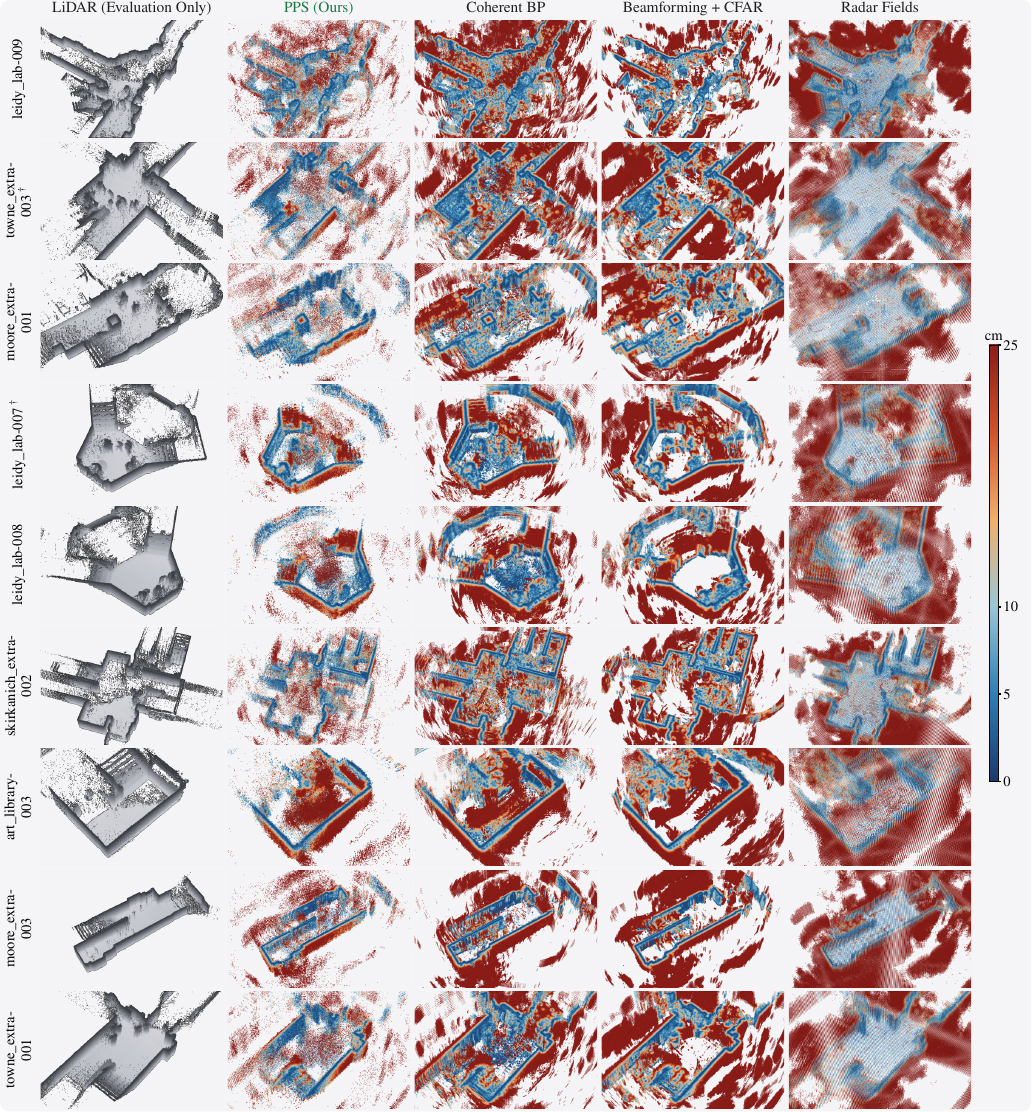}
  \caption{\textbf{3D geometry of every PanoRadar sequence} (part 1 of 2), ordered by PPS's F@10, best first. Panels as in Fig.~\ref{fig:geometry}: every point of each method's output as scored in Tab.~\ref{tab:geometry}, after the floor and sensor-trail cuts, coloured by its distance to the LiDAR ground truth (0--25\,cm); the LiDAR column, used for evaluation only, shows the radar-visible ground truth, shaded by height, and points more than 0.5\,m above the sensor are not drawn. Every row uses one camera, set by the same rule: an oblique view at 58$^\circ$ elevation, its azimuth turned 135$^\circ$ from the long axis of PPS's points, framed on the 2--98\,\% extent of those points. Radar Fields' output is its occupancy read out on a 10\,cm grid. $^\dagger$: shown in Fig.~\ref{fig:geometry}. Per-sequence precision and F-score at 10\,cm and Chamfer distance are in Tab.~\ref{tab:supp:geo_seq_main_f}.}
  \label{fig:supp:geogallery:panoradar:1}
\end{figure*}

\begin{figure*}[tp]
  \centering
  \includegraphics[width=\linewidth]{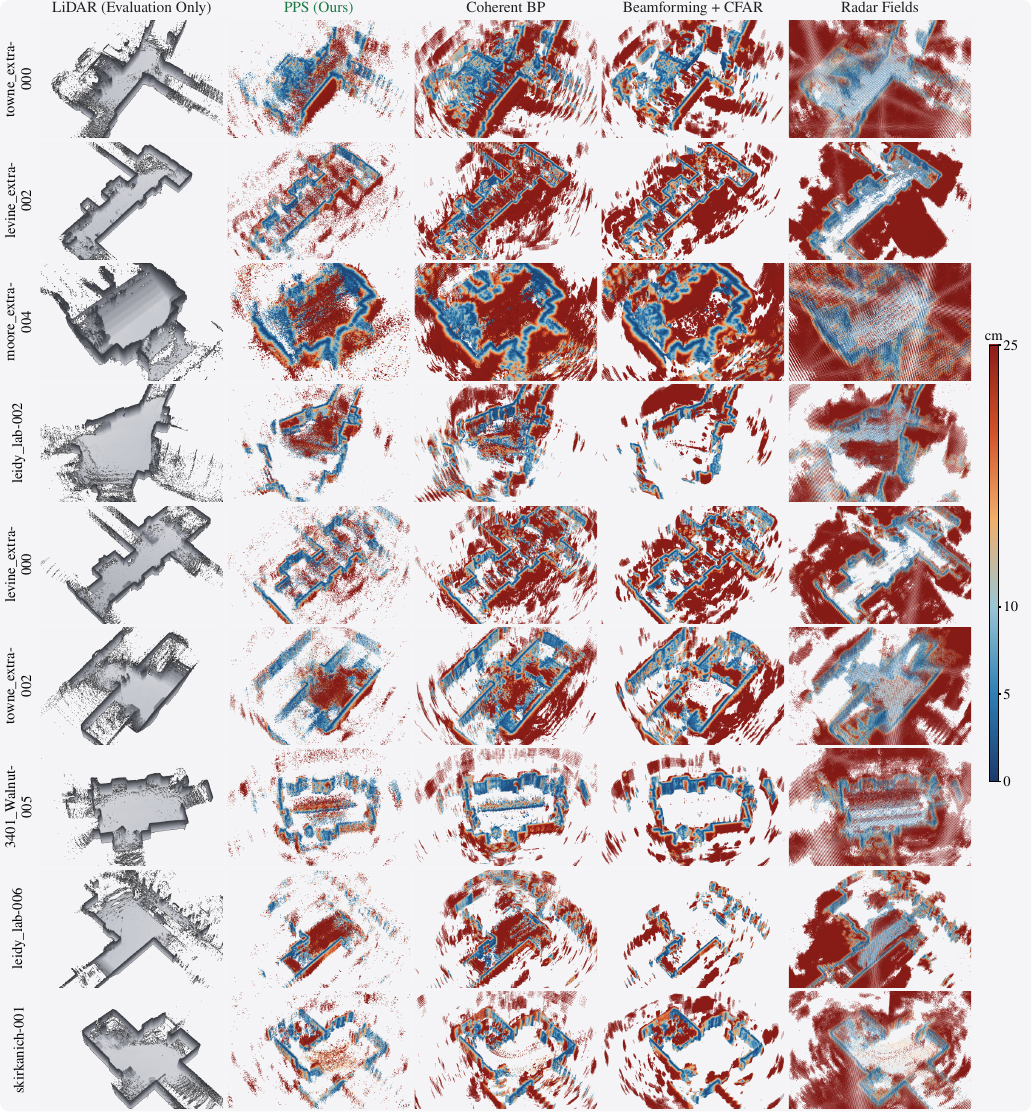}
  \caption{\textbf{3D geometry of every PanoRadar sequence} (part 2 of 2, continued from Fig.~\ref{fig:supp:geogallery:panoradar:1}).}
  \label{fig:supp:geogallery:panoradar:2}
  \label{fig:supp:geogallery:panoradar:3}
\end{figure*}

\begin{figure*}[tp]
  \centering
  \includegraphics[width=\linewidth]{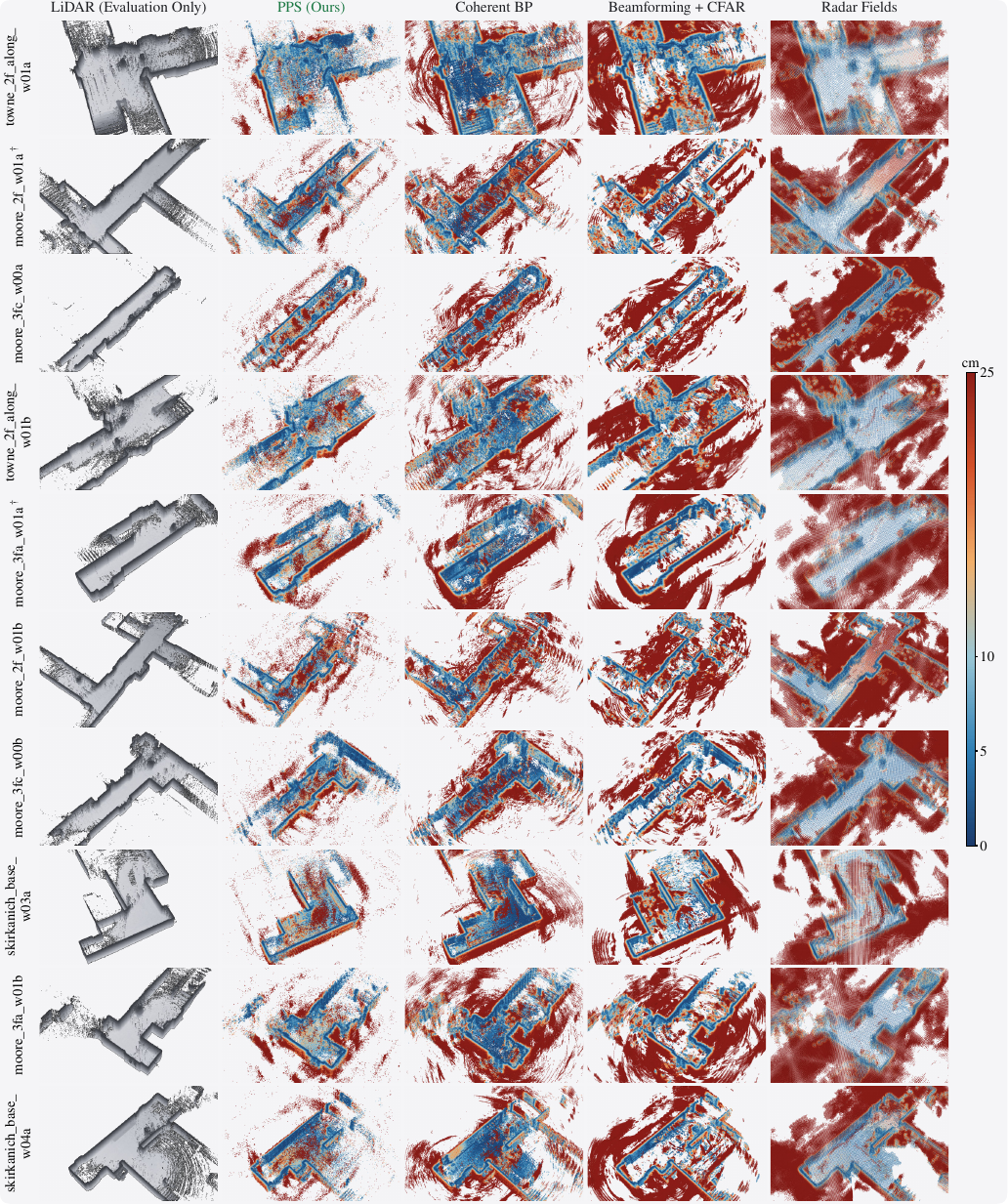}
  \caption{\textbf{3D geometry of every TextRadar window} (part 1 of 3), ordered by PPS's F@10, best first. Panels and camera rule as in Fig.~\ref{fig:supp:geogallery:panoradar:1}. $^\dagger$: shown in Fig.~\ref{fig:geometry}.}
  \label{fig:supp:geogallery:textradar:1}
\end{figure*}

\begin{figure*}[tp]
  \centering
  \includegraphics[width=\linewidth]{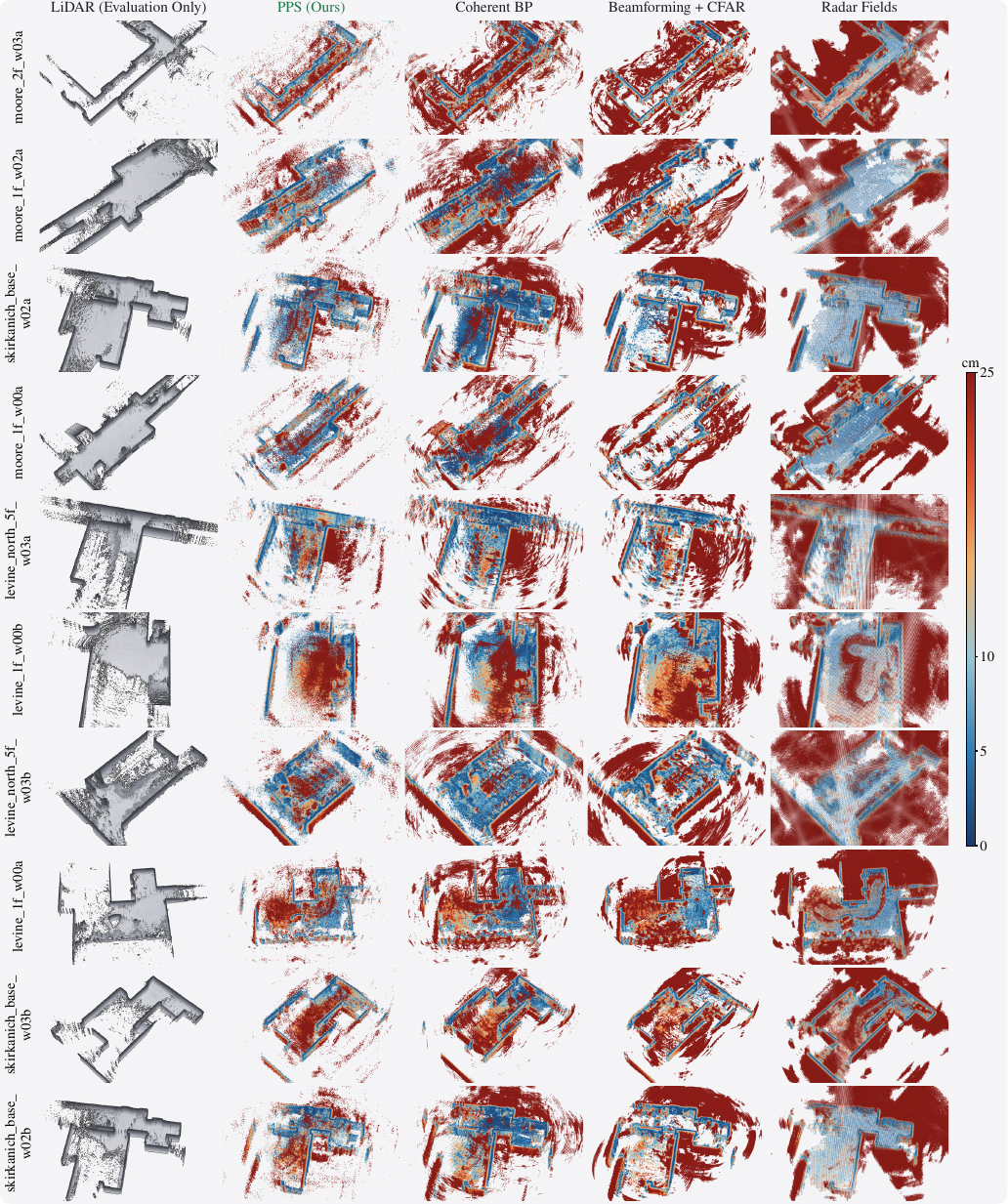}
  \caption{\textbf{3D geometry of every TextRadar window} (part 2 of 3, continued from Fig.~\ref{fig:supp:geogallery:textradar:1}).}
  \label{fig:supp:geogallery:textradar:2}
\end{figure*}

\begin{figure*}[tp]
  \centering
  \includegraphics[width=\linewidth]{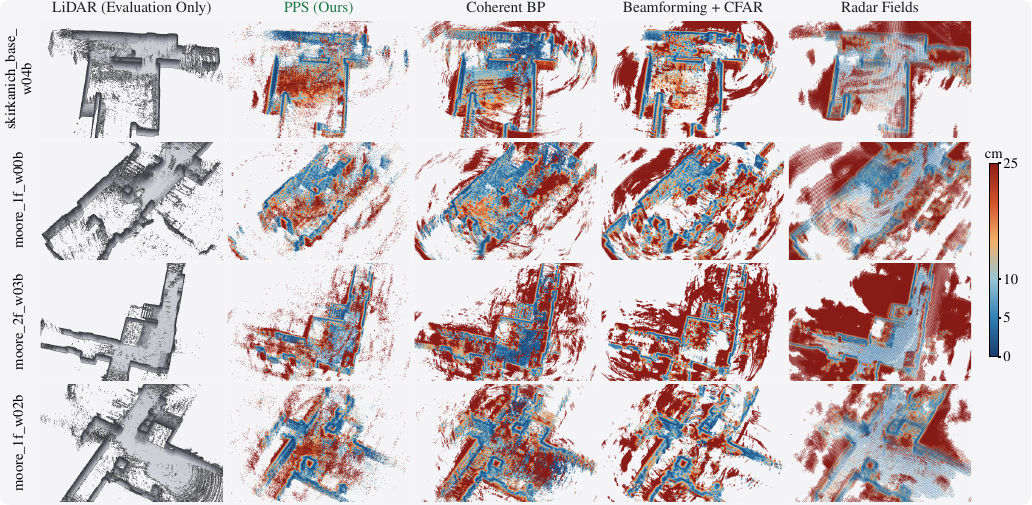}
  \caption{\textbf{3D geometry of every TextRadar window} (part 3 of 3, continued from Fig.~\ref{fig:supp:geogallery:textradar:1}).}
  \label{fig:supp:geogallery:textradar:3}
\end{figure*}

Figs.~\ref{fig:supp:geogallery:panoradar:1}--\ref{fig:supp:geogallery:textradar:3} show the geometry of every sequence and window, in the style of Fig.~\ref{fig:geometry}, with Beamforming + CFAR as a fifth column.

\subsection{Baseline implementations}
\label{app:results:baselines}
\paragraph{Fitted radar renderers: common protocol.}
All three field baselines receive the same frozen radar+IMU poses as PPS and no LiDAR input.
Each model is trained on every rotation of a PanoRadar sequence or of a TextRadar window, and each TextRadar window gets a new model trained from scratch.
Point clouds are scored against the LiDAR ground truth with the same scorer as PPS.

\paragraph{RadarSplat~\cite{kung2025radarsplat}.}
We run the authors' code.
One patch makes the near-range cut a parameter, set to 0.34\,m instead of 2.5\,m, and skips the multipath branch when its weight is 0.
RadarSplat models a 2D range-azimuth scan, so each rotation becomes one polar image of $400$ azimuth rows ($0.9^\circ$) by $256$ range bins (3.75\,cm).
The image is the maximum of the log heatmap over elevations within $\pm5^\circ$ of the horizon, quantized to 8 bits between the 5th and 99.9th percentiles of the capture.
We keep the authors' settings and turn off the multipath, occupancy and spectral-leakage terms, as in their ablations, since these need inputs specific to their radar.
The initial Gaussian scale is 0.31\,m, the authors' 0.5\,m rescaled to the same number of range bins.
We train for $\max(2000, 50N)$ steps on $N$ rotations, starting from $20{,}000$ Gaussians.
Non-finite gradient entries are set to zero.
A run that still stops on a NaN loss is repeated with the noise regularization weight lowered from $10^3$ to $10$, as in the authors' scripts; no run needed a repeat.
The point cloud is the rendered occupancy on a 5\,cm top-down grid at $z=0$, kept where occupancy is at least 0.02 and within 0.34 to 9.6\,m of a training pose.
The ungated variant skips this range gate.
The centres variant uses the Gaussian centres with their opacity as confidence.
The radar image is the model's training forward for each rotation, mapped back to the radar grid.
It has no elevation, so we report only range-azimuth heatmap metrics for RadarSplat.

\paragraph{Radar Fields~\cite{10.1145/3641519.3657510}.}
We run the authors' code with our own data loader.
Two patches add a per-frame beam pitch to the ray sampler and detach the running loss sum, which otherwise exhausts GPU memory over a 500-step epoch.
Radar Fields trains on 2D range-azimuth frames, so each elevation row of each rotation is one frame: $64$ rows from $+45^\circ$ to $-45^\circ$, $512$ azimuth columns and range 0.30 to 9.0\,m.
The rays of a frame are pitched to its row.
The target is the log heatmap, normalized per capture between its median and 99.9th percentile and quantized to 8 bits.
The elevation beam is the array factor of an $M$-element half-wavelength array, with $M=8$ on PanoRadar and $M=86$ on TextRadar.
The azimuth beam is a Gaussian with $1.4^\circ$ full width at half maximum.
Poses are not refined.
We keep the authors' model, losses, loss weights and optimizer (Adam, learning rate $10^{-3}$ decaying to $10^{-4}$).
We turn off training on the thresholded heatmap, because on one PanoRadar sequence the threshold zeroes about 75\% of the bins and the fit then predicts zero everywhere.
We also turn off the ground-occupancy and above-sensor penalties, which assume a car-mounted radar.
Training runs $16{,}000$ iterations with batch 16 and seed 0.
We query the field on a 10\,cm grid inside the observed region, within 0.30 to 9.0\,m and $\pm45^\circ$ elevation of a rotation position.
The RCS variant keeps the 30\% of observed cells with the largest occupancy times reflectance.
The occupancy variant keeps cells with occupancy at least 0.1; occupancy is close to 1 almost everywhere, so this variant fills the observed volume.
The radar image is the model's training forward for every row of every rotation.

\paragraph{DART~\cite{huang2024dart}.}
We run the authors' code and add one antenna gain function per radar.
DART needs Doppler, which a rotating radar provides through its own motion.
One DART frame is 32 consecutive chirps of a rotation.
A range FFT gives bins from 0.30 to 9.56\,m and a slow-time FFT over the 32 chirps gives Doppler.
The vertical channels are beamformed into 8 elevation beams on PanoRadar and 86 on TextRadar.
Each frame's position, orientation and velocity follow the antenna orbit inside the rotation, placed in the world by that rotation's pose.
We keep the authors' defaults: hash-grid field with spherical harmonics, learning rate 0.01, 3 epochs, 128 samples per ray, L1 loss, their alpha-clip schedule and no pose adjustment.
The batch is 256 columns instead of 1024, built from 4 (PanoRadar) or 32 (TextRadar) accumulated micro-batches to fit a 24\,GB GPU.
All frames are used for training.
The point cloud is the authors' map readout on a 10\,cm grid.
We keep cells within 9.6\,m horizontally and $\pm45^\circ$ elevation of a frame position whose reflectance is above the median of these cells.
The radar image renders each azimuth column of a rotation at the boresight Doppler of its pose and interpolates the beams to the $64$ elevation rows.

\setcounter{dbltopnumber}{2}%
\paragraph{Signal-processing baselines: common inputs.}
The signal-processing baselines use the inputs of PPS: the raw radar samples, our radar and IMU pose of every rotation, and PanoRadar's motion estimate for the slot positions within a rotation~\cite{lai2024enabling}. Every chirp has the per-channel mean of its recording subtracted, as in PanoRadar. Each method places the points of a rotation in the sequence frame with that rotation's pose. On PanoRadar the vertical aperture is the 8 receive channels of the single chip. On TextRadar it is all 144 transmitter--receiver channels of the cascade~\cite{lai20263doccupancylanguagefieldsmmwave}, at 86 virtual heights; each channel has weight 1, so the 58 heights shared by two channels count twice. All baselines run with PanoRadar's range bins, 64 elevations from $+45^\circ$ to $-45^\circ$ and 512 azimuths on both datasets.

\paragraph{Radar image.}
Beamforming, CFAR, Capon, MUSIC and the occupancy grid start from PanoRadar's radar image of each rotation, which we form from the raw samples with the image formation of rotating radars~\cite{lai2024enabling} (Sec.~\ref{sec:methods:adc}): a $90^\circ$ synthetic aperture with motion compensation, vertical beamforming to 64 elevations, 256 range bins, $\log_{10}(|x|+10^{-3})/3$ and a resize to 512 azimuths~\cite{lai2024enabling}.

\paragraph{Beamforming with CA-CFAR.}
We run PanoRadar's 3D CA-CFAR detector~\cite{lai2024enabling} unchanged, on a GPU port that returns the same detections as the original. Its parameters are 40 range, 32 elevation and 8 azimuth training cells, 8, 4 and 2 guard cells, and a false-alarm rate of $3\times10^{-6}$, on the image min--max normalized per rotation; a cell must also exceed the image mean plus two standard deviations. As released, the training and guard boxes lie on one side of the cell under test in every axis and the training-cell count is the closed form 17{,}215, so a cell is detected above 1.58 times the mean of its 2{,}144 training cells. PanoRadar keeps detections below 6\,m and in elevation rows 17 to 47; its loop bounds test rows 18 to 45 ($\pm19^\circ$), ranges from 0.9\,m and azimuth columns 5 to 506. It converts rows to elevation in steps of $180^\circ/128$ instead of the image's $90^\circ/63$, which shifts elevations by up to $1.0^\circ$. We keep all of this as released.

\paragraph{Beamforming, maximum per direction.}
This is the detector of our initialization. For each of the $64\times512$ directions of a rotation's image we keep the range of the maximum beyond 0.34\,m, and add the detections of a CA-CFAR along range on power~\cite{richards2014fundamentals}, with 4 guard and 32 training cells on each side, a false-alarm rate of $10^{-6}$ and a local-maximum test. Points between 0.34 and 9.0\,m are kept.

\paragraph{Back-projection.}
We back-project each rotation in the time domain~\cite{ulander2003synthetic} as a circular aperture~\cite{pieraccini2017arcsar}. Each pulse is one slot and one vertical channel. Its phase center lies on the rotating arm at the slot's beam angle, shifted by the platform motion within the rotation, at the channel's monostatic height: steps of 0.95\,mm (half the 1.9\,mm receiver spacing), 6.65\,mm in total on PanoRadar and 80.75\,mm on TextRadar. Range profiles use a Hann window, an 8-times zero-padded FFT and linear interpolation at the exact pulse-to-voxel distance. Each pulse is weighted by a raised-cosine window $90^\circ$ wide around its beam angle. Coherent back-projection takes the magnitude of the complex sum with carrier phase $4\pi R/\lambda_c$, $\lambda_c=3.795$\,mm; the incoherent variant sums the magnitudes. The volume is a polar grid from 0.3 to 9.6\,m in 1.875\,cm steps, 64 elevations and 512 azimuths. Over $K=2$, 4 or 10 rotations, we split the sequence into consecutive groups of $K$, shift the last group to end at the last rotation, move every rotation of a group into the frame of its first rotation with their relative pose, and sum all pulses of the group in one volume, so the coherent sum is complex across rotations. From each volume we keep, per direction, the range maximum and up to 3 range local maxima above 8 standard deviations of the volume, between 0.34 and 9.0\,m.

\paragraph{Capon and MUSIC.}
Both re-estimate the elevation of each detection of the maximum-per-direction detector and keep its range bin and azimuth. For each rotation we form one range--azimuth image per channel with the same image formation at $0^\circ$ elevation. The 9 cells of the $3\times3$ range--azimuth neighborhood of a detection give the snapshots, and the covariance gets a diagonal loading of $10^{-3}$ times its trace divided by the number of channels. Steering vectors use the 1.9\,mm receiver spacing on PanoRadar and the 86 virtual positions of the 144 channels on TextRadar. Capon~\cite{capon1969high} and MUSIC~\cite{schmidt1986multiple}, with a one-dimensional signal subspace, are scanned from $-45^\circ$ to $45^\circ$ in $0.25^\circ$ steps, and the maximum gives the elevation. On TextRadar, 9 snapshots of 144 channels give a covariance of rank at most 9, so the loading sets the remaining 135 eigenvalues.

\paragraph{Occupancy grid.}
We map the detections of the maximum-per-direction detector into a grid of 10\,cm voxels~\cite{elfes1989using} with log-odds increments of $+0.85$ per hit and $-0.4$ per free cell, without clamping. Free cells lie along each ray from the rotation's pose to the nearest detection on that ray, sampled every 5\,cm and counted once per ray. The cloud is the centers of the voxels with positive log-odds. It has no per-rotation detections, so it has no voted variant.

\paragraph{Voting.}
The raw cloud of a baseline holds every point of every rotation. The voted cloud applies the vote of our initialization (Sec.~\ref{app:init}) and keeps the voxel centers. For back-projection over $K$ rotations the count is over groups of $K$ rotations, so the voted cloud is empty when a sequence has fewer than $12K$ rotations; this holds for $K=10$ on every TextRadar window. Every cloud is then cut as in Sec.~\ref{app:results:protocol}.

\begin{table*}[t]
\centering
\caption{\textbf{Ablations}. One setting changed per row; means over three PanoRadar sequences and three TextRadar windows. Our initialization: the initial points before fitting, scored as the final fit (no refit). Point budget: the number of points the densification rounds reach. Sequences chosen before any ablation run by fixed rules on pose error, turning, size and closeness to the dataset means (skirkanich\_base\_w04a and skirkanich\_base\_w04b are consecutive windows of one trajectory). Rerun spread: mean absolute difference between the final fit and its rerun with another random seed.}
\label{tab:supp:ablation}
\footnotesize
\setlength{\tabcolsep}{3.5pt}
\resizebox{\linewidth}{!}{%
\begin{tabular}{lccccc@{\hspace{8pt}}ccccc}\toprule
 & \multicolumn{5}{c}{PanoRadar (3)} & \multicolumn{5}{c}{TextRadar (3)} \\
\cmidrule(lr){2-6}\cmidrule(lr){7-11}
Setting & $r_{\log}\uparrow$ & $r_{\mathrm{lin}}\uparrow$ & P@10$\uparrow$ & F@10$\uparrow$ & CD$\downarrow$ & $r_{\log}\uparrow$ & $r_{\mathrm{lin}}\uparrow$ & P@10$\uparrow$ & F@10$\uparrow$ & CD$\downarrow$ \\
\midrule
Final & 0.824 & 0.943 & 0.725 & 0.717 & 26.0 & 0.790 & 0.860 & 0.590 & 0.649 & 25.5 \\
Our initialization (no fitting) & 0.466 & 0.150 & 0.294 & 0.405 & 52.4 & 0.466 & 0.211 & 0.475 & 0.481 & 45.6 \\
\midrule
Voting threshold 6 rotations (final 12) & 0.824 & 0.940 & 0.695 & 0.708 & 27.9 & 0.782 & 0.865 & 0.570 & 0.634 & 25.5 \\
Voting threshold 24 rotations & 0.828 & 0.945 & 0.745 & 0.740 & 24.9 & 0.789 & 0.848 & 0.577 & 0.643 & 27.3 \\
Readout support 1 rotation (final 3) & 0.824 & 0.943 & 0.722 & 0.724 & 25.3 & 0.790 & 0.860 & 0.590 & 0.675 & 24.3 \\
Readout support 2 rotations & 0.824 & 0.943 & 0.724 & 0.720 & 25.7 & 0.790 & 0.860 & 0.587 & 0.659 & 24.6 \\
Readout support 5 rotations & 0.824 & 0.943 & 0.728 & 0.712 & 26.2 & 0.790 & 0.860 & 0.598 & 0.633 & 27.6 \\
No densification or pruning & 0.721 & 0.722 & 0.297 & 0.408 & 51.3 & 0.649 & 0.505 & 0.496 & 0.451 & 45.6 \\
Point budget 0.6M points (final 2.4M) & 0.785 & 0.901 & 0.677 & 0.682 & 39.5 & 0.736 & 0.808 & 0.553 & 0.568 & 28.8 \\
Point budget 1.2M points & 0.803 & 0.923 & 0.708 & 0.702 & 31.7 & 0.764 & 0.837 & 0.571 & 0.612 & 26.7 \\
Roughness per point (final per plane) & 0.832 & 0.948 & 0.728 & 0.719 & 26.2 & 0.792 & 0.857 & 0.587 & 0.651 & 25.5 \\
No noise floor (zero floor) & 0.790 & 0.942 & 0.730 & 0.718 & 26.1 & 0.769 & 0.859 & 0.594 & 0.653 & 24.8 \\
No log term (linear term only) & 0.772 & 0.959 & 0.702 & 0.707 & 25.5 & 0.719 & 0.885 & 0.559 & 0.634 & 25.9 \\
No linear term ($\lambda_1 = 0$) & 0.822 & 0.811 & 0.738 & 0.722 & 25.6 & 0.790 & 0.643 & 0.616 & 0.665 & 24.5 \\
\midrule
Rerun spread & 0.000 & 0.002 & 0.001 & 0.001 & 0.3 & 0.001 & 0.002 & 0.004 & 0.003 & 0.5 \\
\bottomrule
\end{tabular}%
}
\end{table*}
\clearpage%
\renewcommand{\dblfloatpagefraction}{0.99}%
\makeatletter\global\@colroom\@colht\global\vsize\@colht\makeatother%
\section{Ablations, runtime and peak memory}
\label{app:ablation}
\begin{table}[t]
\centering\footnotesize
\caption{\textbf{Runtime and peak memory.} Top: final fits on one H100, wall time and peak allocated memory, range over sequences. Middle: time per iteration by stage on one H100, summed over rotations, for leidy\_lab-007 (2.40M points, 150 rotations) and the window moore\_1f\_w02a (2.32M points, 75 rotations). Iteration includes the stage timers; without them it is 8.70 and 32.14\,s. Bottom: time without stage timers and peak memory against points and rotations on one RTX~4090, on leidy\_lab-007; last two rows: the focused splat and the per-slot route at the same size.}
\label{tab:supp:runtime_final}\label{tab:supp:runtime}\label{tab:supp:runtime_sweep}
\begin{tabular}[t]{lcc}\toprule
 & PanoRadar (18) & TextRadar (24) \\
\midrule
Rotations & 24--391 & 68--103 \\
Fit time (min) & 5.1--88.0 & 104.9--247.5 \\
Peak memory (GiB) & 6.4--32.1 & 16.5--20.1 \\
\bottomrule
\end{tabular}\\[2pt]
\begin{tabular}[t]{lcc}\toprule
Stage (s per iteration, H100) & PanoRadar & TextRadar \\
\midrule
Amplitudes & 0.25 & 0.04 \\
Splat & 3.03 & 19.67 \\
Deconvolution & 0.12 & 0.33 \\
$\mathcal B$ & 0.40 & 0.20 \\
Loss & 0.12 & 0.03 \\
Backward & 4.63 & 12.42 \\
\quad of which splat & 3.56 & 11.63 \\
Other & 0.90 & 0.36 \\
\midrule
Iteration & 9.46 & 33.06 \\
Peak memory (GiB) & 18.1 & 18.4 \\
\bottomrule
\end{tabular}\\[2pt]
\begin{tabular}[t]{lcccc}\toprule
Route & Points & Rotations & Iteration (s) & Peak (GiB) \\
\midrule
Splat & 0.30M & 150 & 2.51 & 5.0 \\
Splat & 0.60M & 150 & 3.43 & 6.8 \\
Splat & 1.20M & 150 & 5.25 & 10.6 \\
Splat & 2.40M & 150 & 8.86 & 18.1 \\
Splat & 2.40M & 75 & 4.50 & 14.1 \\
Splat & 2.40M & 24 & 1.32 & 7.8 \\
Splat & 2.40M & 8 & 0.48 & 6.8 \\
\midrule
Splat & 0.30M & 8 & 0.14 & 2.4 \\
Per-slot route & 0.30M & 8 & 57.95 & 13.0 \\
\bottomrule
\end{tabular}
\end{table}

\subsection{Ablations}
\label{app:ablation:ablations}
Each ablation changes one setting of the final fit on three PanoRadar sequences (leidy\_lab-008, moore\_extra-004, towne\_extra-002) and three TextRadar windows (levine\_north\_5f\_w03b, skirkanich\_base\_w04a, skirkanich\_base\_w04b), with the final settings otherwise. Given the number of settings, we ablate on 6 of the 42 units, as 3DGS~\cite{3dgs} reports its ablations on 3 of its 13 real scenes. Each sequence is also refit with no change but the random seed, and the mean absolute difference between this rerun and the final fit is the rerun spread against which an ablation is read (Tab.~\ref{tab:supp:ablation}). The spread is at most 0.004 in every image and point metric and at most 0.5\,cm in CD. Besides the seed, it holds the run-to-run variation of the final code: unseeded RANSAC planes for the shared roughness, and the GPU's summation order.

Densification sets the geometry. Without densification and pruning, F@10 falls from 0.717 to 0.408 on PanoRadar and from 0.649 to 0.451 on TextRadar, and CD rises from 26.0 to 51.3\,cm and from 25.5 to 45.6\,cm. Our initialization alone scores F@10 of 0.405 and 0.481, so a fit that never densifies stays near its starting geometry. A smaller point budget worsens every metric: at 0.6M points, F@10 is 0.682 and 0.568 and CD is 39.5 and 28.8\,cm.

Each term of the objective carries its own image metric. Without the linear term, $r_{\mathrm{lin}}$ falls from 0.943 to 0.811 on PanoRadar and from 0.860 to 0.643 on TextRadar. Without the log term, $r_{\log}$ falls from 0.824 to 0.772 and from 0.790 to 0.719, while $r_{\mathrm{lin}}$ rises to 0.959 and 0.885. F@10 moves by at most 0.016: dropping the log term lowers it by up to 0.015, and dropping the linear term raises it by up to 0.016. The zero floor reduces $r_{\log}$ to 0.790 and 0.769 and changes F@10 by at most 0.004.

The voting threshold, the readout support and per-point roughness change F@10 by at most 0.026. A threshold of 24 rotations improves PanoRadar F@10 to 0.740 but worsens TextRadar CD to 27.3\,cm; a threshold of 6 lowers F@10 on both datasets (0.708 and 0.634). The readout support changes only which points are reported, so the image metrics equal the final ones. A support of one rotation raises F@10 to 0.724 and 0.675 and lowers CD to 25.3 and 24.3\,cm, with P@10 within 0.003 of the final fit. Per-point roughness increases PanoRadar $r_{\log}$ from 0.824 to 0.832 and changes the other metrics by at most 0.005 and 0.2\,cm. No setting improves every metric on both datasets, and each was measured on 6 of the 42 units, so we keep the final settings, which were fixed before these runs.

\subsection{Poses}
\label{app:ablation:pose}
The platform turns during a capture: on one sequence its heading goes from $0^\circ$ to $137^\circ$ and then to $-88^\circ$ (radar and IMU poses). PanoRadar's trajectory has translation only, so it places every rotation with the starting heading. We therefore place rotations with a pose graph from the radar and the platform's IMU, and keep the sequences whose poses agree with LiDAR odometry (Sec.~\ref{app:results:protocol}). The sign of the radar's rotation in the pose graph was fixed once, by comparison with LiDAR on one sequence; no LiDAR enters any pose solve or fit. On TextRadar we solve the pose graph over the whole trajectory and cut it into windows; each window is fitted with its part of the trajectory and scored in its own frame.

\subsection{Initialization, densification and readout}
\label{app:init}
\textbf{Initialization.} We detect the strongest return along every direction and CFAR peaks along range~\cite{richards2014fundamentals} in each rotation and keep every 10\,cm voxel that at least 12 rotations detect. Surfaces repeat across rotations and sidelobes do not. Normals come from the principal components of each point's neighbors. Before the vote, each detection moves 10\,cm toward the radar, the initial value of a learned range offset (Sec.~\ref{app:objective}), and all detections move to a common frame. The vote keeps about 120k points on a typical PanoRadar sequence (4.7k to 277k).

\textbf{Densification.} We densify in nine rounds where the real ground-truth log image exceeds the render, and prune points the render over-predicts. The nine rounds end before the learning rate decays on PanoRadar and by iteration 100 on TextRadar. Each rotation back-projects the cells where the real ground-truth log image exceeds the render by more than 0.1. Half of each round's new points go where at least three rotations agree within a 5\,cm voxel, at the vote's sub-bin range and at elevation offsets of up to $\pm6^\circ$ on PanoRadar and $\pm1.2^\circ$ on TextRadar, matched to each radar's elevation beam. The other half are placed from single rotations. A new cell receives points in proportion to its missing power.

\textbf{Schedule.} We fit all rotations of a sequence in every iteration, for 300 iterations with up to 2.4M points, and every point stays in the render. The 300 iterations take 291 Adam steps; the nine densify iterations take none, and Adam restarts after each densification round. Points within 5\,cm of a RANSAC plane of the initial points share its roughness; other points have their own. The constants are in Tab.~\ref{tab:supp:constants}. Each sequence fits on one GPU (Sec.~\ref{app:ablation:runtime}).

\textbf{Readout.} The reported geometry keeps a point only if three conditions hold. At least three rotations must have an initialization detection in its 10\,cm voxel. It must lie no more than 15\,cm below the floor (Sec.~\ref{app:results:protocol}), below which most points are mirror images. And it must not lie more than 30\,cm behind the points that pass the first two tests, in every one of 64 sampled rotations that have it in range and field of view, compared in 1$^\circ$ bins.

\subsection{Runtime and peak memory}
\label{app:ablation:runtime}
The final fits ran on H100 GPUs (80\,GB), one fit per GPU. Memory grows with the number of points times the number of rotations, because the fit keeps one splat plan per rotation (Tab.~\ref{tab:supp:runtime}). A PanoRadar fit lasts 5.1 to 88.0\,min and a TextRadar window 104.9 to 247.5\,min. The splat, forward and backward, takes 70\% of an iteration on PanoRadar and 95\% on TextRadar. At the final settings, four PanoRadar sequences, those with 308 to 391 rotations, need 27.3 to 32.1\,GiB, more than the 23.5\,GiB that one RTX~4090 can allocate; every TextRadar window peaks at 20.1\,GiB or less. Counting the memory PyTorch reserves, nine PanoRadar sequences and ten TextRadar windows exceed 23.5\,GiB. A smaller point budget lowers both, so these fits can run on one RTX~4090. At 1.2M points, the six ablation units peak at 11.1 to 13.5\,GiB allocated and 13.8 to 15.5\,GiB reserved, against 17.1 to 23.3 and 20.5 to 25.7\,GiB at 2.4M. The same ratios put the longest sequence (391 rotations) at about 18 to 21\,GiB allocated, at the accuracy cost in Tab.~\ref{tab:supp:ablation}.

\end{document}